%% file: main.tex
\documentclass[10pt,twocolumn,letterpaper]{article}

 \usepackage[pagenumbers]{cvpr} %
\makeatletter
\renewcommand{\abstract}{%
  \centerline{\large\bf Abstract}%
  \vspace*{2pt}\noindent\it\ignorespaces}
\makeatother

\input{preamble}

\usepackage{amsthm}
\newtheorem{problem}{Problem}
\newtheorem{definition}{Definition}
\newtheorem{proposition}{Proposition}
\newtheorem{theorem}{Theorem}
\newtheorem{lemma}{Lemma}

\usepackage{algorithm}

\usepackage{adjustbox}
\newcommand{\method}{\textsc{SyncOrd}}
   
\newlength{\cvprcol}
\definecolor{cvprblue}{rgb}{0.21,0.49,0.74}
\usepackage[pagebackref,breaklinks,colorlinks,allcolors=cvprblue]{hyperref}
\usepackage[capitalize]{cleveref}
\crefname{problem}{Problem}{Problems}
\Crefname{problem}{Problem}{Problems}
\crefname{assumption}{Assumption}{Assumptions}
\Crefname{assumption}{Assumption}{Assumptions}
\crefname{algorithm}{Algorithm}{Algorithms}
\Crefname{algorithm}{Algorithm}{Algorithms}
\crefname{appendix}{App.}{Apps.}
\Crefname{appendix}{Appendix}{Appendices}
\crefname{subappendix}{App.}{Apps.}
\Crefname{subappendix}{Appendix}{Appendices}
\usepackage{float}
\usepackage{placeins}
\usepackage{array}
\usepackage[noend]{algorithmic}
\usepackage{nicematrix}
\newcommand{\singlename}{\textsc{Single-SyncOrd}}
\newcommand{\multiname}{\textsc{Multi-SyncOrd}}
\newcommand{\single}[1]{\textsc{Single-SyncOrd}\textsubscript{#1}}
\newcommand{\multi}[1]{\textsc{Multi-SyncOrd}\textsubscript{#1}}
\newcommand{\SLACEprox}{SLACE$_{\text{prox}}$}
\def\confName{CVPR}
\def\confYear{2027}

\title{In Sync, In Order: Synchronized Monotone Phases for Ordinal Contrastive Learning}

\author{Nagham Omar \qquad Avigdor Gal\\
{\small\raisebox{-0.2\height}{\includegraphics[height=1em]{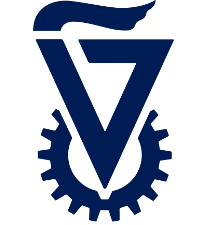}}\hspace{0.1em}Faculty of Data and Decision Sciences, Technion}\\
{\small nagham.omar@campus.technion.ac.il, avigal@technion.ac.il}}

\begin{document}
\maketitle

\input{fig/teaser}
\input{sec/0_abstract}
\input{sec/1_intro}
\input{sec/2_related}
\input{sec/3_problem}
\input{sec/6_experiments}
\input{sec/7_conclusion}

{
    \small
    \bibliographystyle{ieeenat_fullname}
    \bibliography{main}
}

\clearpage
\setcounter{page}{1}
\maketitlesupplementary
\appendix
\crefalias{section}{appendix}
\crefalias{subsection}{appendix}
\crefalias{subsubsection}{appendix}

\input{sec/X1_setup}
\input{sec/X2_theory}

\input{sec/X4_ablations}
\input{sec/X3_results}

\end{document}

%% file: preamble.tex
\usepackage[table]{xcolor}
\usepackage{nicematrix}

\usepackage{amsthm}
\usepackage{longtable}
\usepackage{multirow}
\usepackage{supertabular}

\usepackage{pifont}
\newcommand{\cmark}{\ding{51}}
\newcommand{\xmark}{\ding{55}}

\usepackage{cuted} %

\usepackage{currfile} %

\usepackage{caption} %

%% file: fig/teaser.tex
\begin{strip}
\centering
\includegraphics[width=\linewidth]{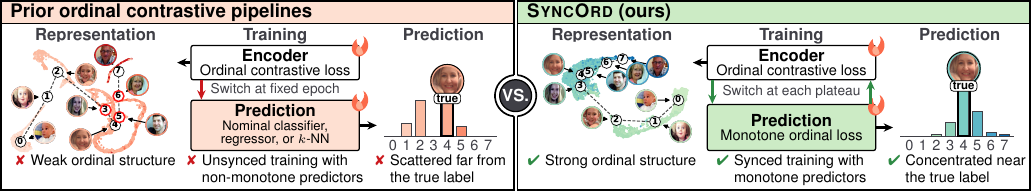}
\captionsetup{hypcap=false}
\captionof{figure}{Prior pipelines (left) switch once, at a preset epoch, to a non-monotone predictor and keep the last encoder. \method{} (right) switches at each plateau between phases trained with monotone losses and rolls each module back to its most ordinal state.}
\captionsetup{hypcap=true}
\label{fig:teaser}
\end{strip}

%% file: sec/0_abstract.tex
\begin{abstract}
Ordinal contrastive learning pulls together examples with close grades and pushes apart distant ones, but leaves the predictor to convention: an order-agnostic loss, a preset switch, joint training, or $k$-NN.
Existing methods miss ordering at two levels: the predictor has a non-monotone loss or none, and the encoder is kept at its last epoch or chosen by a loss or error, while the order of its representation peaks early and erodes.
We extend monotonicity to the representation, prove which contrastive losses satisfy it, and propose Synchronized Ordinal training (SyncOrd), a training pipeline for any ordinal contrastive loss that trains encoder and classifier in phases ended by a plateau of a weight or validation signal, switching once (Single-SyncOrd) or back and forth (Multi-SyncOrd), uses a monotone classification loss, and rolls each module back to its most ordinal state.
On eight image datasets, six held out from tuning, five losses, and five frozen vision and vision--language backbones, Multi-SyncOrd lowers the average mean absolute error and raises the rank correlation between embedding and label distances by up to $27\%$ and $39\%$ over the original protocols, improving both in all $25$ loss--backbone pairs, with higher accuracy.
Of SyncOrd's parts, the rollback keeps the representation ordinal, plateau-ended phases make predictions more ordinal than a preset switch, and switching back and forth bounds the cost of a mistimed switch.
\end{abstract}

%% file: sec/1_intro.tex
\section{Introduction}\label{sec:intro}
Grading disease severity in medical images, assessing the quality of a photograph, and estimating the age group of a face are all \emph{ordinal} tasks: each predicts a grade on an ordered scale~\cite{DBLP:conf/iccv/WangCCCCW23,DBLP:conf/eccv/DuZDL24,DBLP:conf/ijcai/DongYQWC025,DBLP:conf/cvpr/Pitawela0C25,DBLP:journals/corr/abs-2607-08109}.
In such tasks, not all errors are equal, since an error is worse the further the predicted grade is from the truth~\cite{DBLP:conf/cvpr/DiazM19,DBLP:conf/aaai/NachmaniGSSG25,DBLP:conf/cvpr/Pitawela0C25}, and the data are often imbalanced, with few examples of the most severe grades~\cite{DBLP:conf/isda/BaccianellaES09,DBLP:conf/ijcai/ChengYHWZZC023}.
One might expect vision foundation models to handle such tasks out of the box, since they provide general-purpose visual features that transfer without fine-tuning~\cite{DBLP:journals/tmlr/OquabDMVSKFHMEA24}.
However, such models do not capture the label order on their own. Vision--language models (VLMs), for example, predict ordinal grades poorly without training on the task~\cite{DBLP:conf/eccv/DuZDL24} and improve markedly once fine-tuned on ordinal rating data~\cite{DBLP:journals/corr/abs-2506-01738}.
Order must therefore be learned, but the backbone can stay frozen, since a light model trained on its features is cheap and already performs well across many vision tasks~\cite{DBLP:journals/tmlr/OquabDMVSKFHMEA24}.
Contrastive learning (CL) learns a representation that predictors and other tasks can reuse~\cite{DBLP:conf/icml/ChenK0H20,DBLP:conf/nips/KhoslaTWSTIMLK20}, and ordinal CL pulls together examples with equal or nearby grades and pushes apart distant ones, so the representation reflects the ordering~\cite{DBLP:conf/miccai/SaleemISHRSPLLG23,DBLP:conf/nips/ZhaCSYK23,DBLP:conf/miccai/BaekSWK24,DBLP:conf/cvpr/Pitawela0C25,DBLP:journals/corr/abs-2607-08109}, which lowers the error of the predictors trained on it~\cite{DBLP:conf/nips/ZhaCSYK23}, as do non-contrastive ordinal regularizers~\cite{DBLP:conf/icml/GongMT22,DBLP:conf/iclr/ZhangYMZY23}.
 
Yet an ordinal task uses the representation through a \emph{predictor}, a component that maps it to a grade: a linear probe~\cite{DBLP:conf/icml/ChenK0H20,DBLP:conf/nips/KhoslaTWSTIMLK20} or regressor~\cite{DBLP:conf/nips/ZhaCSYK23}, an MLP~\cite{DBLP:conf/miccai/SaleemISHRSPLLG23}, a classifier~\cite{DBLP:conf/cvpr/Pitawela0C25}, or a $k$-nearest-neighbor ($k$-NN) rule~\cite{DBLP:journals/corr/abs-2607-08109}.
When the predictor is trained, training has a \emph{classification phase} besides the representation phase, and its loss can reward moving probability to farther grades~\cite{DBLP:conf/aaai/NachmaniGSSG25}, even when the representation is ordered.
The label order must therefore hold at two levels: in the representation, where examples with closer grades should be more similar~\cite{DBLP:conf/nips/ZhaCSYK23}, so that every predictor can use it, and in the predictions, where probability should shift toward grades closer to the true one. \citet{DBLP:conf/aaai/NachmaniGSSG25} formalize the second as the \emph{monotonicity} of the classification loss.

While ordinal contrastive methods design the contrastive loss, the rest of the pipeline remains a convention (\cref{fig:teaser}, left): the representation is mapped to a grade by a nominal classifier, a regressor, or a $k$-NN rule, after a switch set in advance or with no switch~\cite{DBLP:conf/miccai/SaleemISHRSPLLG23,DBLP:conf/nips/ZhaCSYK23,DBLP:conf/cvpr/Pitawela0C25,DBLP:journals/corr/abs-2607-08109}, and each part loses order.
In the representation, the kept encoder has a weak ordinal structure: its order peaks early in training and erodes, but these pipelines keep the last encoder or one chosen by a training loss or an error, not by its order, and no property tells which contrastive losses keep this order.
In training, the switch never returns to the encoder~\cite{DBLP:conf/miccai/SaleemISHRSPLLG23,DBLP:conf/nips/ZhaCSYK23}, and the predictor's loss is non-monotone: cross-entropy (CE) treats grades as unordered~\cite{DBLP:conf/aaai/NachmaniGSSG25,DBLP:conf/cvpr/Pitawela0C25}, a regressor predicts no distribution over grades, and a threshold-based loss such as CORN~\cite{DBLP:journals/paa/ShiCR23} is CE, up to a constant on the distribution it implies.
In the predictions, probability spreads to grades far from the true one, and ordinal and CE-trained classifiers favor frequent grades~\cite{DBLP:conf/ijcai/ChengYHWZZC023}.
This suggests synchronizing the two modules: training each with a loss that respects the order and keeping the most ordinal state of each.
Schedules that switch between training objectives exist in other settings, but they are set in advance~\cite{DBLP:journals/tmlr/VompaTV26,DBLP:conf/iccv/HouZWZ23}; closest to our work, in active learning, \citet{omar2026train} switch between training strategies when a training signal stabilizes, but only once and in one direction.
 
In this work, we introduce \emph{\textbf{Sync}hronized \textbf{Ord}inal training} (\method{}; \cref{fig:teaser}, right)\footnote{Code: \href{https://github.com/naghamo/SyncOrd}{\raisebox{-0.15\height}{\includegraphics[height=0.9em]{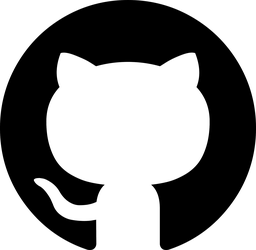}}\,\texttt{github.com/naghamo/SyncOrd}}. Paper page: \href{https://naghamo.github.io/syncord.io/}{\raisebox{-0.15\height}{\includegraphics[height=0.9em]{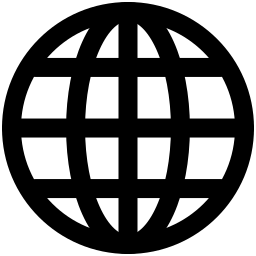}}}},  a training pipeline for any ordinal contrastive loss that trains an encoder on frozen foundation model features and a classifier in separate phases, in no more epochs than training the two in sequence.
The classifier uses a monotone, balance-sensitive loss, which penalizes errors on rare grades more, and we extend monotonicity to the representation, where similarity should shift toward examples with closer grades, and prove which ordinal contrastive losses satisfy it.
At each switch, a rollback returns the trained module to its most ordinal state so far, selecting by order, not by a loss or error, so the classifier is fitted to the encoder before its order erodes.
The switches follow one of two policies, \singlename{}, which switches once from the encoder to the classifier, or \multiname{}, which returns to the encoder, samples examples by the classifier's ordinal error, and refits the classifier to the improved representation, keeping the two modules in sync.
Both policies must decide when each phase ends, so we compare three \emph{triggers}, which end it during training at a plateau of the module's weights or of its validation performance, or, like a preset switch, after a fixed length.
Returning to the encoder makes this choice less critical: against the best fixed switch of each setting, known only in hindsight, \multiname{} loses at most $12\%$--$21\%$ under every trigger and \singlename{} up to $97\%$, and with the weight trigger, which times the switches without labels, they lose at most $12\%$ and $14\%$.

\textbf{Our contributions} are fourfold:
\begin{itemize}
\item We locate where ordinal CL pipelines lose order, in a non-monotone classification phase and in an encoder not selected by the order of its representation (\cref{sec:problem}).
\item We extend monotonicity to the representation and prove when ordinal contrastive losses satisfy it (\cref{thm:catalog}).
\item We propose \method{}, whose monotone classification loss, plateau-ended phases, and order-based rollback each address one way the order is lost (\cref{sec:method}).
\item We evaluate \method{} on eight image datasets, five contrastive losses, and five frozen backbones, find that the order of the representation peaks early in training and erodes and that selecting the encoder by order preserves it, and show that \method{} makes both levels significantly more ordinal (\cref{sec:experiments}). On the six held-out datasets, \multiname{} lowers the average mean absolute error (AMAE) by up to $27\%$ and raises the rank correlation between embedding and label distances ($\rho_{\text{emb}}$) by up to $39\%$ over the original protocols, improving both in all $25$ loss--backbone pairs with every trigger and raising accuracy (Acc) by $6\%$. Against a preset switch with the same classification loss, the gains remain $14\%$ in AMAE and $23\%$ in $\rho_{\text{emb}}$, so they stem from the full training pipeline and not from the loss alone.
\end{itemize}

%% file: sec/2_related.tex
\section{Related Work}\label{sec:related}
\paragraph{Ordinal classification.}
Ordinal classification, also called ordinal regression~\cite{DBLP:conf/iccv/WangCCCCW23,DBLP:conf/aaai/NachmaniGSSG25}, is commonly cast as binary threshold decisions (CORAL~\cite{DBLP:journals/prl/CaoMR20}, CORN~\cite{DBLP:journals/paa/ShiCR23}), as regression against fixed thresholds (THOR)~\cite{DBLP:journals/corr/abs-2205-04864}, as a cumulative link model~\cite{DBLP:journals/pr/KookHHDS22}, or as classification with a unimodal output distribution, such as the binomial loss~\cite{DBLP:conf/icml/BeckhamP17}. Losses can also use soft labels that decay with the distance between grades (SORD)~\cite{DBLP:conf/cvpr/DiazM19} or weight the loss by that distance, alone (OLL)~\cite{DBLP:conf/coling/CastagnosMD22} or blended with CE~\cite{DBLP:conf/acl/KasaGGRPBM24}.
Other approaches learn probabilistic~\cite{DBLP:conf/cvpr/0001HLF021} or ordered embeddings~\cite{DBLP:conf/nips/LeeSK22}, compare with reference instances~\cite{DBLP:conf/cvpr/ShinL022}, predict label sequences~\cite{DBLP:conf/iccv/WangCCCCW23}, or match images to rank prompts with VLMs~\cite{DBLP:conf/nips/0001HZTL0L22,DBLP:conf/eccv/DuZDL24}.
\citet{DBLP:conf/aaai/NachmaniGSSG25} show that CE, SORD, and OLL are not prediction monotone and propose two losses that are, SLACE and its balance-sensitive variant \SLACEprox{}, which uses a distance derived from class frequencies.

\paragraph{Ordinal contrastive learning.}
Supervised CL (SupCon)~\cite{DBLP:conf/nips/KhoslaTWSTIMLK20} extends CL~\cite{DBLP:conf/icml/ChenK0H20} to labeled data but treats all other classes as equally dissimilar.
Ordinal contrastive losses instead make the attraction or repulsion of a pair depend on the distance between their labels~\cite{DBLP:conf/miccai/SaleemISHRSPLLG23,DBLP:conf/nips/ZhaCSYK23,DBLP:conf/miccai/BaekSWK24,DBLP:conf/cvpr/Pitawela0C25,DBLP:journals/corr/abs-2607-08109}, as do related losses for continuous and imbalanced targets~\cite{DBLP:conf/icml/GongMT22,DBLP:conf/iclr/KeramatiME24,DBLP:conf/miccai/SaeedRMANY24,DBLP:journals/pami/WangDBL26,DBLP:journals/mia/WuDCZZ26}.
SCOL~\cite{DBLP:conf/miccai/SaleemISHRSPLLG23} stops its encoder training early on its loss and then fits a regression head; RnC~\cite{DBLP:conf/nips/ZhaCSYK23} shows that its loss orders the representation when the loss is low enough, measures this order by the rank correlation we adopt as $\rho_{\text{emb}}$, and fits a regressor on the frozen encoder; CLOC~\cite{DBLP:conf/cvpr/Pitawela0C25} trains a CE classifier jointly with its multi-margin N-pair (MMNP) loss; ConOrd~\cite{DBLP:journals/corr/abs-2607-08109} predicts by $k$-NN over stored training examples.
OCL~\cite{DBLP:conf/miccai/BaekSWK24} trains no predictor on its embeddings but uses them to impute missing features and evaluates separate classifiers on the imputed inputs.
None of these predictors is trained with a monotone loss or accounts for grade imbalance, although ordinal data are often imbalanced~\cite{DBLP:conf/isda/BaccianellaES09,DBLP:conf/ijcai/ChengYHWZZC023}, and none of these methods selects its encoder by the order of its representation: their stopping rules, where stated, follow a training loss or accuracy~\cite{DBLP:conf/miccai/SaleemISHRSPLLG23,DBLP:conf/cvpr/Pitawela0C25} or a fixed number of epochs~\cite{DBLP:conf/nips/ZhaCSYK23,DBLP:conf/miccai/BaekSWK24}.
They also judge the representation through the error of their predictions or through visualizations of its embeddings; only RnC also measures the order of the embeddings themselves.

\paragraph{Training schedules.}
Contrastive representations are usually evaluated by a linear probe on the frozen encoder~\cite{DBLP:conf/icml/ChenK0H20,DBLP:conf/nips/KhoslaTWSTIMLK20}, and retraining only the classifier helps under class imbalance~\cite{DBLP:conf/iclr/KangXRYGFK20}. Fine-tuning after a linear probe refines the encoder once, with the head attached~\cite{DBLP:conf/iclr/KumarRJ0L22}.
Other works combine a contrastive and a classification objective with a fixed weight~\cite{DBLP:conf/iclr/GunelDCS21} or a schedule set in advance, shifting the weight with the epoch~\cite{DBLP:conf/cvpr/00230W0W21,DBLP:journals/tmlr/VompaTV26,DBLP:journals/corr/abs-2603-14075}.
Closer to our setting, CLOC freezes its margins once training accuracy reaches a threshold~\cite{DBLP:conf/cvpr/Pitawela0C25}, and \citet{omar2026train} switch from retraining to fine-tuning when a training signal stabilizes, normalizing the signal by its scale in an ablation.
Learning-rate drops at a plateau~\cite{DBLP:conf/cvpr/HeZRS16} and early stopping~\cite{DBLP:series/lncs/Prechelt12} also react to a training signal, but slow or stop all training, and early stopping restores the best validation state only once, at the end.

To our knowledge, we are the first to extend monotonicity to the representation, proving which contrastive losses satisfy it, and \method{} is the first training pipeline for ordinal CL that combines a monotone, balance-sensitive predictor loss, plateau-ended phases that can return to the encoder, and a rollback to the most ordinal state.

%% file: sec/3_problem.tex
\section{Problem Formulation}\label{sec:problem}
In this section, we formalize the two levels at which the label order must hold.
We first introduce the models that produce them, a representation model and a classification model (\cref{sec:setup}), then state the problem of aligning both levels with this order (\cref{sec:problem_def}), and finally define when a loss respects it (\cref{sec:misalignment}).

\subsection{Model}\label{sec:setup}
Let $\mathcal{D}=\{(x_i,y_i)\}_{i=1}^{n}$ be a dataset of inputs $x_i$ (\eg, images) and ordinal labels $y_i\in\mathcal{Y}=\{1,\dots,K\}$, also called \emph{grades}, ordered as $1\prec\cdots\prec K$.

The \emph{representation model} maps an input to a representation $h$ through a pretrained \emph{backbone} with fixed weights (\eg, ResNet-50~\cite{DBLP:conf/cvpr/HeZRS16}) followed by a trainable \emph{encoder} with parameters $\theta$. A trainable \emph{projection head} with parameters $\psi$ then maps $h$ to an embedding $z$, and both are trained with a contrastive loss $\mathcal{L}_{\text{ctr}}(\theta,\psi)$ on $z$.

The \emph{classification model} is a linear \emph{classifier} with parameters $(W,b)$ that maps $h$ to probabilities over the grades, $p(x)=\mathrm{softmax}(Wh+b)$, where $p_c(x)$ is the probability of grade $c\in\mathcal{Y}$, and is trained with a classification loss $\mathcal{L}_{\text{cls}}(W,b)$. The \emph{predictor} is the part that turns the representation into a grade.

Following the linear-probe protocol of contrastive learning~\cite{DBLP:conf/nips/KhoslaTWSTIMLK20,DBLP:conf/icml/ChenK0H20}, the classifier takes $h$ as input instead of $z$, since \citet{DBLP:conf/icml/ChenK0H20} found the layer before the projection head better for linear classification.
Training runs for $E$ epochs under a phase schedule $\mathbf{s}=(s_1,\dots,s_E)$ that assigns each epoch to an \emph{encoder phase} (\textsc{Enc}), which minimizes $\mathcal{L}_{\text{ctr}}$ with $(W,b)$ frozen, or a \emph{classification phase} (\textsc{Cls}), which minimizes $\mathcal{L}_{\text{cls}}$ with $(\theta,\psi)$ frozen, so the two phases never share a gradient step.

\subsection{Problem Definition}\label{sec:problem_def}

We address the choice of the classification loss $\mathcal{L}_{\text{cls}}$ and the schedule $\mathbf{s}$, so that both the representation and the predictions become more ordinal without losing quality at either level.
Existing ordinal contrastive methods choose both in one of three ways.
(i)~\textsc{TwoStage} training~\cite{DBLP:conf/miccai/SaleemISHRSPLLG23,DBLP:conf/nips/ZhaCSYK23} switches, as in the linear-probe protocol~\cite{DBLP:conf/icml/ChenK0H20,DBLP:conf/nips/KhoslaTWSTIMLK20}, at a preset epoch $N$ or by early stopping on the contrastive loss, so its schedule $\mathbf{s}$ is $N$ \textsc{Enc} epochs followed by $E-N$ \textsc{Cls} epochs,
with a regression or threshold-based loss~\cite{DBLP:journals/paa/ShiCR23} as $\mathcal{L}_{\text{cls}}$.
(ii)~\textsc{Joint} training~\cite{DBLP:conf/cvpr/Pitawela0C25} trains both modules in every step, minimizing $\mathcal{L}_{\text{ctr}}$ and a CE loss.
(iii)~\textsc{Encoder-only} training has no $\mathcal{L}_{\text{cls}}$ and predicts by $k$-NN~\cite{DBLP:journals/corr/abs-2607-08109} or defines no predictor on its embedding~\cite{DBLP:conf/miccai/BaekSWK24}.
For all methods, the classification loss is either missing or not prediction monotone (\cref{lem:py_only}), and the encoder is kept at the last epoch or chosen by a loss or a prediction error, not by the order of its representation, so we first state the choice of $\mathcal{L}_{\text{cls}}$ and $\mathbf{s}$ by the order at both levels as an offline problem.

\begin{problem}[Ordinality-Aligned Training]\label{prob:align}
Given $\mathcal{L}_{\text{ctr}}$, find a pipeline $\pi=(\mathcal{L}_{\text{cls}},\mathbf{s})$ that maximizes the ordinality and preserves the quality at both the prediction and the representation levels:
\begin{equation}
\begin{aligned}
&\max_{\pi}\ O_{\text{pred}}(F_\pi)+\beta\,O_{\text{rep}}(F_\pi)\\
&\ \text{s.t.}\ \ Q_{\text{pred}}(F_\pi)\ge\max_{\pi'}Q_{\text{pred}}(F_{\pi'})-\delta,\\
&\ \phantom{\text{s.t.}}\ \ Q_{\text{rep}}(F_\pi)\ge\max_{\pi'}Q_{\text{rep}}(F_{\pi'})-\delta,
\end{aligned}
\label{eq:align}
\end{equation}
where $F_\pi=(\theta,\psi,W,b)$ is the final model trained with $\pi$; $O_{\text{pred}}$ and $O_{\text{rep}}$ measure the ordinality of the predictions and of the representation, oriented so that higher is better (\eg, the negative AMAE and $\rho_{\text{emb}}$); $Q_{\text{pred}}$ and $Q_{\text{rep}}$ measure their quality (\eg, Acc and $k$-NN Acc); $\beta\ge0$ weighs the two levels, and $\delta\ge0$ is a tolerance.
\end{problem}

Since $\beta$ depends on the task, we also compare pipelines in a way that holds for every $\beta$.

\begin{definition}[Ordinal Dominance]\label{def:dominance}
A pipeline $\pi'$ \emph{ordinally dominates} a pipeline $\pi$ with the same backbone, data, and $\mathcal{L}_{\text{ctr}}$ if $O_{\text{pred}}(F_{\pi'})\ge O_{\text{pred}}(F_\pi)$ and $O_{\text{rep}}(F_{\pi'})\ge O_{\text{rep}}(F_\pi)$, with one inequality strict, while $Q_{\text{pred}}(F_{\pi'})\ge Q_{\text{pred}}(F_\pi)-\delta$ and $Q_{\text{rep}}(F_{\pi'})\ge Q_{\text{rep}}(F_\pi)-\delta$.
\end{definition}

Every term in \cref{eq:align} depends on the final model $F_\pi$, so \cref{prob:align} can only be solved offline, with a full training run for each candidate loss and each of the $2^E$ schedules.
We therefore fix $\mathcal{L}_{\text{cls}}$ by the properties it must satisfy (\cref{sec:misalignment}) and an ablation over candidate losses (\cref{sec:supp_loss}), and choose $\mathbf{s}$ online, during a single run.

\begin{problem}[Online Switching]\label{prob:online}
Given $\mathcal{L}_{\text{cls}}$, find a \emph{switching policy} $\sigma$ that decides after each epoch $e$ which phase to train next, $s_{e+1}=\sigma(H_e)\in\{\textsc{Enc},\textsc{Cls}\}$, from the \emph{training history} $H_e$, the phases and monitored signals up to epoch $e$, starting from $s_1=\textsc{Enc}$, so that its final model comes close to the best schedule of \cref{prob:align}.
\end{problem}

\subsection{Ordinal Monotonicity}\label{sec:misalignment}\label{prop:mono}

Grades are compared by an ordinal distance $d$, \eg, $d(y,y')=|y-y'|$, and a loss respects the order if moving predicted probability, or embedding similarity, from an ordinally farther grade to a closer one lowers the loss.
We state this at both levels.

\begin{definition}[Prediction Monotonicity, a local form of {\cite[Property~1]{DBLP:conf/aaai/NachmaniGSSG25}}]\label{def:pred_mono}
Fix an example $(x,y)\in\mathcal{D}$ and let $p=p(x)$.
Fix grades $u,v\in\mathcal{Y}$ with $d(u,y)<d(v,y)$ and $p_v>0$.
For $\eta>0$, let $p'$ equal $p$ except $p'_u=p_u+\eta$ and $p'_v=p_v-\eta$, \ie, probability $\eta$ is moved from the farther grade $v$ to the closer grade $u$.
A classification loss $\mathcal{L}(\cdot\,;y)$ is \emph{prediction monotone} if there exists $\eta_0\in(0,p_v]$ such that $\mathcal{L}(p';y)<\mathcal{L}(p;y)$ for all $0<\eta<\eta_0$.
\end{definition}

\begin{definition}[Embedding Monotonicity]\label{def:emb_mono}
Fix a batch $B\subseteq\mathcal{D}$ and an \emph{anchor} $i\in B$, and let $r=(r_a)_{a\in B\setminus\{i\}}$ collect its similarities $r_a$ to the other examples $a$ of the batch, under the similarity that the loss uses (\eg, $r_a=z_i^\top z_a$).
Fix examples $j,l\in B\setminus\{i\}$ with $d(y_j,y_i)<d(y_l,y_i)$ and $r_l\ge r_j$.
For $\eta>0$, let $r'$ equal $r$ except $r'_j=r_j+\eta$ and $r'_l=r_l-\eta$, \ie, similarity $\eta$ is moved from the farther example $l$ to the closer example $j$.
A contrastive loss $\mathcal{L}(\cdot\,;i)$ is \emph{embedding monotone} if there exists $\eta_0>0$ such that $\mathcal{L}(r';i)<\mathcal{L}(r;i)$ for all $0<\eta<\eta_0$.
\end{definition}

Unlike \cref{def:pred_mono}, \cref{def:emb_mono} tests only pairs whose similarities are tied or in the wrong order ($r_l\ge r_j$), so it asks that an order violation or a tie is never locally preferred.
It is also stated per anchor, so it does not account for the terms in which $j$ or $l$ is itself the anchor, which the perturbation also changes (\cref{sec:supp_proofs}).
Each definition concerns a single loss, and training keeps the two losses apart, since the two phases never share a gradient step.
By this \emph{phase separation}, for any schedule $\mathbf{s}$, if $\mathcal{L}_{\text{cls}}$ is prediction monotone and $\mathcal{L}_{\text{ctr}}$ is embedding monotone, every \textsc{Cls} and every \textsc{Enc} epoch optimizes an \emph{order-respecting} objective, a mean of terms of a single monotone loss.
Phase separation concerns the objectives, not the learned model.

\begin{theorem}[Monotonicity of Ordinal Losses]\label{thm:catalog}
CE, weighted CE (wCE), CORN, and the binomial loss are not prediction monotone, and SupCon is not embedding monotone.
SCOL and RnC are embedding monotone wherever they are defined, while OCL, ConOrd, and MMNP are embedding monotone only under conditions.
\end{theorem}
The conditions restrict the similarities $r$ of \cref{def:emb_mono}, \eg, for OCL, $r_a\ge0$ for every $a$ with $y_a\neq y_i$; for ConOrd, $r_l$ not much larger than $r_j$ when $y_j=y_i$; and for MMNP, $y_j$ and $y_l$ on the same side of $y_i$ (\cref{sec:supp_proofs}).
\Cref{tab:supp_mono} (\cref{sec:supp_mono}) covers further losses.

\section{\method{}}\label{sec:method}

\method{} sets both parts of the pipeline $\pi=(\mathcal{L}_{\text{cls}},\mathbf{s})$ of \cref{prob:align}. It trains the classifier with a monotone, balance-sensitive loss and switches between the encoder and classification phases, each ending at a plateau of a signal of its module or after a fixed length, after which the module is rolled back to its most ordinal validation state.
Each switch \emph{syncs} the two modules, which gives \method{} its name.
The classifier is fitted to the representation after each encoder phase, and when training returns to the encoder, the encoder samples examples by the fitted classifier's ordinal error.
We describe in turn the classification phase, the two switching policies, the plateau test and the triggers, and the rollback; \cref{alg:method} in \cref{sec:supp_alg} gives the full procedure.

\paragraph{Ordinal classification phase.}\label{sec:step1}
We require $\mathcal{L}_{\text{cls}}$ to have the two properties formalized by~\citet{DBLP:conf/aaai/NachmaniGSSG25}: \emph{prediction monotonicity} (\cref{def:pred_mono}) and \emph{balance-sensitivity}, under which moving the prediction away from a rare grade increases the loss more than moving it away from a frequent one, which addresses the imbalance that ordinal data often have.
With an embedding-monotone $\mathcal{L}_{\text{ctr}}$, both phases then optimize order-respecting objectives (\cref{prop:mono}).
\SLACEprox{} satisfies both properties~\cite{DBLP:conf/aaai/NachmaniGSSG25}, with prediction monotonicity taken with respect to a distance derived from grade frequencies instead of $|y-y'|$, which orders the grades on each side of the true one as $|y-y'|$ does, and our ablation over candidate losses also selects it (\cref{sec:supp_loss}).

\paragraph{Switching policies.}
The second part of $\pi$, the schedule $\mathbf{s}$, is set online (\cref{prob:online}) by a switching policy, defined by the phase transitions it allows and by a \emph{trigger}, the rule that ends its phases (defined below).
The two policies below give the two forms of \method{}.

\paragraph{Single-sync.}
The \emph{single-sync} policy of \singlename{} switches once, from \textsc{Enc} to \textsc{Cls} (\cref{fig:switch_single}), so its schedule is determined by its last \textsc{Enc} epoch $e^\ast$, the \emph{switch epoch}:
\begin{equation}
s_e=
\begin{cases}
\textsc{Enc}, & e\le e^\ast,\\
\textsc{Cls}, & e>e^\ast,
\end{cases}
\qquad e=1,\dots,E.
\label{eq:one_way}
\end{equation}
\textsc{TwoStage} is the special case in which $e^\ast$ is preset or set by early stopping on the contrastive loss, while \singlename{} sets $e^\ast$ by its trigger and rolls the encoder back before the classification phase.

\input{fig_tex/switch_single}

\paragraph{Multi-sync.}
The \emph{multi-sync} policy of \multiname{} can also switch back from \textsc{Cls} to \textsc{Enc} and then return to \textsc{Cls} to refit the classifier, repeating this cycle until epoch $E$ (\cref{fig:switch_multi}).
Its schedule is determined by the switch epochs $0=e^\ast_0<e^\ast_1<\dots<e^\ast_J=E$ that separate its $J$ phases, with $J$ even since training starts with \textsc{Enc} and ends with \textsc{Cls}:
\begin{equation}
s_e=
\begin{cases}
\textsc{Enc}, & e^\ast_{j-1}<e\le e^\ast_j,\ j \text{ odd},\\
\textsc{Cls}, & e^\ast_{j-1}<e\le e^\ast_j,\ j \text{ even},
\end{cases}
\qquad e=1,\dots,E,
\label{eq:two_way}
\end{equation}
and the single-sync policy is the special case $J=2$, with $e^\ast=e^\ast_1$.

To let the encoder benefit further when training returns to it, the fitted classifier guides which examples the next encoder phase sees.
At the start of every \textsc{Enc} phase after the first, which samples uniformly since no classifier has been fitted yet, the frozen classifier weights each training example $(x,y)$ by $1+\lambda\,|\hat y(x)-y|/(K{-}1)$, where $\hat y(x)$ is its predicted grade and $\lambda\ge0$ scales the ordinal error, and the contrastive loss samples examples in proportion to these weights.
No gradient of $\mathcal{L}_{\text{cls}}$ reaches the encoder, so every epoch still optimizes a single loss (\cref{prop:mono}).

\input{fig_tex/switch_multi}

\paragraph{Plateau test.}
Under either policy, a phase can end at a plateau of a \emph{signal} $S_e$ of the module it trains, computed after each epoch $e$.
The signal is an encoder signal in \textsc{Enc} phases, computed from the encoder or its embeddings $z$, and a classifier signal in \textsc{Cls} phases, computed from the classifier or its predictions.
From a phase's second epoch on, the change of the signal is $\Delta S_e=\lVert S_e-S_{e-1}\rVert$.
Since signals differ in scale, we divide each change by a scale $\nu$ after a warm-up of $e_0$ epochs (\cref{sec:supp_implementation}) and use the relative change $\bar{\Delta}S_e=\Delta S_e/\nu$.

\begin{definition}[Phase Plateau]\label{def:stab}
Each phase type $\tau\in\{\textsc{Enc},\textsc{Cls}\}$ has a threshold $\varepsilon_\tau>0$, a patience $k_\tau\in\mathbb{N}$, and a maximum length, the \emph{fallback} $L_\tau\in\mathbb{N}$.
The $j$-th phase, which starts after epoch $e^\ast_{j-1}$ and is the $m_j=\lceil j/2\rceil$-th of its type, uses, for a decay $\gamma\ge0$ and signs $a_\tau,b_\tau\in\{-1,1\}$,
{\small
\begin{equation}
\varepsilon_j=\varepsilon_\tau\,m_j^{a_\tau\gamma},\qquad k_j=\big\lceil k_\tau\,m_j^{b_\tau\gamma}\big\rceil,\qquad L_j=\big\lceil L_\tau\,m_j^{-\gamma}\big\rceil,
\label{eq:schedule}
\end{equation}
}
and its signal plateaus at
{\small
\begin{equation}
\hat{e}_j=\min\Big\{e\ge e^\ast_{j-1}+\max(k_j{+}1,e_0)\ \Big|\ \max_{e-k_j<e'\le e}\bar{\Delta}S_{e'}<\varepsilon_j\Big\},
\label{eq:stab}
\end{equation}
}
the first epoch after the warm-up at which the relative change has stayed below $\varepsilon_j$ for $k_j$ consecutive epochs.
The phase ends at the plateau of its signal or after $L_j$ epochs, whichever comes first:
{\small
\begin{equation}
e^\ast_j=\min\big(\hat{e}_j,\ e^\ast_{j-1}+L_j\big).
\label{eq:switch}
\end{equation}
}
\end{definition}

With each return to a module, \cref{eq:schedule} lowers the fallback, since the module starts already trained, and changes the threshold and patience, in a direction chosen per phase type (\cref{sec:supp_design}). The single-sync policy has one \textsc{Enc} phase, $m_1=1$, so its threshold, patience, and fallback are the constants $\varepsilon_{\textsc{Enc}}$, $k_{\textsc{Enc}}$, and $L_{\textsc{Enc}}$.
The plateau test extends the stabilization point of~\citet{omar2026train}, restarting with its own scale in every phase, adding a fallback, and adapting with each return, so our policies can switch both ways.

\paragraph{Triggers.}
We consider three triggers.
A \emph{weight} trigger (W) ends a phase at a plateau of a signal computed from the weights of the trained module, so it needs no labels.
A \emph{validation} trigger (V) ends a phase at a plateau of a signal computed on a held-out validation split.
Under either trigger, a phase ends at the plateau of its signal or at the fallback, whichever comes first (\cref{eq:switch}), and training then switches to the other phase type if the policy allows it.
A \emph{fixed} trigger (F) uses no signal and ends every phase at its fallback, so under single-sync it switches at the preset epoch $e^\ast$, as \textsc{TwoStage} does at $N$.
Combining the two policies with the three triggers gives six variants of \method{}, named with the trigger as subscript, \eg, \single{W} is \singlename{} with a weight trigger and \multi{V} is \multiname{} with a validation trigger.
A trigger can also combine both signals, ending a phase when both or either plateau (\cref{sec:supp_combined}).

\paragraph{Rollback.}
At each switch, the module just trained is rolled back to its most ordinal state on the validation split so far: under single-sync, its best epoch in that phase; under multi-sync, the encoder to its best epoch over all its phases, so an encoder phase that does not improve returns to the encoder it started from, and the classifier to its best epoch among those trained on the current encoder, since a classifier trained on an earlier encoder may not suit the current one.
The rollback uses the validation split under every trigger, so W times the switches without labels, but \method{} still needs a labeled validation split (\cref{sec:supp_limitations}).

%% file: fig_tex/switch_single.tex
\begin{figure}[H]
\centering
\includegraphics[width=\columnwidth]{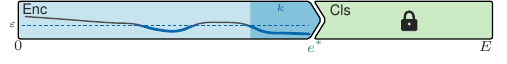}
\caption{Single-sync: one switch, at the encoder plateau.}
\label{fig:switch_single}
\end{figure}

%% file: fig_tex/switch_multi.tex
\begin{figure}[H]
\centering
\includegraphics[width=\columnwidth]{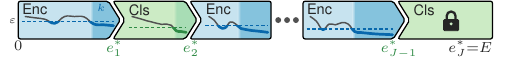}
\caption{Multi-sync: a switch at each plateau of either phase.}
\label{fig:switch_multi}
\end{figure}

%% file: sec/6_experiments.tex
\section{Experiments}\label{sec:experiments}
 
We evaluate \method{} on eight ordinal image datasets, five ordinal contrastive losses, and five backbones.
After the setup (\cref{sec:exp_setup}), the results (\cref{sec:res}) establish three claims:
\begin{itemize}
\item \method{} makes both levels more ordinal than the original protocols without losing quality at either level.
\item \method{}'s parts each contribute to its ordinality, and removing or replacing any one makes it less ordinal at one level or both.
\item \multiname{} is more robust to the choice of trigger than \singlename{}, and a plateau trigger makes the predictions more ordinal than a fixed length.
\end{itemize}

\input{tables/main_results}

\subsection{Experimental Setup}\label{sec:exp_setup}

\paragraph{Datasets.}
We use eight ordinal image datasets that vary in task, number of grades, size, and balance (\cref{tab:datasets_main}).
Every experiment uses five seeds, each with its own stratified, source-grouped $60/20/20$ split (\cref{sec:supp_datasets}).

 \begin{table}[t]
\centering\scriptsize\setlength{\tabcolsep}{4pt}
\caption{Datasets: grades $K$, size $|\mathcal{D}|$, and imbalance.}
\label{tab:datasets_main}
\begin{tabular}{@{}cllrrc@{}}
\toprule
& Dataset & Task & $K$ & $|\mathcal{D}|$ & Imbalanced \\
\midrule
\multirow{6}{*}{Held out}
& LIMUC~\cite{polat2023improving} & ulcerative colitis & 4 & 11{,}277 & \cmark \\
& ICDAR-2021~\cite{DBLP:conf/icdar/SeuretNRWSM0C21} & manuscript dating & 5 & 13{,}810 & \xmark \\
& KonIQ-10k~\cite{DBLP:journals/tip/HosuLSS20} & image quality & 5 & 10{,}073 & \xmark \\
& EyePACS~\cite{cuadros2009eyepacs} & diabetic retinopathy & 5 & 35{,}108 & \cmark \\
& Adience~\cite{DBLP:journals/tifs/EidingerEH14} & age group & 8 & 17{,}393 & \cmark \\
& UTKFace~\cite{DBLP:conf/cvpr/ZhangSQ17} & age group & 16 & 23{,}705 & \cmark \\
\midrule
\multirow{2}{*}{Tuning}
& APTOS 2019~\cite{aptos2019-blindness-detection} & diabetic retinopathy & 5 & 3{,}662 & \cmark \\
& Knee OA~\cite{DBLP:journals/cmig/ChenGSAY19} & knee osteoarthritis & 5 & 8{,}260 & \cmark \\
\bottomrule
\end{tabular}
\end{table}

\paragraph{Models and losses.}
A frozen backbone embeds each image: DINOv2-base~\cite{DBLP:journals/tmlr/OquabDMVSKFHMEA24}, ResNet-50~\cite{DBLP:conf/cvpr/HeZRS16}, or one of three VLMs, Qwen3.5-2B-Base~\cite{qwen35}, Gemma-4-E2B~\cite{team2026gemma}, and Llama-3.2-11B-Vision-Instruct~\cite{llama32}.
An MLP encoder produces $h$, a linear projection head maps it to the embedding $z$, and a linear classifier takes $h$ as input (\cref{sec:supp_implementation}).
$\mathcal{L}_{\text{ctr}}\in\{\text{SCOL},\text{OCL},\text{MMNP},\text{ConOrd},\text{RnC}\}$ and $\mathcal{L}_{\text{cls}}=$~\SLACEprox{} (\cref{sec:step1}).
Training runs for $E{=}120$ epochs, the last $10$ always a classification phase.
 
\paragraph{Metrics and statistics.}
We measure the ordinality of the predictions by AMAE~\cite{DBLP:conf/isda/BaccianellaES09} and of the representation by $\rho_{\text{emb}}$, and their quality by Acc and by $k$-NN Acc with $5$ neighbors in $z$.
Seed-averaged results are tested with Wilcoxon signed-rank tests over the $30$ (backbone, dataset) \emph{cells} at $p<0.05$ with Holm correction, one-sided against baselines and two-sided between variants (\cref{sec:supp_protocol}).
A \emph{setting} is a (backbone, dataset, loss) triple, and a gain is the relative change of the mean over datasets, with its range and count over the $25$ (loss, backbone) pairs.
 
\paragraph{Compared methods.}
In the six variants of \method{} (\cref{sec:method}), the weight trigger (W) monitors the change of the mean spectral exponent $\Delta\alpha$~\cite{DBLP:journals/jmlr/MartinM21} of the trained module's weights in both phase types, and the validation trigger (V) monitors validation $\rho_{\text{emb}}$ in encoder phases and AMAE in classification phases.
The fallback is $90$ epochs under single-sync, so \single{F} switches at epoch $90$, and $30$ epochs for both phase types under multi-sync, shrinking with each return.
These choices and all other parameters are tuned on the two tuning datasets (\cref{sec:supp_implementation,sec:supp_design}).
We compare the variants with each loss in its original protocol, with its own predictor, early stopping, and checkpoint, and predict the grades of OCL, which defines no predictor, by $k$-NN, as ConOrd does.
To show what the loss and what the schedule of \method{} each add, we run two schedules without rollback, each with CE as a control and with \SLACEprox{}: \textsc{TwoStage}, which trains the encoder for $90$ epochs and then the classifier, and \textsc{EarlyStop}, which ends the encoder phase after $10$ epochs without improvement in validation $\rho_{\text{emb}}$ (\cref{sec:supp_baselines}).
Further pipelines are evaluated in \cref{sec:supp_results}.
 
\subsection{Results}\label{sec:res}

\input{fig_tex/pred_examples}
\paragraph{More ordinal at both levels.}
Against the original protocols, \multi{W} lowers AMAE by $10.1\%$ and \multi{V} raises $\rho_{\text{emb}}$ by $19.4\%$ ($p<10^{-6}$; \cref{tab:main_results}).
Both gains hold in all $25$ (loss, backbone) pairs ($4.5\%$--$27.0\%$ in AMAE, $2.7\%$--$38.7\%$ in $\rho_{\text{emb}}$) and on every backbone and held-out dataset (\cref{sec:supp_full}), and they persist with a fine-tuned backbone and under $13$ changes to the training setup (\cref{sec:supp_scope}).
Acc and $k$-NN Acc also rise over the original protocols, both by $5.5\%$, so the gains meet the quality constraint of \cref{prob:align}.
Qualitatively, in the embeddings of \cref{fig:umap_pred}, the original protocols leave three of eight grade centroids of ConOrd on Adience out of order and the SCOL grade clusters on EyePACS diffuse and close, while \multi{V} orders and separates both; in the predictions, the distributions of CLOC fall from their peak but rise at far age groups, while those of \multi{V} stay near the true age group.
Quantitatively, the trained models of \multiname{} follow both monotonicity properties (\cref{sec:supp_theory_emp}), ordering $76\%$ of the anchor triplets by label distance, vs.\ at most $73\%$ for the baselines, and, on the MMNP runs, giving distributions that decrease from their peak for $68\%$--$69\%$ of examples, vs.\ $30\%$ for CLOC (\cref{thm:catalog}) and at most $63\%$ for the other baselines.

\input{fig_tex/umap}

\paragraph{What each part adds.}
Replacing CE with \SLACEprox{} in the two controls isolates the loss and lowers the AMAE of \textsc{TwoStage} by $5.6\%$ and of \textsc{EarlyStop} by $4.0\%$, as its prediction monotonicity suggests (\cref{thm:catalog}), while leaving $\rho_{\text{emb}}$ unchanged (\cref{tab:main_results}).
Against all four schedules, with CE or \SLACEprox{}, \multi{W} still lowers AMAE by $3.5\%$--$19.2\%$ and \multi{V} raises $\rho_{\text{emb}}$ by $8.6\%$--$22.6\%$, again in all $25$ pairs, so the gains go beyond the loss.
In the representation, the encoder, trained alone, peaks at epoch $5$ and loses $14.0\%$ of its peak $\rho_{\text{emb}}$ by epoch $90$ (\cref{fig:erosion}, left).
The rollback keeps that peak, since adding it to the controls raises their $\rho_{\text{emb}}$ to that of \method{} (within $0.5\%$), while choosing the encoder by the validation loss instead lowers $\rho_{\text{emb}}$ by $3.6\%$--$6.6\%$, even in \method{} (\cref{sec:supp_parts}).
In the predictions, the loss and the phases add to the rollback, since every variant has a $1.7\%$--$9.7\%$ lower AMAE than the controls with the rollback, and \multi{W} a $3.4\%$ lower AMAE than \single{F}, which differs from it only in its phases ($p<10^{-4}$).
Conversely, without the rollback, every variant loses $17.5\%$--$18.4\%$ of its $\rho_{\text{emb}}$, yet still lowers the AMAE of \textsc{TwoStage} with \SLACEprox{} by $2.4\%$--$4.8\%$ (\cref{sec:supp_parts}).
Thus, every part of \method{} contributes to its gains.

\input{fig_tex/erosion_main}

\paragraph{Returning to the encoder.}
While the encoder peaks at epoch $5$, single-sync switches only at epochs $36$--$51$, whereas multi-sync ends its first encoder phase at epochs $6$--$30$ and its classification phases after $12$--$18$ epochs, by when a classifier on a frozen encoder has made about $90\%$ of its gain (\cref{fig:erosion}, right).
To measure the cost of a mistimed switch, we take as an oracle the best switch epoch of each setting, found by trying them all (\cref{prob:online}).
Against it, multi-sync stays within $12.4\%$--$21.4\%$ in the worst case under every trigger, while single-sync does so only with the weight trigger and loses up to $73.1\%$ and $96.5\%$ with the other two (\cref{fig:variants_pareto}, right).
Multi-sync even beats the oracle in $15\%$--$16\%$ of the settings in AMAE and $19\%$--$32\%$ in $\rho_{\text{emb}}$, while single-sync beats it in at most $5\%$.
Returning lets multi-sync improve the encoder: its final encoder comes from a later encoder phase in $27\%$--$45\%$ of the runs, and in $59\%$--$62\%$ of these runs it is more ordinal than the best encoder of the first phase (\cref{sec:supp_switches}).
Comparing the two policies directly, they are close on average (\cref{fig:variants_pareto}, left), but per setting, multi-sync dominates single-sync with the same trigger (\cref{def:dominance}) in $33\%$--$48\%$ of the settings and is dominated in $24\%$--$26\%$.
Thus, returning to the encoder bounds the cost of a mistimed switch and makes multi-sync more robust to the trigger than single-sync.

\input{fig_tex/pareto}

\paragraph{The plateau test.}
With the W and V triggers, a plateau ends $96\%$ and $71\%$ of the encoder phases under single-sync and $74\%$ and $46\%$ under multi-sync, and $37\%$ and $84\%$ of the classification phases under multi-sync, the rest ending at the fallback (\cref{sec:supp_switches}).
Under single-sync, \single{W} lowers the AMAE of \single{F} by $3.2\%$, in $23$ of the $30$ cells, at a $0.2\%$ lower $\rho_{\text{emb}}$, and stays within $14.4\%$ of the oracle in the worst case, against $96.5\%$ for \single{F} (\cref{fig:variants_pareto}, right).
Under multi-sync, \multi{W} lowers the AMAE of \multi{F} by a smaller $0.3\%$, in $20$ cells, significantly after Holm correction, while \multi{V} raises the $\rho_{\text{emb}}$ of \multi{F} by only $0.1\%$, not significantly.
Without the fallback, \multi{W} is unchanged, so its plateau alone ends its phases, while the AMAE of \multi{V} rises by $6.5\%$ (\cref{sec:supp_parts}).
The triggers are thus informative, and the weight trigger needs neither a fallback nor labels.
Between the two, \multi{V} raises $\rho_{\text{emb}}$ over \multi{W} by $0.3\%$ and \multi{W} lowers AMAE below \multi{V} by $0.7\%$, both significantly ($p<0.03$), at the same Acc and $k$-NN Acc.
Of the losses, RnC and then SCOL, both embedding monotone wherever defined (\cref{thm:catalog}), give \method{} the best AMAE and $\rho_{\text{emb}}$ on every backbone (\cref{sec:supp_full}), so we recommend \multi{W} with RnC by default and \multi{V} when the representation matters more (large $\beta$ in \cref{prob:align}).

%% file: tables/main_results.tex
\begin{table*}[t]
\centering
\scriptsize
\setlength{\tabcolsep}{2.2pt}
\caption{Ordinality and quality per loss on the six held-out datasets. Bold: best AMAE and $\rho$. Green: \method{} at least as good as all five pipelines above (Acc and $k$NN: within $0.02$). $^{\ast}$, $^{\dagger}$, $^{\ddagger}$: significantly better than the first three rows, in order (Acc and $k$NN: non-inferior).}
\label{tab:main_results}
\begin{adjustbox}{max width=\textwidth}
\begin{tabular}{@{}l@{\hspace{3pt}}c|cccc|cccc|cccc|cccc|cccc@{}}
\toprule
\multicolumn{2}{l|}{} & \multicolumn{4}{c|}{SCOL} & \multicolumn{4}{c|}{OCL} & \multicolumn{4}{c|}{MMNP (CLOC)} & \multicolumn{4}{c|}{ConOrd} & \multicolumn{4}{c}{RnC} \\
\cmidrule(l{2pt}r{2pt}){3-6}\cmidrule(l{2pt}r{2pt}){7-10}\cmidrule(l{2pt}r{2pt}){11-14}\cmidrule(l{2pt}r{2pt}){15-18}\cmidrule(l{2pt}r{2pt}){19-22}
\multicolumn{2}{l|}{Pipeline} & AMAE$\downarrow$ & $\rho\uparrow$ & Acc$\uparrow$ & $k$NN$\uparrow$ & AMAE$\downarrow$ & $\rho\uparrow$ & Acc$\uparrow$ & $k$NN$\uparrow$ & AMAE$\downarrow$ & $\rho\uparrow$ & Acc$\uparrow$ & $k$NN$\uparrow$ & AMAE$\downarrow$ & $\rho\uparrow$ & Acc$\uparrow$ & $k$NN$\uparrow$ & AMAE$\downarrow$ & $\rho\uparrow$ & Acc$\uparrow$ & $k$NN$\uparrow$ \\
\midrule
\multicolumn{2}{l|}{Original protocol$^{\ast}$} & 0.74 & 0.50 & 0.56 & 0.59 & 0.77 & 0.45 & 0.54 & 0.59 & 0.80 & 0.51 & 0.57 & 0.58 & 0.89 & 0.44 & 0.54 & 0.56 & 0.74 & 0.62 & 0.56 & 0.61 \\
\midrule
\multicolumn{2}{l|}{\textsc{TwoStage} (CE)$^{\dagger}$} & 0.78 & 0.46 & 0.58 & 0.59 & 0.77 & 0.45 & 0.58 & 0.59 & 1.17 & 0.47 & 0.52 & 0.57 & 0.94 & 0.46 & 0.57 & 0.57 & 0.72 & 0.62 & 0.58 & 0.61 \\
\multicolumn{2}{l|}{\textsc{EarlyStop} (CE)$^{\ddagger}$} & 0.74 & 0.56 & 0.58 & 0.61 & 0.74 & 0.56 & 0.58 & 0.60 & 0.82 & 0.49 & 0.58 & 0.58 & 0.80 & 0.54 & 0.58 & 0.60 & 0.72 & 0.62 & 0.58 & 0.61 \\
\midrule
\multicolumn{2}{l|}{\textsc{TwoStage} (\SLACEprox{})} & 0.76$^{\dagger}$ & 0.46 & 0.58$^{\ast\dagger\ddagger}$ & 0.59$^{\ast\dagger}$ & 0.74$^{\ast\dagger}$ & 0.45 & 0.57$^{\ast\dagger\ddagger}$ & 0.59$^{\ast\dagger\ddagger}$ & 1.05$^{\dagger}$ & 0.47 & 0.52$^{\dagger}$ & 0.57$^{\ast\dagger}$ & 0.89$^{\dagger}$ & 0.46 & 0.56$^{\ast\dagger}$ & 0.57$^{\ast\dagger}$ & 0.70$^{\ast\dagger\ddagger}$ & 0.62 & 0.58$^{\ast\dagger\ddagger}$ & 0.61$^{\ast\dagger\ddagger}$ \\
\multicolumn{2}{l|}{\textsc{EarlyStop} (\SLACEprox{})} & 0.72$^{\dagger\ddagger}$ & 0.56$^{\ast\dagger}$ & 0.57$^{\ast\dagger\ddagger}$ & 0.61$^{\ast\dagger\ddagger}$ & 0.72$^{\ast\dagger\ddagger}$ & 0.56$^{\ast\dagger}$ & 0.57$^{\ast\dagger\ddagger}$ & 0.60$^{\ast\dagger\ddagger}$ & 0.76$^{\ast\dagger\ddagger}$ & 0.50$^{\dagger}$ & 0.58$^{\ast\dagger\ddagger}$ & 0.58$^{\ast\dagger\ddagger}$ & 0.77$^{\ast\dagger\ddagger}$ & 0.54$^{\ast\dagger}$ & 0.58$^{\ast\dagger\ddagger}$ & 0.60$^{\ast\dagger\ddagger}$ & 0.70$^{\ast\dagger\ddagger}$ & 0.62 & 0.57$^{\ast\dagger\ddagger}$ & 0.61$^{\ast\dagger\ddagger}$ \\
\midrule
\multirow{3}{*}{Single-SyncOrd} & {\small W} & \cellcolor[HTML]{A8DDB5}\textbf{0.70}$^{\ast\dagger\ddagger}$ & \cellcolor[HTML]{A8DDB5}\textbf{0.62}$^{\ast\dagger\ddagger}$ & \cellcolor[HTML]{A8DDB5}0.58$^{\ast\dagger\ddagger}$ & \cellcolor[HTML]{A8DDB5}0.63$^{\ast\dagger\ddagger}$ & \cellcolor[HTML]{A8DDB5}\textbf{0.71}$^{\ast\dagger\ddagger}$ & \cellcolor[HTML]{A8DDB5}0.60$^{\ast\dagger\ddagger}$ & \cellcolor[HTML]{A8DDB5}0.58$^{\ast\dagger\ddagger}$ & \cellcolor[HTML]{A8DDB5}0.62$^{\ast\dagger\ddagger}$ & \cellcolor[HTML]{A8DDB5}\textbf{0.74}$^{\ast\dagger\ddagger}$ & \cellcolor[HTML]{A8DDB5}0.54$^{\ast\dagger\ddagger}$ & \cellcolor[HTML]{A8DDB5}0.58$^{\ast\dagger\ddagger}$ & \cellcolor[HTML]{A8DDB5}0.60$^{\ast\dagger\ddagger}$ & \cellcolor[HTML]{A8DDB5}0.72$^{\ast\dagger\ddagger}$ & \cellcolor[HTML]{A8DDB5}\textbf{0.59}$^{\ast\dagger\ddagger}$ & \cellcolor[HTML]{A8DDB5}0.59$^{\ast\dagger\ddagger}$ & \cellcolor[HTML]{A8DDB5}0.62$^{\ast\dagger\ddagger}$ & \cellcolor[HTML]{A8DDB5}\textbf{0.69}$^{\ast\dagger\ddagger}$ & \cellcolor[HTML]{A8DDB5}\textbf{0.64}$^{\ast\dagger\ddagger}$ & \cellcolor[HTML]{A8DDB5}0.59$^{\ast\dagger\ddagger}$ & \cellcolor[HTML]{A8DDB5}0.62$^{\ast\dagger\ddagger}$ \\
 & {\small V} & \cellcolor[HTML]{A8DDB5}\textbf{0.70}$^{\ast\dagger\ddagger}$ & \cellcolor[HTML]{A8DDB5}\textbf{0.62}$^{\ast\dagger\ddagger}$ & \cellcolor[HTML]{A8DDB5}0.58$^{\ast\dagger\ddagger}$ & \cellcolor[HTML]{A8DDB5}0.63$^{\ast\dagger\ddagger}$ & \cellcolor[HTML]{A8DDB5}\textbf{0.71}$^{\ast\dagger\ddagger}$ & \cellcolor[HTML]{A8DDB5}\textbf{0.61}$^{\ast\dagger\ddagger}$ & \cellcolor[HTML]{A8DDB5}0.58$^{\ast\dagger\ddagger}$ & \cellcolor[HTML]{A8DDB5}0.62$^{\ast\dagger\ddagger}$ & 0.81$^{\dagger\ddagger}$ & \cellcolor[HTML]{A8DDB5}0.54$^{\ast\dagger\ddagger}$ & \cellcolor[HTML]{A8DDB5}0.58$^{\ast\dagger\ddagger}$ & \cellcolor[HTML]{A8DDB5}0.60$^{\ast\dagger\ddagger}$ & \cellcolor[HTML]{A8DDB5}0.72$^{\ast\dagger\ddagger}$ & \cellcolor[HTML]{A8DDB5}\textbf{0.59}$^{\ast\dagger\ddagger}$ & \cellcolor[HTML]{A8DDB5}0.59$^{\ast\dagger\ddagger}$ & \cellcolor[HTML]{A8DDB5}0.62$^{\ast\dagger\ddagger}$ & \cellcolor[HTML]{A8DDB5}\textbf{0.69}$^{\ast\dagger\ddagger}$ & \cellcolor[HTML]{A8DDB5}\textbf{0.64}$^{\ast\dagger\ddagger}$ & \cellcolor[HTML]{A8DDB5}0.59$^{\ast\dagger\ddagger}$ & \cellcolor[HTML]{A8DDB5}0.62$^{\ast\dagger\ddagger}$ \\
 & {\small F} & \cellcolor[HTML]{A8DDB5}\textbf{0.70}$^{\ast\dagger\ddagger}$ & \cellcolor[HTML]{A8DDB5}\textbf{0.62}$^{\ast\dagger\ddagger}$ & \cellcolor[HTML]{A8DDB5}0.59$^{\ast\dagger\ddagger}$ & \cellcolor[HTML]{A8DDB5}0.63$^{\ast\dagger\ddagger}$ & \cellcolor[HTML]{A8DDB5}0.72$^{\ast\dagger\ddagger}$ & \cellcolor[HTML]{A8DDB5}\textbf{0.61}$^{\ast\dagger\ddagger}$ & \cellcolor[HTML]{A8DDB5}0.58$^{\ast\dagger\ddagger}$ & \cellcolor[HTML]{A8DDB5}0.62$^{\ast\dagger\ddagger}$ & 0.84$^{\dagger}$ & \cellcolor[HTML]{A8DDB5}\textbf{0.55}$^{\ast\dagger\ddagger}$ & \cellcolor[HTML]{A8DDB5}0.57$^{\ast\dagger\ddagger}$ & \cellcolor[HTML]{A8DDB5}0.60$^{\ast\dagger\ddagger}$ & \cellcolor[HTML]{A8DDB5}0.72$^{\ast\dagger\ddagger}$ & \cellcolor[HTML]{A8DDB5}\textbf{0.59}$^{\ast\dagger\ddagger}$ & \cellcolor[HTML]{A8DDB5}0.59$^{\ast\dagger\ddagger}$ & \cellcolor[HTML]{A8DDB5}0.62$^{\ast\dagger\ddagger}$ & \cellcolor[HTML]{A8DDB5}\textbf{0.69}$^{\ast\dagger\ddagger}$ & \cellcolor[HTML]{A8DDB5}\textbf{0.64}$^{\ast\dagger\ddagger}$ & \cellcolor[HTML]{A8DDB5}0.59$^{\ast\dagger\ddagger}$ & \cellcolor[HTML]{A8DDB5}0.62$^{\ast\dagger\ddagger}$ \\
\midrule
\multirow{3}{*}{Multi-SyncOrd} & {\small W} & \cellcolor[HTML]{A8DDB5}\textbf{0.70}$^{\ast\dagger\ddagger}$ & \cellcolor[HTML]{A8DDB5}\textbf{0.62}$^{\ast\dagger\ddagger}$ & \cellcolor[HTML]{A8DDB5}0.59$^{\ast\dagger\ddagger}$ & \cellcolor[HTML]{A8DDB5}0.63$^{\ast\dagger\ddagger}$ & \cellcolor[HTML]{A8DDB5}\textbf{0.71}$^{\ast\dagger\ddagger}$ & \cellcolor[HTML]{A8DDB5}0.60$^{\ast\dagger\ddagger}$ & \cellcolor[HTML]{A8DDB5}0.58$^{\ast\dagger\ddagger}$ & \cellcolor[HTML]{A8DDB5}0.62$^{\ast\dagger\ddagger}$ & \cellcolor[HTML]{A8DDB5}\textbf{0.74}$^{\ast\dagger\ddagger}$ & \cellcolor[HTML]{A8DDB5}\textbf{0.55}$^{\ast\dagger\ddagger}$ & \cellcolor[HTML]{A8DDB5}0.58$^{\ast\dagger\ddagger}$ & \cellcolor[HTML]{A8DDB5}0.60$^{\ast\dagger\ddagger}$ & \cellcolor[HTML]{A8DDB5}\textbf{0.71}$^{\ast\dagger\ddagger}$ & \cellcolor[HTML]{A8DDB5}\textbf{0.59}$^{\ast\dagger\ddagger}$ & \cellcolor[HTML]{A8DDB5}0.59$^{\ast\dagger\ddagger}$ & \cellcolor[HTML]{A8DDB5}0.62$^{\ast\dagger\ddagger}$ & \cellcolor[HTML]{A8DDB5}\textbf{0.69}$^{\ast\dagger\ddagger}$ & \cellcolor[HTML]{A8DDB5}\textbf{0.64}$^{\ast\dagger\ddagger}$ & \cellcolor[HTML]{A8DDB5}0.59$^{\ast\dagger\ddagger}$ & \cellcolor[HTML]{A8DDB5}0.62$^{\ast\dagger\ddagger}$ \\
 & {\small V} & \cellcolor[HTML]{A8DDB5}\textbf{0.70}$^{\ast\dagger\ddagger}$ & \cellcolor[HTML]{A8DDB5}\textbf{0.62}$^{\ast\dagger\ddagger}$ & \cellcolor[HTML]{A8DDB5}0.59$^{\ast\dagger\ddagger}$ & \cellcolor[HTML]{A8DDB5}0.63$^{\ast\dagger\ddagger}$ & \cellcolor[HTML]{A8DDB5}\textbf{0.71}$^{\ast\dagger\ddagger}$ & \cellcolor[HTML]{A8DDB5}0.60$^{\ast\dagger\ddagger}$ & \cellcolor[HTML]{A8DDB5}0.58$^{\ast\dagger\ddagger}$ & \cellcolor[HTML]{A8DDB5}0.62$^{\ast\dagger\ddagger}$ & \cellcolor[HTML]{A8DDB5}0.75$^{\ast\dagger\ddagger}$ & \cellcolor[HTML]{A8DDB5}\textbf{0.55}$^{\ast\dagger\ddagger}$ & \cellcolor[HTML]{A8DDB5}0.58$^{\ast\dagger\ddagger}$ & \cellcolor[HTML]{A8DDB5}0.59$^{\ast\dagger\ddagger}$ & \cellcolor[HTML]{A8DDB5}\textbf{0.71}$^{\ast\dagger\ddagger}$ & \cellcolor[HTML]{A8DDB5}\textbf{0.59}$^{\ast\dagger\ddagger}$ & \cellcolor[HTML]{A8DDB5}0.59$^{\ast\dagger\ddagger}$ & \cellcolor[HTML]{A8DDB5}0.62$^{\ast\dagger\ddagger}$ & \cellcolor[HTML]{A8DDB5}\textbf{0.69}$^{\ast\dagger\ddagger}$ & \cellcolor[HTML]{A8DDB5}\textbf{0.64}$^{\ast\dagger\ddagger}$ & \cellcolor[HTML]{A8DDB5}0.59$^{\ast\dagger\ddagger}$ & \cellcolor[HTML]{A8DDB5}0.62$^{\ast\dagger\ddagger}$ \\
 & {\small F} & \cellcolor[HTML]{A8DDB5}\textbf{0.70}$^{\ast\dagger\ddagger}$ & \cellcolor[HTML]{A8DDB5}\textbf{0.62}$^{\ast\dagger\ddagger}$ & \cellcolor[HTML]{A8DDB5}0.59$^{\ast\dagger\ddagger}$ & \cellcolor[HTML]{A8DDB5}0.63$^{\ast\dagger\ddagger}$ & \cellcolor[HTML]{A8DDB5}\textbf{0.71}$^{\ast\dagger\ddagger}$ & \cellcolor[HTML]{A8DDB5}\textbf{0.61}$^{\ast\dagger\ddagger}$ & \cellcolor[HTML]{A8DDB5}0.58$^{\ast\dagger\ddagger}$ & \cellcolor[HTML]{A8DDB5}0.62$^{\ast\dagger\ddagger}$ & \cellcolor[HTML]{A8DDB5}\textbf{0.74}$^{\ast\dagger\ddagger}$ & \cellcolor[HTML]{A8DDB5}\textbf{0.55}$^{\ast\dagger\ddagger}$ & \cellcolor[HTML]{A8DDB5}0.58$^{\ast\dagger\ddagger}$ & \cellcolor[HTML]{A8DDB5}0.60$^{\ast\dagger\ddagger}$ & \cellcolor[HTML]{A8DDB5}\textbf{0.71}$^{\ast\dagger\ddagger}$ & \cellcolor[HTML]{A8DDB5}\textbf{0.59}$^{\ast\dagger\ddagger}$ & \cellcolor[HTML]{A8DDB5}0.59$^{\ast\dagger\ddagger}$ & \cellcolor[HTML]{A8DDB5}0.62$^{\ast\dagger\ddagger}$ & \cellcolor[HTML]{A8DDB5}\textbf{0.69}$^{\ast\dagger\ddagger}$ & \cellcolor[HTML]{A8DDB5}\textbf{0.64}$^{\ast\dagger\ddagger}$ & \cellcolor[HTML]{A8DDB5}0.59$^{\ast\dagger\ddagger}$ & \cellcolor[HTML]{A8DDB5}0.62$^{\ast\dagger\ddagger}$ \\
\bottomrule
\end{tabular}
\end{adjustbox}
\end{table*}

%% file: fig_tex/umap.tex
\begin{figure*}[t]
\newlength{\ul}\setlength{\ul}{\dimexpr\textwidth*2400/49686\relax}%
\newlength{\ug}\setlength{\ug}{\dimexpr\textwidth*400/49686\relax}%
\newlength{\up}\setlength{\up}{\dimexpr\textwidth*1200/49686\relax}%
\newlength{\umapw}\setlength{\umapw}{\dimexpr(\textwidth-\ul-\ug-\ug-\up)/4\relax}%
\newlength{\umaph}\setlength{\umaph}{\dimexpr\umapw*153/166\relax}%
\newcommand{\umapcol}[1]{\makebox[\umapw][c]{\scriptsize #1}}%
\newcommand{\umaprot}[1]{\rotatebox{90}{\makebox[\umaph][c]{\scriptsize #1}}}%
\begin{subfigure}[t]{\textwidth}%
  \noindent\makebox[\linewidth][l]{\hspace*{\ul}\umapcol{Original}\hspace{\ug}\umapcol{\multi{V}}\hspace{\up}\umapcol{Original}\hspace{\ug}\umapcol{\multi{V}}}\\
  \noindent\makebox[\linewidth][l]{\makebox[\ul][l]{\hspace*{1pt}\umaprot{ConOrd (Adience)}}%
    \includegraphics[width=\umapw]{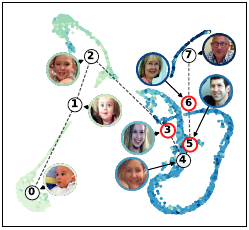}\hspace{\ug}%
    \includegraphics[width=\umapw]{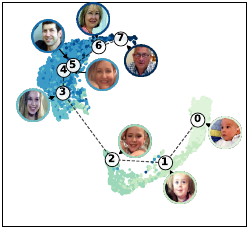}%
    \makebox[\up][r]{\umaprot{SCOL (EyePACS)}\hspace{2pt}}%
    \includegraphics[width=\umapw]{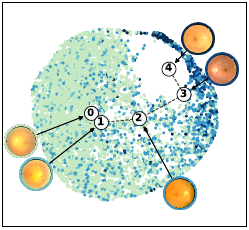}\hspace{\ug}%
    \includegraphics[width=\umapw]{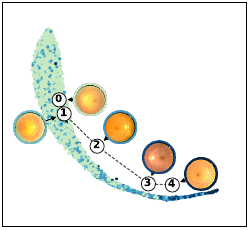}}%
  \caption{UMAP of the test embeddings, colored by grade; numbers mark grade centroids, red those out of order.}\label{fig:umap}
\end{subfigure}\\
\begin{subfigure}[t]{\textwidth}%
  \noindent\includegraphics[width=\linewidth]{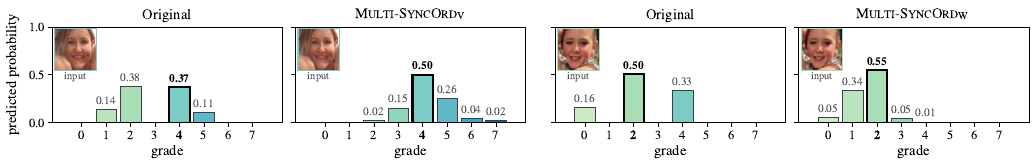}%
  \caption{Predicted distributions of CLOC (Adience) for two faces, true grade outlined.}\label{fig:pred_examples}
\end{subfigure}
\caption{Original protocols vs.\ \method{} on the test sets, illustrative (DINOv2, one seed each): (a) representation, (b) prediction.}
\label{fig:umap_pred}
\end{figure*}

%% file: fig_tex/erosion_main.tex
\begin{figure}[H]
\centering
\includegraphics[width=\columnwidth]{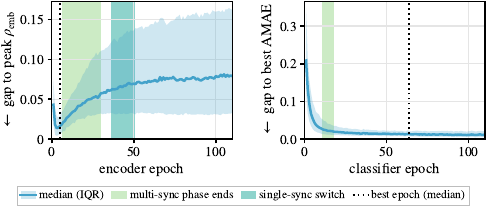}
\caption{Rollback off: gap to the peak $\rho_{\text{emb}}$ of an encoder alone (left) and to the best AMAE of a classifier on a frozen one (right).}
\label{fig:erosion}
\end{figure}

%% file: fig_tex/pareto.tex
\begin{figure}[t]
\centering
\includegraphics[width=\columnwidth]{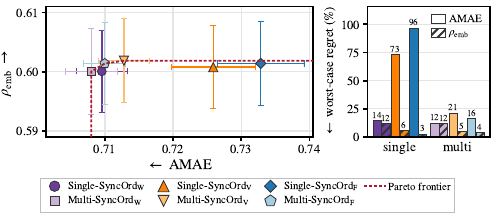}
\caption{Variants: mean AMAE and $\rho_{\text{emb}}$ (left; bars: s.e. over seeds) and worst-case regret against the oracle (right).}
\label{fig:variants_pareto}
\end{figure}

%% file: sec/7_conclusion.tex
\section{Conclusion}\label{sec:conclusion}

We proposed \method{}, a training pipeline for ordinal CL that trains its predictor with a monotone, balance-sensitive loss and can alternate between encoder and predictor, rolling each back to its most ordinal state.
We have extended monotonicity to the representation and shown which contrastive losses satisfy it.
On six held-out datasets, five losses, and five backbones, \method{} makes both levels significantly more ordinal than the original protocols without losing quality at either level.
Each of its parts contributes, and its recommended variant is \multi{W} with RnC as the contrastive loss.
Its limitations are that its guarantees hold for objectives and not for trained models, its number of epochs is fixed, its rollback needs labels, and it needs a few thousand training images (\cref{sec:supp_limitations}).
Future work could derive the switch from a theory of order erosion and estimate ordinality without labels.

\section*{LLM Usage Statement}
In writing the paper, Claude helped us edit our drafts to improve clarity, flow, consistency, and grammar, verify parts of the proofs, and shorten parts of the main text to fit the page limit. 
We also used Claude and ChatGPT to review our drafts to find issues that needed fixing in the paper.
For the code, Claude helped implement the experiments we designed, and it produced the tables and plots we described, in addition to the diagrams from our sketches and descriptions.

We did not use the LLMs to formulate our research question, the method, claims, the theory and its proofs, or the experiments; we also checked all the content generated by the LLMs, tested the code, and verified every number in the paper against the results.

%% file: sec/X1_setup.tex
\section{Implementation}\label{sec:supp_setup}

We give the procedure of \method{} (\cref{sec:supp_alg}) and complement \cref{sec:exp_setup} with the datasets (\cref{sec:supp_datasets}), the evaluation protocol (\cref{sec:supp_protocol}), implementation details and compute (\cref{sec:supp_implementation}), and the original protocols and controls (\cref{sec:supp_baselines}).

\subsection{Procedure}\label{sec:supp_alg}
\Cref{alg:method} gives the procedure of \method{} for both policies and every trigger (\cref{sec:method}).

\input{tables/alg}

At each epoch, \method{} sets the threshold, patience, and fallback of the current phase (Line~\ref{alg:l_sched}), trains the module of the phase (Lines~\ref{alg:l_train_a}--\ref{alg:l_train_b}), and computes the relative change of its signal (Line~\ref{alg:l_signal}). Validation signals need a forward pass on the validation set $\mathcal{V}$, while weight signals are computed from the weights alone.
The plateau test ends the phase once the relative change has stayed below the threshold for the patience after the warm-up, and the fallback ends it once the phase reaches $L_j$ epochs (Lines~\ref{alg:l_count_a}--\ref{alg:l_fires}).
Before epoch $E-N_{\textsc{Cls}}$, the end of an encoder phase starts a classification phase under both policies, and the end of a classification phase starts a new encoder phase only under multi-sync (Line~\ref{alg:l_policy}), the only line where the two policies differ. From epoch $E-N_{\textsc{Cls}}$ on, training stays in a classification phase (Line~\ref{alg:l_final}).
At each switch, the module just trained is rolled back to its most ordinal state on $\mathcal{V}$, the encoder to its highest $\rho_{\text{emb}}$ over all its phases and the classifier to its lowest AMAE among its epochs on the current encoder (Line~\ref{alg:l_rollback}).
When training returns to the encoder, the ordinal error of the fitted classifier on each training example sets its sampling weight, with $\lambda{=}4$ selected in \cref{sec:supp_design} (Line~\ref{alg:l_feedback}).

\subsection{Datasets}\label{sec:supp_datasets}

\Cref{tab:datasets} gives the number of examples of every grade. ICDAR-2021 and KonIQ-10k are balanced, and the other six datasets are imbalanced.
We bin the KonIQ-10k mean opinion scores and the midpoints of the ICDAR-2021 date ranges into quintiles, and the UTKFace ages into $5$-year groups with $75{+}$ merged.
Every experiment uses five seeds, each drawing its own $60/20/20$ train, validation, and test split, stratified by grade.
Images that share a source stay in one split: Adience is grouped by uploader, LIMUC and EyePACS by patient, and ICDAR-2021 by date range.

\input{tables/datasets}

\subsection{Evaluation Protocol}\label{sec:supp_protocol}

\paragraph{Metrics.}
Let $\hat y_i$ be the predicted grade and $S_c$ the $n_c$ test examples of grade $c$.
Acc is the share of test examples with $\hat y_i=y_i$, and AMAE $=\frac1K\sum_c\frac1{n_c}\sum_{i\in S_c}|\hat y_i-y_i|$ weights every grade equally under imbalance.
$\rho_{\text{emb}}$ is the Spearman correlation between the Euclidean distances of all pairs of embeddings $z$ and their label distances $|y_i-y_j|$, on a fixed random subset of at most $1{,}200$ test examples, the same for every pipeline. When every embedding collapses to one point, the correlation is undefined and $\rho_{\text{emb}}$ is set to $0$.
$k$-NN Acc classifies each test embedding $z$ by a majority vote of the grades of the $5$ other test embeddings with the highest cosine similarity to it.
Every validation metric is computed on $\mathcal{V}$.

\paragraph{Statistics.}
We use Wilcoxon signed-rank tests over units averaged over seeds: the $30$ cells of the held-out datasets, averaged also over losses for pooled comparisons; the settings of one backbone or one dataset in \cref{tab:supp_bybackbone,tab:supp_bydataset,tab:supp_all}; or the (loss, dataset) settings for experiments with DINOv2 alone.
Against a baseline, the tests are one-sided, for an improvement in AMAE and $\rho_{\text{emb}}$ and for non-inferiority in Acc and $k$-NN Acc with a margin of $0.02$, about one seed-to-seed standard deviation. Between variants of \method{}, they are two-sided, and all tests use $p<0.05$.
Holm's correction applies within each family of tests behind one claim, such as a column of \cref{tab:main_results}.
A gain is the relative change of the mean over the held-out datasets, signed so that a positive gain is an improvement, with its range and count over the $25$ (loss, backbone) pairs and a $95\%$ bootstrap confidence interval over the $30$ cells (\cref{tab:supp_bybackbone}).

\subsection{Implementation Details}\label{sec:supp_implementation}

\paragraph{Feature extraction.}
DINOv2-base uses the $768$-d CLS token and ResNet-50 its global-average-pooled final features.
The vision--language backbones use the mean of the last hidden layer, and images are center-cropped and resized to $448\times448$.
Inputs to the encoder are standardized with training-split statistics.

\paragraph{Architecture and training.}
The encoder is a two-layer MLP with $256$ units, layer normalization~\cite{DBLP:journals/corr/BaKH16}, and GELU activations~\cite{DBLP:journals/corr/HendrycksG16}, and the projection head maps $h$ linearly to a $64$-d embedding $z$, $\ell_2$-normalized for SupCon, SCOL, OCL, and ConOrd.
The contrastive temperatures, shared by all pipelines, are $0.1$ for SupCon and SCOL, $0.3$ for OCL, $0.07$ for ConOrd, and $2$ for RnC. \SLACEprox{} uses grade-frequency proximity weights with sharpness $\alpha_{\text{SL}}=1$.
Training runs for $E=120$ epochs with batch size $256$, and its last $N_{\textsc{Cls}}=10$ epochs are always a classification phase; the encoder and projection head are trained with Adam at learning rate $3{\times}10^{-4}$ and the classifier with a separate Adam at $10^{-3}$, both with weight decay $10^{-4}$.

\paragraph{Switching signals.}
The change $\Delta S_e$ of a signal (\cref{sec:method}) is the absolute difference between consecutive epochs, or a distance for weights.
$\Delta\alpha$ is the change of the mean power-law exponent of the eigenvalue spectra of the weight matrices of the trained module~\cite{DBLP:journals/jmlr/MartinM21}, which we estimate with the Hill estimator, and $\Delta\rho_{\text{emb}}$ and $\Delta$AMAE are the changes of these metrics on $\mathcal{V}$; the other candidate signals are compared in \cref{sec:supp_design}.
Each change is divided by a scale $\nu$, the largest change over epochs $2$--$5$, so that one threshold serves datasets whose signals change at different scales; under multi-sync, $\nu$ is re-measured in every phase, which gives a warm-up of $e_0=5$ epochs, and under single-sync, it is the median over three reference runs per dataset.
These reference runs use seeds $42$--$44$, which are also evaluation seeds. Recalibrating \single{W} on reference runs with seeds $100$--$102$, disjoint from every evaluation seed, does not change its results significantly with DINOv2 (\cref{sec:supp_scope}).
Each threshold is calibrated so that the median plateau of the reference runs falls near a target epoch $T$, and under multi-sync each phase type has its own target epoch and patience. These targets are chosen once, with labels, on the tuning datasets. At run time, the weight trigger reads no labels, while the rollback uses the labels of $\mathcal{V}$.

\paragraph{Selected configurations.}
All choices are made on Knee OA and APTOS with the selection rule of \cref{sec:supp_design}, which weighs prediction and representation ordinality equally; it selects \SLACEprox{} as the classification loss (\cref{sec:supp_loss}) and the configurations of \cref{tab:configs}.

\begin{table}[t]
\centering
\scriptsize
\setlength{\tabcolsep}{3pt}
\caption{Selected configurations: signal, target epoch $T$, patience $k$, threshold $\varepsilon$, and fallback $L$; under multi-sync, values of the first phase of each type and the direction in which $\varepsilon$ and $k$ change with each return.}
\label{tab:configs}
\begin{adjustbox}{max width=\columnwidth}
\begin{tabular}{@{}llcccc@{}}
\toprule
Variant & Phase & Signal & $(T,k,\varepsilon)$ & Direction & $L$ \\
\midrule
\single{W} & \textsc{Enc} & $\Delta\alpha$ & $(50,2,0.132)$ & -- & $90$ \\
\single{V} & \textsc{Enc} & $\Delta\rho_{\text{emb}}$ & $(40,2,0.047)$ & -- & $90$ \\
\single{F} & \textsc{Enc} & -- & -- & -- & $90$ \\
\midrule
\multi{W} & \textsc{Enc} & $\Delta\alpha$ & $(30,5,1.117)$ & $\varepsilon\downarrow$, $k\uparrow$ & $30$ \\
 & \textsc{Cls} & $\Delta\alpha$ & $(15,3,0.314)$ & $\varepsilon\downarrow$, $k\uparrow$ & $30$ \\
\multi{V} & \textsc{Enc} & $\Delta\rho_{\text{emb}}$ & $(20,7,0.374)$ & $\varepsilon\uparrow$, $k\downarrow$ & $30$ \\
 & \textsc{Cls} & $\Delta$AMAE & $(10,8,0.812)$ & $\varepsilon\uparrow$, $k\uparrow$ & $30$ \\
\multi{F} & \textsc{Enc} & -- & -- & -- & $30$ \\
 & \textsc{Cls} & -- & -- & -- & $30$ \\
\bottomrule
\end{tabular}
\end{adjustbox}
\end{table}

\paragraph{Compute.}\label{sec:supp_compute}
Features are extracted on two NVIDIA Quadro RTX 6000 GPUs ($24$\,GB) and models trained on two NVIDIA RTX 5000 Ada GPUs ($32$\,GB), up to $30$ runs at a time, about $1.5$ minutes per run (median).
The main table takes $11{,}000$ runs (eight datasets, $11$ pipelines, five losses, five backbones, five seeds), \cref{tab:supp_all,tab:supp_regret} add $12{,}300$ and $8{,}250$ on the held-out datasets, and \cref{sec:supp_scope} runs with DINOv2, including $1{,}200$ fine-tuning runs of about $40$ minutes each.
The code uses PyTorch 2.11~\cite{DBLP:conf/nips/PaszkeGMLBCKLGA19} and Hugging Face Transformers 5.12~\cite{DBLP:conf/emnlp/WolfDSCDMCRLFDS20}.

\subsection{Original Protocols and Controls}\label{sec:supp_baselines}

Each original protocol keeps its own loss and pipeline, that is, its predictor, schedule, and checkpoint rule, as published; the backbones, the encoder and its optimizer, the temperatures, and the budget of $E{=}120$ epochs are shared by all pipelines.
SCOL~\cite{DBLP:conf/miccai/SaleemISHRSPLLG23} stops training its encoder early on its loss and then trains an MLP regression head, and RnC~\cite{DBLP:conf/nips/ZhaCSYK23} trains a linear regressor on the frozen encoder, and we round both outputs to the nearest grade; CLOC~\cite{DBLP:conf/cvpr/Pitawela0C25} trains MMNP jointly with CE on a two-layer classifier and freezes the margins once the training accuracy reaches $95\%$; ConOrd~\cite{DBLP:journals/corr/abs-2607-08109} trains its loss with a center loss and predicts the rounded mean grade of its nearest training embeddings; and OCL~\cite{DBLP:conf/miccai/BaekSWK24} defines no predictor on its embedding, so we predict its grades by $k$-NN on its embeddings, as ConOrd does.
Where a paper does not state its checkpoint rule, we follow its official code, selecting on our validation split: SCOL keeps the encoder with the lowest training loss and the head with the lowest validation RMSE\footnote{\url{https://github.com/AfsahS/Supervised-Contrastive-Ordinal-Loss-for-Ordinal-Regression}}, RnC keeps the last encoder and the regressor with the lowest validation L1\footnote{\url{https://github.com/kaiwenzha/Rank-N-Contrast}}, and ConOrd keeps the checkpoint with the lowest MAE\footnote{\url{https://github.com/cwlee00/ConOrd}}; CLOC and OCL release only their losses, so we keep the best validation checkpoint of CLOC's second phase and the last epoch of OCL, which trains for a fixed number of epochs.

A checkpoint rule is part of its protocol, as the rollback is part of \method{}. The controls report the model at the end of their training.
\textsc{TwoStage} trains the encoder for $90$ epochs and then the classifier on the frozen encoder for the last $30$, following the linear-probe protocol~\cite{DBLP:conf/nips/KhoslaTWSTIMLK20}.
\textsc{EarlyStop} ends the encoder phase once the validation $\rho_{\text{emb}}$ has not improved for $10$ epochs, keeps the last encoder, or with the rollback the best one, and then trains the classifier.
Running each schedule with CE, as a control, and with \SLACEprox{} separates the effect of the classification loss from that of the schedule.
The variant \single{F} of \method{} shares the schedule of \textsc{TwoStage}, but trains its classifier with \SLACEprox{} and rolls its encoder back to its most ordinal state, so comparing the two isolates these two parts of \method{}.

\section{Limitations and Future Work}\label{sec:supp_limitations}

\paragraph{Guarantees on objectives.}
The guarantees of \method{} are proved for the objectives, not for the trained models, as are the monotonicity results for classification losses on which they build.
Such a scope is usual for these results, and our experiments show that the trained models still become more ordinal at both levels (\cref{sec:supp_theory_emp}).

\paragraph{A local plateau test.}
The plateau test compares only consecutive epochs, although the scale that normalizes each change carries part of the phase's history.
With few parameters, it already ends $46\%$--$96\%$ of the encoder phases before the fallback, but a test over the whole history of a phase may detect plateaus more reliably.

\paragraph{A fixed budget.}
Every run lasts a fixed number of epochs, so training cannot adapt its length to each dataset.
A fixed budget keeps all pipelines comparable, $120$ epochs suffice for \method{}, and longer budgets widen its gains further (\cref{fig:supp_budget}).
Within the budget, the plateau test already ends phases early, but a policy that also decides when to end training remains open.

\paragraph{Labels in the rollback.}
The rollback uses validation labels even when the weight trigger needs none.
It uses only $\mathcal{V}$, as the original protocols use validation data to stop early or to select a checkpoint.
Since choosing the encoder by the validation loss instead lowers its order (\cref{sec:supp_parts}), fully label-free variants would need a label-free estimate of ordinality, not only a label-free checkpoint rule.

\paragraph{Small training sets.}
Below about $1{,}000$ training images, \method{} can trail the original protocols: on EyePACS with $500$ images, every variant has a higher AMAE, and at $1{,}000$ multi-sync still does, while from $2{,}500$ images on, every variant improves on them (\cref{fig:supp_scope}).
Shrinking only the validation split, with SCOL and OCL, keeps the gain in AMAE over the original protocols (\cref{sec:supp_scope}), so the limit comes from the training images.
With so few images, the rarest grades have about $10$ images each, too few for the pairs from which the contrastive losses learn the order, and repeated phases refit the same images, so multi-sync, with more phases, needs more of them. Every held-out dataset has at least about $6{,}000$ training images.

\paragraph{Beyond contrastive learning.}
We study the two levels of ordinality in contrastive learning, where both are explicit.
The same view applies to other representation learning objectives, which future work could align in the same way.

\paragraph{Ethics.}
All eight datasets are public, and we collected no new data and ran no study with human subjects, so no institutional review was needed; we rely on the collection and consent procedures of the datasets' creators.
Adience and UTKFace contain face images, which we use only to estimate age groups as an ordinal benchmark, not to identify people; age estimation can be misused for profiling or exclusion, and we did not evaluate errors across demographic groups.
The medical datasets, APTOS 2019, EyePACS, LIMUC, and Knee OA, are public and released without patient identifiers, Knee OA deriving from the de-identified Osteoarthritis Initiative, and \method{} is a training method evaluated on benchmarks, not a validated clinical tool.

%% file: tables/alg.tex
\begin{algorithm*}[t]
\caption{\method{}: Plateau-Triggered Switching}
\label{alg:method}
\begin{algorithmic}[1]
\REQUIRE Training set $\mathcal{D}$, validation set $\mathcal{V}$, epochs $E$, policy $\in\{\textsc{Single},\textsc{Multi}\}$, trigger $\in\{\mathrm{W},\mathrm{V},\mathrm{WV},\mathrm{F}\}$, thresholds $\varepsilon_\tau$, patiences $k_\tau$, fallbacks $L_\tau$, and signs $a_\tau,b_\tau$ per phase type $\tau$, decay $\gamma$, warm-up $e_0$, final classification epochs $N_{\textsc{Cls}}$, feedback weight $\lambda$
\ENSURE Final model $(\theta,\psi,W,b)$
\STATE $s \gets \textsc{Enc}$;\; $j \gets 1$;\; $\ell \gets 0$;\; $\text{count} \gets 0$;\; $w(x,y) \gets 1$ for all $(x,y)\in\mathcal{D}$ \COMMENT{sampling weights}
\FOR{$e = 1$ to $E$}
    \STATE $m \gets \lceil j/2\rceil$;\; $\varepsilon_j \gets \varepsilon_s\, m^{a_s\gamma}$;\; $k_j \gets \lceil k_s\, m^{b_s\gamma}\rceil$;\; $L_j \gets \lceil L_s\, m^{-\gamma}\rceil$ \label{alg:l_sched}
    \IF{$s = \textsc{Enc}$} \label{alg:l_train_a}
        \STATE train $(\theta,\psi)$ for one epoch with $\mathcal{L}_{\text{ctr}}$, sampling $(x,y)$ with probability $\propto w(x,y)$
    \ELSE
        \STATE train $(W,b)$ for one epoch with $\mathcal{L}_{\text{cls}}$ \label{alg:l_train_b}
    \ENDIF
    \STATE $\ell \gets \ell + 1$
    \STATE $\bar{\Delta}S_e \gets \lVert S_e - S_{e-1}\rVert/\nu$ \label{alg:l_signal}
    \IF{$\ell \geq 2$ \AND $\bar{\Delta}S_e < \varepsilon_j$} \label{alg:l_count_a}
        \STATE $\text{count} \gets \text{count} + 1$ \COMMENT{WV: one count per signal}
    \ELSE
        \STATE $\text{count} \gets 0$ \label{alg:l_count_b}
    \ENDIF
    \STATE $\text{fires} \gets$ (trigger $\neq \mathrm{F}$ \AND $\text{count} \geq k_j$ \AND $\ell \geq \max(k_j{+}1, e_0)$) \OR $\ell = L_j$ \COMMENT{WV: both counts; fallback for all} \label{alg:l_fires}
    \IF{$s = \textsc{Enc}$ \AND $e = E - N_{\textsc{Cls}}$}
        \STATE $\text{switch} \gets \textbf{true}$ \label{alg:l_final}
    \ELSIF{$e < E - N_{\textsc{Cls}}$}
        \STATE $\text{switch} \gets \text{fires}$ \AND ($s = \textsc{Enc}$ \OR policy $= \textsc{Multi}$) \label{alg:l_policy}
    \ELSE
        \STATE $\text{switch} \gets \textbf{false}$
    \ENDIF
    \IF{switch}
        \STATE roll back the module of $s$ to its best state on $\mathcal{V}$: the encoder over all its phases, the classifier among its epochs on the current encoder \label{alg:l_rollback}
        \STATE $s \gets$ the other phase;\; $j \gets j + 1$;\; $\ell \gets 0$;\; $\text{count} \gets 0$
        \IF{$s = \textsc{Enc}$}
            \STATE $w(x,y) \gets 1+\lambda\,|\hat y(x)-y|/(K-1)$ \COMMENT{$\hat y$: prediction of the fitted classifier} \label{alg:l_feedback}
        \ENDIF
    \ENDIF
\ENDFOR
\RETURN $(\theta,\psi,W,b)$
\end{algorithmic}
\end{algorithm*}

%% file: tables/datasets.tex
\begin{table*}[t]
\centering\scriptsize\setlength{\tabcolsep}{2pt}
\caption{Datasets: grades $K$, size $|\mathcal{D}|$, imbalance, and the examples of every grade. A dataset is imbalanced when its largest grade has at least five times the examples of its smallest. Prolif.: proliferative.}
\label{tab:datasets}
\begin{tabular*}{\textwidth}{@{\extracolsep{\fill}}cllrrcl*{8}{c}@{}}
\toprule
& Dataset & Task & $K$ & $|\mathcal{D}|$ & Imbalanced & & \multicolumn{8}{c}{Grades} \\
\midrule
\multirow{14}{*}{Held out}
& \multirow{2}{*}{LIMUC~\cite{polat2023improving}} & \multirow{2}{*}{ulcerative colitis} & \multirow{2}{*}{4} & \multirow{2}{*}{11{,}277} & \multirow{2}{*}{\cmark} & Grade & Mayo 0 & Mayo 1 & Mayo 2 & Mayo 3 & & & & \\
& & & & & & Examples & 6{,}105 & 3{,}052 & 1{,}255 & 865 & & & & \\
\cmidrule(l){2-15}
& \multirow{2}{*}{ICDAR-2021~\cite{DBLP:conf/icdar/SeuretNRWSM0C21}} & \multirow{2}{*}{manuscript dating} & \multirow{2}{*}{5} & \multirow{2}{*}{13{,}810} & \multirow{2}{*}{\xmark} & Grade & 807--1015 & 1015--1274 & 1274--1437 & 1437--1475 & 1475--1718 & & & \\
& & & & & & Examples & 2{,}757 & 2{,}723 & 2{,}784 & 2{,}752 & 2{,}794 & & & \\
\cmidrule(l){2-15}
& \multirow{2}{*}{KonIQ-10k~\cite{DBLP:journals/tip/HosuLSS20}} & \multirow{2}{*}{image quality} & \multirow{2}{*}{5} & \multirow{2}{*}{10{,}073} & \multirow{2}{*}{\xmark} & Grade & 1.10--2.70 & 2.70--3.14 & 3.14--3.41 & 3.41--3.64 & 3.64--4.31 & & & \\
& & & & & & Examples & 2{,}014 & 2{,}008 & 2{,}022 & 2{,}005 & 2{,}024 & & & \\
\cmidrule(l){2-15}
& \multirow{2}{*}{EyePACS~\cite{cuadros2009eyepacs,diabetic-retinopathy-detection}} & \multirow{2}{*}{diabetic retinopathy} & \multirow{2}{*}{5} & \multirow{2}{*}{35{,}108} & \multirow{2}{*}{\cmark} & Grade & No DR & Mild & Moderate & Severe & Prolif. & & & \\
& & & & & & Examples & 25{,}802 & 2{,}438 & 5{,}288 & 872 & 708 & & & \\
\cmidrule(l){2-15}
& \multirow{2}{*}{Adience~\cite{DBLP:journals/tifs/EidingerEH14}} & \multirow{2}{*}{age group} & \multirow{2}{*}{8} & \multirow{2}{*}{17{,}393} & \multirow{2}{*}{\cmark} & Grade & 0--2 & 4--6 & 8--12 & 15--20 & 25--32 & 38--43 & 48--53 & 60--100 \\
& & & & & & Examples & 2{,}488 & 2{,}140 & 2{,}124 & 1{,}642 & 5{,}004 & 2{,}293 & 830 & 872 \\
\cmidrule(l){2-15}
& \multirow{4}{*}{UTKFace~\cite{DBLP:conf/cvpr/ZhangSQ17}} & \multirow{4}{*}{age group} & \multirow{4}{*}{16} & \multirow{4}{*}{23{,}705} & \multirow{4}{*}{\cmark} & Grade & 0--4 & 5--9 & 10--14 & 15--19 & 20--24 & 25--29 & 30--34 & 35--39 \\
& & & & & & Examples & 2{,}167 & 895 & 589 & 942 & 2{,}310 & 5{,}034 & 2{,}290 & 2{,}246 \\
& & & & & & Grade & 40--44 & 45--49 & 50--54 & 55--59 & 60--64 & 65--69 & 70--74 & $75{+}$ \\
& & & & & & Examples & 1{,}181 & 1{,}064 & 1{,}345 & 954 & 730 & 586 & 373 & 999 \\
\midrule
\multirow{4}{*}{Tuning}
& \multirow{2}{*}{APTOS 2019~\cite{aptos2019-blindness-detection}} & \multirow{2}{*}{diabetic retinopathy} & \multirow{2}{*}{5} & \multirow{2}{*}{3{,}662} & \multirow{2}{*}{\cmark} & Grade & No DR & Mild & Moderate & Severe & Prolif. & & & \\
& & & & & & Examples & 1{,}805 & 370 & 999 & 193 & 295 & & & \\
\cmidrule(l){2-15}
& \multirow{2}{*}{Knee OA~\cite{DBLP:journals/cmig/ChenGSAY19}} & \multirow{2}{*}{knee osteoarthritis} & \multirow{2}{*}{5} & \multirow{2}{*}{8{,}260} & \multirow{2}{*}{\cmark} & Grade & KL 0 & KL 1 & KL 2 & KL 3 & KL 4 & & & \\
& & & & & & Examples & 3{,}253 & 1{,}495 & 2{,}175 & 1{,}086 & 251 & & & \\
\bottomrule
\end{tabular*}
\end{table*}

%% file: sec/X2_theory.tex
\section{Theory}\label{sec:supp_theory}

We list which existing losses are prediction or embedding monotone (\cref{sec:supp_mono}) and prove phase separation (\cref{prop:mono}) and these properties (\cref{sec:supp_proofs}).

\subsection{Monotonicity of Existing Losses}\label{sec:supp_mono}

\Cref{tab:supp_mono} summarizes which classification and contrastive losses satisfy prediction monotonicity (\cref{def:pred_mono}) and embedding monotonicity (\cref{def:emb_mono}).
\input{tables/supp_mono}

\subsection{Full Proofs}\label{sec:supp_proofs} The propositions below prove the parts of \cref{thm:catalog}.

\paragraph{Setting and notation.}
For an anchor $i$ of a batch $B$, $P(i)$ denotes the other examples of its grade (positives) and $N(i)$ the examples of other grades (negatives), and we write $r_{i,a}$ for the similarity $r_a$ of \cref{def:emb_mono}, to keep the anchor explicit.
Both definitions are stated per example $(x,y)$ and per anchor $i$, so the contrastive losses below are per-anchor losses $\mathcal{L}(\cdot\,;i)$, and a perturbation of $r_{i,j}$ and $r_{i,l}$ also changes the terms of the anchors $j$ and $l$, which the definitions do not consider.
Each contrastive loss is analyzed with its own similarity, as \cref{def:emb_mono} allows.
We assume $d(y,y')=\varphi(|y-y'|)$ for a strictly increasing $\varphi$ with $\varphi(0)=0$, \eg, $d(y,y')=|y-y'|$, so that positives have $d=0$ and $d$ orders examples as $|y-y'|$ does, which SCOL, OCL, and ConOrd use for their weights and temperatures; RnC uses only the order given by $d$.
We assume that the batch contains what each loss needs to be defined: a positive of the anchor for SupCon, SCOL, OCL, ConOrd, and MMNP, a negative for OCL and ConOrd, and $|B|\ge2$ for RnC.
For $\eta>0$ and a temperature $\tau>0$ (in this section, $\tau$ denotes a temperature, not a phase type), we use the constants
\[
\begin{gathered}
\alpha_\eta:=e^{\eta/\tau}-1>0,\qquad
\beta_\eta:=1-e^{-\eta/\tau}>0,\\
\alpha_\eta=e^{\eta/\tau}\beta_\eta.
\end{gathered}
\]

\begin{proof}[Proof of phase separation (\cref{prop:mono})]
The objective of an epoch is \emph{order-respecting} if it is the mean of per-example terms $\mathcal{L}_{\text{cls}}(p(x);y)$ of a prediction-monotone loss, or of per-anchor terms $\mathcal{L}_{\text{ctr}}(r;i)$ of an embedding-monotone loss, and contains no other term.
As in \cref{def:pred_mono,def:emb_mono}, $p(x)$ and $r$ are treated as free variables, which need not be realizable by a shared $(W,b)$ or by embeddings.
Fix a schedule $\mathbf{s}$, so that each epoch $e$ is either a \textsc{Cls} or an \textsc{Enc} epoch.
In a \textsc{Cls} epoch, only $(W,b)$ are updated, and the objective is the mean of $\mathcal{L}_{\text{cls}}(p(x);y)$ over the examples, with $p(x)=\mathrm{softmax}(Wh+b)$ for a fixed representation $h$.
A perturbation of $p(x)$ for one example as in \cref{def:pred_mono} changes only the term of that example, exactly as it changes $\mathcal{L}_{\text{cls}}$, and if $\mathcal{L}_{\text{cls}}$ is prediction monotone, that term decreases, so the objective is order-respecting.
In an \textsc{Enc} epoch, only $(\theta,\psi)$ are updated, and the objective is the mean over anchors of $\mathcal{L}_{\text{ctr}}(r;i)$, whose similarities are computed from the embeddings $z$; the classifier is neither updated nor part of the objective.
A perturbation of the similarities of one anchor as in \cref{def:emb_mono} changes the term of that anchor exactly as it changes $\mathcal{L}_{\text{ctr}}$; if $\mathcal{L}_{\text{ctr}}$ is embedding monotone, that term decreases, so the objective is order-respecting.
Since this argument holds for every epoch, the result holds for every schedule.
The result concerns the objective that each epoch optimizes, not the representation or the predictions that training reaches.
\end{proof}

We now prove the entries of \cref{tab:supp_mono} that are not proved in~\cite{DBLP:conf/aaai/NachmaniGSSG25}: the prediction entries of CE, wCE, CORN, and the binomial loss (\cref{lem:py_only}), and all representation entries.
Each contrastive proof fixes an anchor $i$ and examines a local transfer of similarity from an ordinally farther instance to a closer one (\cref{def:emb_mono}).

\begin{lemma}[Losses of the True-Grade Probability]\label{lem:py_only}
Let $K\ge3$.
A classification loss of the form
\[
\mathcal{L}(p;y)=g_y(p_y),
\]
which depends on $p$ only through the probability of the true grade, is not prediction monotone.
In particular, CE, weighted CE (wCE), CORN, and the binomial loss are not prediction monotone.
\end{lemma}

\begin{proof}
Take $y=1$, $u=2$, and $v=3$, so that $d(u,y)<d(v,y)$ for any $d$ increasing in $|y-y'|$, and any $p$ with $p_v>0$.
The perturbation of \cref{def:pred_mono},
\[
p'_u=p_u+\eta,\qquad
p'_v=p_v-\eta,\qquad
p'_h=p_h\ \ \forall h\notin\{u,v\},
\]
leaves $p_1$ unchanged, so $\mathcal{L}(p';1)=\mathcal{L}(p;1)$ for every $\eta$, and the strict decrease fails.

CE is $-\log p_y$, and wCE is $-w_y\log p_y$ with a grade weight $w_y>0$.
CORN~\cite{DBLP:journals/paa/ShiCR23} trains conditional probabilities $f_k=\Pr(y>k\mid y>k-1)$, which imply
\[
p_c=(1-f_c)\prod_{k<c}f_k,\qquad f_K:=0,
\]
and every $p$ in the interior of the simplex is implied by some $f$.
An example of grade $y$ enters the tasks $k\le\min(y,K-1)$, with target $1$ for $k<y$ and $0$ for $k=y$, so its loss is
\[
-\sum_{k<y}\log f_k-\log(1-f_y)=-\log p_y,
\]
scaled by a positive constant that depends only on the labels of the batch.
The binomial loss~\cite{DBLP:conf/icml/BeckhamP17} is CE on a binomial distribution over the grades; as a loss of $p$ it is $-\log p_y$, although the perturbed $p'$ need not be binomial.
\end{proof}

\subsubsection{SupCon~\cite{DBLP:conf/nips/KhoslaTWSTIMLK20}}

Consider the (per-anchor) unweighted contrastive objective
\[
\mathcal{L}_{\mathrm{SupCon}}(r;i)=-\frac{1}{|P(i)|}\sum_{p\in P(i)}\log\frac{e^{r_{i,p}/\tau}}{\sum_{a\neq i}e^{r_{i,a}/\tau}},
\]
with temperature $\tau>0$,
where $r_{i,a}=z_i^\top z_a$ (dot-product similarity).

\begin{proposition}[Failure of negative--negative embedding monotonicity]
\label{prop:nce_not_emb_mono_negneg}
There exist an anchor $i$ and negatives $j,l\in N(i)$ with
\[
d(y_j,y_i)<d(y_l,y_i)
\qquad\text{and}\qquad
r_{i,l}\ge r_{i,j},
\]
such that for every $\eta>0$, if we perturb
\[
\begin{gathered}
r'_{i,j}=r_{i,j}+\eta,\qquad r'_{i,l}=r_{i,l}-\eta,\\
r'_{i,a}=r_{i,a}\ \ \forall a\notin\{j,l\},
\end{gathered}
\]
then
\[
\mathcal{L}_{\mathrm{SupCon}}(r';i) > \mathcal{L}_{\mathrm{SupCon}}(r;i).
\]
Hence $\mathcal{L}_{\mathrm{SupCon}}(\cdot\,;i)$ is \emph{not} embedding monotone
(in the sense of \cref{def:emb_mono}) for the negative--negative case.
\end{proposition}

\begin{proof}
Such a batch exists whenever $K\ge3$: take an anchor with a positive and two negatives whose grades are at distances $1$ and $2$ from its grade, with equal similarities.
Fix an anchor $i$ and choose two negatives $j,l\in N(i)$ such that
$d(y_j,y_i)<d(y_l,y_i)$.
Let their similarities be equal:
\[
r_{i,j}=r_{i,l}=\bar r.
\]
This choice satisfies the assumption $r_{i,l}\ge r_{i,j}$ (equality).

Write the denominator
\begin{align*}
D(r)&:=\sum_{a\neq i}e^{r_{i,a}/\tau}\\
&=\underbrace{e^{r_{i,j}/\tau}+e^{r_{i,l}/\tau}}_{=:D_{jl}}+\sum_{a\neq i,j,l}e^{r_{i,a}/\tau}.
\end{align*}
Under the negative--negative perturbation,
the numerator terms $\exp(r_{i,p}/\tau)$ for $p\in P(i)$ are unchanged,
and only $D_{jl}$ changes:
\begin{align*}
D'_{jl}&=e^{(\bar r+\eta)/\tau}+e^{(\bar r-\eta)/\tau}\\
&=2e^{\bar r/\tau}\cosh(\eta/\tau)>2e^{\bar r/\tau}=D_{jl},
\end{align*}
for every $\eta>0$.
Therefore $D(r')>D(r)$, and since $\log(\cdot)$ is strictly increasing,
each summand
\[
-\log\left(\frac{\exp(r_{i,p}/\tau)}{D(\cdot)}\right)
=
-\frac{r_{i,p}}{\tau}+\log D(\cdot)
\]
strictly increases when replacing $D(r)$ by $D(r')$.
Averaging over $p\in P(i)$ yields
\[
\mathcal{L}_{\mathrm{SupCon}}(r';i) > \mathcal{L}_{\mathrm{SupCon}}(r;i).
\]
Thus, even though $j$ is ordinally closer than $l$, shifting similarity
from $l$ to $j$ increases the loss for every $\eta>0$, so no $\eta_0>0$ satisfies \cref{def:emb_mono} for this pair.
\end{proof}

\subsubsection{SCOL~\cite{DBLP:conf/miccai/SaleemISHRSPLLG23}}

We analyze the embedding-level ordinal monotonicity of the SCOL loss.
Throughout, we use dot-product similarities,
\[
r_{i,a} := z_i^\top z_a.
\]
For a fixed anchor instance $i$, SCOL is defined as the minimization objective
\begin{align*}
\mathcal{L}_{\mathrm{SCOL}}(r;i)
&=-\frac{1}{|P(i)|}\sum_{m\in P(i)}\log\frac{e^{r_{i,m}/\tau}}{\sum_{a\neq i}e^{(r_{i,a}+\omega_{i,a})/\tau}},\\
\omega_{i,a}&:=\tfrac{2}{K}|y_a-y_i|,
\end{align*}
where $P(i)$ denotes the set of positives for anchor $i$, $\tau>0$ is the
temperature, and $\omega_{i,a}$ encodes ordinal distance to the anchor label.
We take the denominator over all $a\neq i$, as in SupCon; if it runs over the negatives only, the positive term leaves the denominator, the positive--negative case holds for every $\eta>0$, and both results below still hold.

\paragraph{Case 1: Positive vs.\ Negative.}

\begin{lemma}[SCOL Monotonicity: Positive--Negative]
\label{lem:scol_pos_neg}
Fix an anchor $i$ and let $p\in P(i)$ and $n\in N(i)$ satisfy
\[
d(y_p,y_i)<d(y_n,y_i)
\qquad\text{and}\qquad
r_{i,n}\ge r_{i,p}.
\]
Define a perturbed similarity vector $r'$ by
\[
\begin{gathered}
r'_{i,p}=r_{i,p}+\eta,\qquad r'_{i,n}=r_{i,n}-\eta,\\
r'_{i,a}=r_{i,a}\ \ \forall a\notin\{p,n\},
\end{gathered}
\]
for some $\eta>0$.
Then there exists $\eta_0>0$ such that for all
$0<\eta<\eta_0$,
\[
\mathcal{L}_{\mathrm{SCOL}}(r';i) < \mathcal{L}_{\mathrm{SCOL}}(r;i).
\]
\end{lemma}

\begin{proof}
Let
\[
D(r):=\sum_{a\neq i}\exp\!\left(\frac{r_{i,a}+\omega_{i,a}}{\tau}\right),
\qquad
\omega_{i,a}=\frac{2|y_a-y_i|}{K}.
\]
For each $m\in P(i)$, the corresponding summand of the SCOL loss can be written as
\[
\ell_m(r)
= -\log\!\left(\frac{\exp(r_{i,m}/\tau)}{D(r)}\right)
= -\frac{r_{i,m}}{\tau} + \log D(r).
\]

Under the perturbation, the numerator term for $m=p$ strictly decreases:
\[
-\frac{r'_{i,p}}{\tau}
=
-\frac{r_{i,p}}{\tau} - \frac{\eta}{\tau}.
\]

It remains to control the change in the denominator.
Only the $p$- and $n$-terms of $D(\cdot)$ are affected, yielding
\begin{align*}
D(r')-D(r)
&=e^{(r_{i,p}+\omega_{i,p})/\tau}\big(e^{\eta/\tau}-1\big)\\
&\quad+e^{(r_{i,n}+\omega_{i,n})/\tau}\big(e^{-\eta/\tau}-1\big).
\end{align*}

Since $e^{\eta/\tau}-1>0$ and $e^{-\eta/\tau}-1<0$, the sign of
$D(r')-D(r)$ depends on the two exponential coefficients and on $\eta$.
Because $d(y_p,y_i)<d(y_n,y_i)$ implies $|y_p-y_i|<|y_n-y_i|$, we have
$\omega_{i,p}<\omega_{i,n}$.
Together with the assumption $r_{i,n}\ge r_{i,p}$, it follows that
\[
\exp\!\left(\frac{r_{i,n}+\omega_{i,n}}{\tau}\right)
>
\exp\!\left(\frac{r_{i,p}+\omega_{i,p}}{\tau}\right).
\]

Since $D(r')-D(r)$ vanishes at $\eta=0$ and its derivative there is the difference of these two terms divided by $\tau$, which is negative, there exists $\eta_0>0$ such that
for all $0<\eta<\eta_0$,
\[
D(r') \le D(r),
\qquad\text{and hence}\qquad
\log D(r') \le \log D(r).
\]
Combining this with the strict decrease of the numerator term for $m=p$ yields
$\ell_m(r')\le\ell_m(r)$ for every $m\in P(i)$, with strict inequality for $m=p$.
Averaging over $m$ therefore gives
\[
\mathcal{L}_{\mathrm{SCOL}}(r';i)
<
\mathcal{L}_{\mathrm{SCOL}}(r;i),
\]
which establishes embedding monotonicity in the
positive--negative case.
\end{proof}

\paragraph{Case 2: two negatives.}

We consider the case where both perturbed instances are negatives with
respect to the anchor.

\begin{lemma}[Negative--Negative Embedding Monotonicity for SCOL]
\label{lem:scol-neg-neg}
Fix an anchor instance $i$ and let $j,l \in N(i)$ be two negative instances such that
\[
d(y_j,y_i)<d(y_l,y_i),
\qquad\text{and}\qquad
r_{i,l} \ge r_{i,j},
\]
where $r_{i,a} = z_i^\top z_a$ denotes dot-product similarity.
Define the perturbed similarities
\[
\begin{gathered}
r'_{i,j}=r_{i,j}+\eta,\qquad r'_{i,l}=r_{i,l}-\eta,\\
r'_{i,a}=r_{i,a}\ \ \forall a\notin\{j,l\}.
\end{gathered}
\]
Then there exists $\eta_0>0$ such that for all
$0<\eta<\eta_0$,
\[
\mathcal{L}_{\mathrm{SCOL}}(r';i)
<
\mathcal{L}_{\mathrm{SCOL}}(r;i).
\]
\end{lemma}

\begin{proof}
For a fixed anchor $i$, the SCOL loss can be written as
\begin{align*}
&\mathcal{L}_{\mathrm{SCOL}}(r;i)\\
&=-\frac{1}{|P(i)|}\sum_{m\in P(i)}\Big(\frac{r_{i,m}}{\tau}-\log\sum_{a\neq i}e^{(r_{i,a}+\omega_{i,a})/\tau}\Big),
\end{align*}
with $\omega_{i,a}=\frac{2}{K}|y_a-y_i|$.
In the negative--negative case, the numerator terms $\{r_{i,m}\}_{m\in P(i)}$
remain unchanged, and only the denominator is affected by the perturbation.
Let
\[
D(r)
:=
\sum_{a\neq i}
\exp\!\left(
\frac{r_{i,a}+\frac{2|y_a-y_i|}{K}}{\tau}
\right).
\]
Then
\begin{align*}
D(r')-D(r)
&=
\exp\!\left(\frac{r_{i,l}+\frac{2|y_l-y_i|}{K}}{\tau}\right)
\left(e^{-\eta/\tau}-1\right)
\\
&\quad+
\exp\!\left(\frac{r_{i,j}+\frac{2|y_j-y_i|}{K}}{\tau}\right)
\left(e^{\eta/\tau}-1\right).
\end{align*}
Define $A:=e^{\eta/\tau}-1>0$ and $B:=1-e^{-\eta/\tau}>0$.
Then
\begin{align*}
D(r')-D(r)
&=-e^{(r_{i,l}+\omega_{i,l})/\tau}B\\
&\quad+e^{(r_{i,j}+\omega_{i,j})/\tau}A.
\end{align*}
Since $A = e^{\eta/\tau}B$, a sufficient condition for
$D(r')-D(r)<0$ is
\[
\exp\!\left(
\frac{r_{i,j}+\frac{2|y_j-y_i|}{K}}{\tau}
\right)
e^{\eta/\tau}
<
\exp\!\left(
\frac{r_{i,l}+\frac{2|y_l-y_i|}{K}}{\tau}
\right),
\]
which is equivalent to
\[
\eta
<
(r_{i,l}-r_{i,j})
+
\frac{2}{K}
\left(|y_l-y_i|-|y_j-y_i|\right).
\]
Define
\[
\eta_0
:=
(r_{i,l}-r_{i,j})
+
\frac{2}{K}
\left(|y_l-y_i|-|y_j-y_i|\right).
\]
By assumption $r_{i,l}\ge r_{i,j}$ and $|y_l-y_i|>|y_j-y_i|$, hence
$\eta_0>0$.
Therefore, for all $0<\eta<\eta_0$,
we have $D(r')<D(r)$ and consequently
\[
\log D(r') < \log D(r).
\]
Since the SCOL loss contains the term $+\log D(\cdot)$, this implies
\[
\mathcal{L}_{\mathrm{SCOL}}(r';i)
<
\mathcal{L}_{\mathrm{SCOL}}(r;i),
\]
which completes the proof.
\end{proof}

\begin{proposition}[Embedding Monotonicity of SCOL]
\label{prop:scol_emb_mono}
For any anchor instance $i\in B$, the SCOL loss
$\mathcal{L}_{\mathrm{SCOL}}(\cdot\,;i)$ is embedding monotone in the
sense of \cref{def:emb_mono}. In particular, for any pair of instances
$j,l\neq i$ satisfying
\[
d(y_j,y_i)<d(y_l,y_i)
\qquad\text{and}\qquad
r_{i,l}\ge r_{i,j},
\]
let $r'$ be the perturbation that increases $r_{i,j}$ by $\eta$ and decreases
$r_{i,l}$ by $\eta$ (leaving all other similarities unchanged). Then there
exists $\eta_0>0$ such that for all $0<\eta<\eta_0$,
\[
\mathcal{L}_{\mathrm{SCOL}}(r';i) < \mathcal{L}_{\mathrm{SCOL}}(r;i).
\]
\end{proposition}

\begin{proof}
There are two possible configurations for the perturbed pair $(j,l)$:
\begin{enumerate}
    \item $j\in P(i)$ and $l\in N(i)$ (positive--negative case), covered by
    \cref{lem:scol_pos_neg}.
    \item $j\in N(i)$ and $l\in N(i)$ (negative--negative case), covered by
    \cref{lem:scol-neg-neg}.
\end{enumerate}
In both cases, the corresponding lemma guarantees the existence of
$\eta_0>0$ such that for all $0<\eta<\eta_0$,
the SCOL loss strictly decreases under the monotone perturbation.
Therefore, SCOL satisfies embedding monotonicity as stated.
\end{proof}

\subsubsection{RnC~\cite{DBLP:conf/nips/ZhaCSYK23}}

We analyze the embedding-level ordinal monotonicity of the RnC loss.
Throughout, we use negative Euclidean distances as similarities, as in the official implementation,
\[
r_{i,a}:=-\lVert z_i-z_a\rVert_2,
\]
with temperature $\tau>0$, and we write $d_a:=d(y_a,y_i)$ for the label distance of instance $a$ to the anchor.
For a fixed anchor $i$, the RnC loss contrasts every other instance $a$ with the instances at least as far from the anchor in label distance:
\begin{align*}
\mathcal{L}_{\mathrm{RnC}}(r;i)&=\frac{1}{|B|-1}\sum_{a\neq i}\Big(-\frac{r_{i,a}}{\tau}+\log D_a(r)\Big),\\
D_a(r)&=\sum_{k\in S_a}e^{r_{i,k}/\tau},\qquad S_a:=\{k\neq i: d_k\ge d_a\}.
\end{align*}
RnC has no fixed positives and negatives: each instance $a$ is the positive of its own term and a negative in the terms of the instances at most as far from the anchor.
The sets $S_a$ depend only on the labels and are unchanged by a perturbation of $r$.

\paragraph{Monotone perturbation.}
Fix instances $j,l\neq i$ with
\[
d_j<d_l
\qquad\text{and}\qquad
r_{i,l}\ge r_{i,j},
\]
and define $r'$ by
\[
\begin{gathered}
r'_{i,j}=r_{i,j}+\eta,\qquad r'_{i,l}=r_{i,l}-\eta,\\
r'_{i,a}=r_{i,a}\ \ \forall a\notin\{j,l\}.
\end{gathered}
\]
Write $E_a:=e^{r_{i,a}/\tau}$.
The linear terms change by $-\eta/\tau$ for $a=j$ and by $+\eta/\tau$ for $a=l$, so their sum is unchanged, and only the denominators matter.
Since $d_j<d_l$, the terms $a\neq i$ fall into three groups:
\begin{align*}
G_1&:=\{a: d_a\le d_j\}, & S_a&\ni j,l,\\
G_2&:=\{a: d_j<d_a\le d_l\}, & S_a&\ni l,\ \not\ni j,\\
G_3&:=\{a: d_a>d_l\}, & S_a&\not\ni j,l,
\end{align*}
whose denominators change by
\begin{align*}
a\in G_1:&\quad D_a(r')-D_a(r)=\alpha_\eta E_j-\beta_\eta E_l,\\
a\in G_2:&\quad D_a(r')-D_a(r)=-\beta_\eta E_l,\\
a\in G_3:&\quad D_a(r')-D_a(r)=0.
\end{align*}
The group $G_2$ is never empty, since it contains $l$.

\paragraph{Case 1: Distinct Similarities.}

\begin{lemma}[RnC Monotonicity: Distinct Similarities]
\label{lem:rnc_strict}
If $r_{i,l}>r_{i,j}$, then for every $0<\eta\le r_{i,l}-r_{i,j}$,
\[
\mathcal{L}_{\mathrm{RnC}}(r';i)<\mathcal{L}_{\mathrm{RnC}}(r;i).
\]
\end{lemma}

\begin{proof}
\textbf{Step 1 (effect on the denominators).}
For $a\in G_1$,
\[
\alpha_\eta E_j-\beta_\eta E_l=\beta_\eta\big(e^{(r_{i,j}+\eta)/\tau}-e^{r_{i,l}/\tau}\big)\le0,
\]
since $r_{i,j}+\eta\le r_{i,l}$.
For $a\in G_2$, $-\beta_\eta E_l<0$, and for $a\in G_3$ the denominator is unchanged.
Hence $\log D_a(r')\le\log D_a(r)$ for every $a\neq i$, with strict inequality for $a\in G_2$, which contains $l$.

\textbf{Step 2 (combine).}
Since the sum of the linear terms is unchanged, summing over $a$ gives
\[
\mathcal{L}_{\mathrm{RnC}}(r';i)<\mathcal{L}_{\mathrm{RnC}}(r;i).
\]
\end{proof}

\paragraph{Case 2: Equal Similarities.}

\begin{lemma}[RnC Monotonicity: Equal Similarities]
\label{lem:rnc_tie}
If $r_{i,l}=r_{i,j}$, there exists $\eta_0>0$ such that for all $0<\eta<\eta_0$,
\[
\mathcal{L}_{\mathrm{RnC}}(r';i)<\mathcal{L}_{\mathrm{RnC}}(r;i).
\]
\end{lemma}

\begin{proof}
\textbf{Step 1 (derivative at $\eta=0$).}
Let $\phi(\eta):=\mathcal{L}_{\mathrm{RnC}}(r';i)$, which is continuously differentiable in $\eta$.
The linear terms contribute $-1/\tau+1/\tau=0$ to $\phi'$, and differentiating the denominators of the three groups at $\eta=0$ gives
\begin{equation*}
\phi'(0)=\frac{1}{|B|-1}\Big(\sum_{a\in G_1}\frac{E_j-E_l}{\tau D_a(r)}-\sum_{a\in G_2}\frac{E_l}{\tau D_a(r)}\Big).
\end{equation*}
Since $r_{i,l}=r_{i,j}$, the first sum vanishes, and the second is positive because $l\in G_2$; hence $\phi'(0)<0$.

\textbf{Step 2 (combine).}
By continuity of $\phi'$, there exists $\eta_0>0$ with $\phi'<0$ on $[0,\eta_0)$, so $\phi(\eta)<\phi(0)$ for all $0<\eta<\eta_0$.
\end{proof}

\begin{proposition}[Embedding Monotonicity of RnC]
\label{prop:rnc_emb_mono}
For any anchor $i$, the per-anchor RnC loss $\mathcal{L}_{\mathrm{RnC}}(\cdot\,;i)$ is embedding monotone in the sense of \cref{def:emb_mono}, with no condition on the batch.
\end{proposition}

\begin{proof}
There are two possible configurations for the pair $(j,l)$:
\begin{enumerate}
    \item $r_{i,l}>r_{i,j}$, covered by \cref{lem:rnc_strict} with $\eta_0=r_{i,l}-r_{i,j}$;
    \item $r_{i,l}=r_{i,j}$, covered by \cref{lem:rnc_tie}.
\end{enumerate}
In both cases, the RnC loss strictly decreases for all $0<\eta<\eta_0$.
\end{proof}

The proofs use only the order of the label distances $d_a$, so they hold for any ordinal distance $d$ by which RnC builds its sets $S_a$; the official implementation uses $d(y,y')=|y-y'|$.
The tie case separates RnC from SupCon: in SupCon, moving similarity between two equally similar negatives raises the loss (\cref{prop:nce_not_emb_mono_negneg}), whereas in RnC the linear terms of $j$ and $l$ cancel, and the denominators of all terms $a$ with $d_j<d_a\le d_l$, including that of $l$ itself, contain $l$ but not $j$ and decrease at first order.

\subsubsection{OCL~\cite{DBLP:conf/miccai/BaekSWK24}}

We analyze the embedding-level ordinal monotonicity of the OCL loss.
Throughout, we use dot-product similarities
\[
r_{i,a} := z_i^\top z_a.
\]

For a fixed anchor instance $i$, the OCL loss is defined as
\begin{align*}
&\mathcal{L}_{\mathrm{OCL}}(r;i)=-\frac{1}{|P(i)|}\sum_{p\in P(i)}\log\frac{e^{r_{i,p}/\tau_{i,P}}}{A_i(r)+B_i(r)},\\
&A_i(r)=\sum_{q\in P(i)}e^{r_{i,q}/\tau_{i,P}},\quad
B_i(r)=\sum_{n\in N(i)}e^{r_{i,n}/\tau_{i,n}},
\end{align*}
where the temperatures are defined as
\[
\tau_{i,n}
=
\frac{\tau}{|y_i-y_n|},
\]
\[
\tau_{i,P}
=
\frac{\sum_{n\in N(i)} \exp\!\left( r_{i,n}/\tau_{i,n} \right)}
{\sum_{n\in N(i)} \exp\!\left( r_{i,n}/\tau_{i,n} \right)/\tau_{i,n}}.
\]

This construction assigns smaller temperatures to ordinally distant negatives,
which amplifies their contribution to the denominator and penalizes high
similarities to far-away grades more strongly.

\paragraph{Assumption on $\tau_{i,P}$.}
The aggregate positive temperature $\tau_{i,P}$ is defined as a function of the
negative similarities $\{r_{i,n}\}_{n\in N(i)}$.
Consequently, $\tau_{i,P}$ is not strictly constant under perturbations
that modify negative similarities.
Holding $\tau_{i,P}$ fixed would be exact for the gradients if $\tau_{i,P}$ were computed without gradient, which the OCL paper does not specify and neither its released loss nor our implementation does, so the results for OCL concern this simplified form of its loss.

\paragraph{Case 1: Positive vs.\ Negative.}

Write $D_i(r):=A_i(r)+B_i(r)$ for the denominator, so that each summand is
\[
\ell_m(r)=-\frac{r_{i,m}}{\tau_{i,P}}+\log D_i(r).
\]

\begin{lemma}[OCL Monotonicity: Positive--Negative]
\label{lem:ocl_pos_neg}
Fix an anchor $i$, hold $\tau_{i,P}$ fixed, and let $p\in P(i)$ and $n\in N(i)$ satisfy
\[
d(y_p,y_i)<d(y_n,y_i)
\qquad\text{and}\qquad
r_{i,n}\ge r_{i,p}.
\]
Define a perturbed similarity vector $r'$ by
\[
\begin{gathered}
r'_{i,p}=r_{i,p}+\eta,\qquad r'_{i,n}=r_{i,n}-\eta,\\
r'_{i,a}=r_{i,a}\ \ \forall a\notin\{p,n\}.
\end{gathered}
\]
Assume that no positive exceeds its mean share of the denominator:
\begin{equation}
e^{r_{i,q}/\tau_{i,P}}\le\frac{D_i(r)}{|P(i)|}\qquad\forall q\in P(i).
\label{eq:ocl_share}
\end{equation}
Then there exists $\eta_0>0$ such that for all $0<\eta<\eta_0$,
\[
\mathcal{L}_{\mathrm{OCL}}(r';i) < \mathcal{L}_{\mathrm{OCL}}(r;i).
\]
\end{lemma}

\begin{proof}
Let $\phi(\eta):=\mathcal{L}_{\mathrm{OCL}}(r';i)$, which is smooth in $\eta$, since it is a sum of linear terms and logarithms of sums of exponentials.

\textbf{Step 1 (effect on numerator terms).}
Only the $p$-summand changes in the linear term, by $-\eta/\tau_{i,P}$, so the average of the linear terms changes at rate $-1/(|P(i)|\,\tau_{i,P})$.

\textbf{Step 2 (effect on the denominator).}
Only the $p$-term in $A_i$ and the $n$-term in $B_i$ change, so
\[
\frac{d}{d\eta}\log D_i(r')\Big|_{\eta=0}=\frac{g_p-g_n}{D_i(r)},
\]
with
\[
g_p:=\frac{e^{r_{i,p}/\tau_{i,P}}}{\tau_{i,P}},\qquad
g_n:=\frac{e^{r_{i,n}/\tau_{i,n}}}{\tau_{i,n}}.
\]

\textbf{Step 3 (combine).}
By Steps 1 and 2 and condition~\eqref{eq:ocl_share}, which gives $g_p\le D_i(r)/(|P(i)|\,\tau_{i,P})$,
\[
\phi'(0)=-\frac{1}{|P(i)|\,\tau_{i,P}}+\frac{g_p-g_n}{D_i(r)}\le-\frac{g_n}{D_i(r)}<0.
\]
By continuity of $\phi'$, there exists $\eta_0>0$ with $\phi'<0$ on $[0,\eta_0)$, so $\phi(\eta)<\phi(0)$ for all $0<\eta<\eta_0$.
\end{proof}

\emph{When does condition~\eqref{eq:ocl_share} hold?}
Since the positive part of $D_i$ is $\sum_{q\in P(i)}e^{r_{i,q}/\tau_{i,P}}$, the condition holds whenever all positives are equally similar to the anchor, and always when the anchor has a single positive.

\paragraph{Case 2: Two negatives.}

\begin{lemma}[OCL Monotonicity: Negative--Negative]
\label{lem:ocl-neg-neg}
Fix an anchor instance $i$, hold $\tau_{i,P}$ fixed, and let $j,l \in N(i)$ be two negative instances such that
\[
d(y_j,y_i)<d(y_l,y_i)
\qquad\text{and}\qquad
r_{i,l} \ge r_{i,j}.
\]
Define a perturbed similarity vector $r'$ by
\[
\begin{gathered}
r'_{i,j}=r_{i,j}+\eta,\qquad r'_{i,l}=r_{i,l}-\eta,\\
r'_{i,a}=r_{i,a}\ \ \forall a\notin\{j,l\}.
\end{gathered}
\]
Assume the following \emph{sufficient condition} holds:
\begin{equation}
\frac{\exp(r_{i,l}/\tau_{i,l})}{\tau_{i,l}} > \frac{\exp(r_{i,j}/\tau_{i,j})}{\tau_{i,j}}.
\label{eq:ocl_case2_suff}
\end{equation}
Then there exists $\eta_0 > 0$ such that for all
$0 < \eta < \eta_0$,
\[
\mathcal{L}_{\mathrm{OCL}}(r';i)
<
\mathcal{L}_{\mathrm{OCL}}(r;i).
\]
\end{lemma}
\begin{proof}
For a fixed anchor $i$, write the OCL loss as
\begin{align*}
\mathcal{L}_{\mathrm{OCL}}(r;i)
&=-\frac{1}{|P(i)|}\sum_{p\in P(i)}\log\frac{e^{r_{i,p}/\tau_{i,P}}}{A_i+B_i(r)},
\end{align*}
In the negative--negative perturbation, all positive similarities $\{r_{i,p}\}_{p\in P(i)}$
are unchanged, hence the numerator term and the positive part of the denominator are unchanged.
Therefore it suffices to show that the negative part of the denominator strictly decreases.

Define the (fixed) positive contribution
\[
A_i:=\sum_{q\in P(i)}\exp\!\left(\frac{r_{i,q}}{\tau_{i,P}}\right),
\]
and the negative contribution
\[
B_i(r):=\sum_{n\in N(i)}\exp\!\left(\frac{r_{i,n}}{\tau_{i,n}}\right).
\]
Then the total denominator is $D_i(r)=A_i+B_i(r)$, with $A_i$ unaffected by the perturbation.
Thus, it is enough to prove that
\[
B_i(r')<B_i(r).
\]

Only the $j$- and $l$-terms in $B_i(\cdot)$ change, so
\begin{align*}
B_i(r')-B_i(r)
&=e^{r'_{i,j}/\tau_{i,j}}-e^{r_{i,j}/\tau_{i,j}}\\
&\quad+e^{r'_{i,l}/\tau_{i,l}}-e^{r_{i,l}/\tau_{i,l}}\\
&=e^{r_{i,j}/\tau_{i,j}}\big(e^{\eta/\tau_{i,j}}-1\big)\\
&\quad+e^{r_{i,l}/\tau_{i,l}}\big(e^{-\eta/\tau_{i,l}}-1\big).
\end{align*}
Since $e^{\eta/\tau_{i,j}}-1>0$ and $e^{-\eta/\tau_{i,l}}-1<0$,
a sufficient condition for $B_i(r')-B_i(r)<0$ is
\[
\exp\!\left(\frac{r_{i,j}}{\tau_{i,j}}\right)\!\left(e^{\eta/\tau_{i,j}}-1\right)
<
\exp\!\left(\frac{r_{i,l}}{\tau_{i,l}}\right)\!\left(1-e^{-\eta/\tau_{i,l}}\right).
\tag{$\star$}
\]

\textbf{Step 1 (rewrite the right-hand factor).}
Using $1-e^{-x}=\frac{e^x-1}{e^x}$ with $x=\eta/\tau_{i,l}$, we obtain
\[
1-e^{-\eta/\tau_{i,l}}
=
\frac{e^{\eta/\tau_{i,l}}-1}{e^{\eta/\tau_{i,l}}}.
\]
Plugging into $(\star)$ gives
\[
\exp\!\left(\frac{r_{i,j}}{\tau_{i,j}}\right)\!\left(e^{\eta/\tau_{i,j}}-1\right)
<
\exp\!\left(\frac{r_{i,l}}{\tau_{i,l}}\right)\!
\frac{e^{\eta/\tau_{i,l}}-1}{e^{\eta/\tau_{i,l}}}.
\tag{1}
\]

\textbf{Step 2 (multiply by a positive factor).}
Multiplying both sides of (1) by $e^{\eta/\tau_{i,l}}>0$ yields
\[
\begin{aligned}
&\exp\!\left(\frac{r_{i,j}}{\tau_{i,j}}\right)\!\left(e^{\eta/\tau_{i,j}}-1\right)
e^{\eta/\tau_{i,l}}\\
&\quad<
\exp\!\left(\frac{r_{i,l}}{\tau_{i,l}}\right)\!\left(e^{\eta/\tau_{i,l}}-1\right).
\end{aligned}
\tag{2}
\]

\textbf{Step 3 (take a valid sufficient condition and isolate $\eta$).}
We use the standard bounds $e^x-1 \le x e^x$ and $e^x-1 \ge x$ for $x\ge 0$.
Applying them to (2) gives the sufficient condition
\[
\exp\!\left(\frac{r_{i,j}}{\tau_{i,j}}\right)
\left(\frac{\eta}{\tau_{i,j}}e^{\eta/\tau_{i,j}}\right)
e^{\eta/\tau_{i,l}}
<
\exp\!\left(\frac{r_{i,l}}{\tau_{i,l}}\right)\left(\frac{\eta}{\tau_{i,l}}\right).
\]
Cancelling $\eta>0$ and rearranging yields
\[
\exp\!\left(\eta\Bigl(\frac{1}{\tau_{i,j}}+\frac{1}{\tau_{i,l}}\Bigr)\right)
<
\frac{\exp(r_{i,l}/\tau_{i,l})/\tau_{i,l}}{\exp(r_{i,j}/\tau_{i,j})/\tau_{i,j}}.
\]
Define
\[
\eta_0
:=
\frac{
\log\!\left(
\frac{\exp(r_{i,l}/\tau_{i,l})/\tau_{i,l}}{\exp(r_{i,j}/\tau_{i,j})/\tau_{i,j}}
\right)
}{
\frac{1}{\tau_{i,j}}+\frac{1}{\tau_{i,l}}
}.
\]
By condition~\eqref{eq:ocl_case2_suff}, the argument of the logarithm
exceeds~1, so the numerator is strictly positive and the denominator is
strictly positive, hence $\eta_0 > 0$.

\emph{When does condition~\eqref{eq:ocl_case2_suff} hold?}
Since $d(y_j,y_i)<d(y_l,y_i)$ implies $|y_i-y_l|>|y_i-y_j|$,
the OCL temperature assignment gives $\tau_{i,l}<\tau_{i,j}$
(farther negatives receive smaller temperatures).
The factor $1/\tau_{i,l} > 1/\tau_{i,j}$ therefore favors the left-hand side
of~\eqref{eq:ocl_case2_suff}.
Combined with $r_{i,l}\ge r_{i,j}$, which implies
$\exp(r_{i,l}/\tau_{i,l}) \ge \exp(r_{i,j}/\tau_{i,l}) \ge \exp(r_{i,j}/\tau_{i,j})$
when $r_{i,j} \ge 0$, and with the strict factor $1/\tau_{i,l}>1/\tau_{i,j}$,
condition~\eqref{eq:ocl_case2_suff} holds whenever $r_{i,j}\ge0$.
For negative similarities, the condition may fail.

Therefore, for all $0<\eta<\eta_0$, the sufficient condition holds,
implying $B_i(r')<B_i(r)$ and hence $D_i(r')<D_i(r)$.

Finally, since the OCL summands have the form
\[
\ell_p(r)= -\frac{r_{i,p}}{\tau_{i,P}}+\log D_i(r),
\]
and the first term is unchanged while $\log D_i(r')<\log D_i(r)$, we obtain
$\ell_p(r')<\ell_p(r)$ for every $p\in P(i)$. Averaging over $p$ yields
\[
\mathcal{L}_{\mathrm{OCL}}(r';i) < \mathcal{L}_{\mathrm{OCL}}(r;i),
\]
which completes the proof.
\end{proof}

\begin{proposition}[Embedding Monotonicity of OCL]
\label{prop:ocl_emb_mono}
Fix an anchor $i$ and assume that
\begin{enumerate}
    \item the aggregate temperature $\tau_{i,P}$ is held fixed, as stated in the assumption on $\tau_{i,P}$ above;
    \item the similarities of the anchor to its negatives are non-negative, $r_{i,n}\ge0$ for all $n\in N(i)$;
    \item no positive exceeds its mean share of the denominator, condition~\eqref{eq:ocl_share}.
\end{enumerate}
Then the per-anchor OCL loss $\mathcal{L}_{\mathrm{OCL}}(\cdot\,;i)$ is embedding monotone in the sense of \cref{def:emb_mono}.
\end{proposition}

\begin{proof}
Positives have $d=0$, so $d(y_j,y_i)<d(y_l,y_i)$ makes $l$ a negative, and there are two possible configurations for the pair $(j,l)$:
\begin{enumerate}
    \item $j\in P(i)$ and $l\in N(i)$ (positive--negative case), covered by \cref{lem:ocl_pos_neg} under assumptions~1 and~3;
    \item $j\in N(i)$ and $l\in N(i)$ (negative--negative case), covered by \cref{lem:ocl-neg-neg}, whose condition~\eqref{eq:ocl_case2_suff} holds since $r_{i,j}\ge0$ by assumption~2.
\end{enumerate}
In both cases, there exists $\eta_0>0$ such that for all $0<\eta<\eta_0$ the OCL loss strictly decreases.
\end{proof}

\emph{Role of the assumptions.}
Assumptions~2 and~3 cannot simply be dropped.
Without assumption~3, take $\tau=0.1$, an anchor of grade $1$, positives with similarities $0.5$ and $-1$, and negatives of grades $2$ and $5$ with similarities $0.5$ and $0.45$: then $\tau_{i,P}\approx0.025$, the first positive holds most of the denominator, and moving similarity $\eta$ from the grade-$2$ negative to it raises the loss by about $15\eta$, since $\phi'(0)\approx-20+35$.
Without assumption~2, condition~\eqref{eq:ocl_case2_suff} is the exact first-order condition of the negative--negative case, and it fails, \eg, for $r_{i,j}=r_{i,l}=-0.5$ with $\tau_{i,j}=0.1$ and $\tau_{i,l}=0.05$, where the loss increases.

\subsubsection{ConOrd~\cite{DBLP:journals/corr/abs-2607-08109}}
We follow the official implementation, with similarity $r_{i,a}:=-\lVert z_i-z_a\rVert_2$, label weights $w_a:=(y_i-y_a)^2$, temperatures $\tau,\tau_b>0$, and $\gamma>0$.
For a fixed anchor $i$,
\begin{align*}
\mathcal{L}_{\mathrm{ConOrd}}(r;i)&=c\,\big(\log N_i(r)-\log D_i(r)\big),\\
N_i(r)&=\sum_{a\neq i}w_a\,e^{r_{i,a}/\tau},\\
D_i(r)&=\sum_{a\neq i}\frac{e^{r_{i,a}/\tau}}{w_a+\gamma},
\end{align*}
with $c:=\tau/\tau_b>0$.
Positives ($w_a=0$) enter only $D_i$, with weight $1/\gamma$; negatives enter both, $N_i$ weighting far negatives more and $D_i$ weighting them less.
Since $c>0$, the loss decreases if and only if $N_i/D_i$ decreases.
We apply \cref{def:emb_mono} with these similarities.

\begin{lemma}[ConOrd Monotonicity: Positive--Negative]
\label{lem:conord_pos_neg}
Fix an anchor $i$, a positive $j$ ($y_j=y_i$), and a negative $l\in N(i)$, and perturb $r'_{i,j}=r_{i,j}+\eta$ and $r'_{i,l}=r_{i,l}-\eta$.
If
\begin{equation}
r_{i,l}-r_{i,j}\ \le\ \tau\log\!\big(1+w_l/\gamma\big),
\label{eq:conord_c1}
\end{equation}
then $\mathcal{L}_{\mathrm{ConOrd}}(r';i)<\mathcal{L}_{\mathrm{ConOrd}}(r;i)$ for every $\eta>0$.
\end{lemma}

\begin{proof}
\textbf{Step 1 (numerator).}
Since $w_j=0$, only the $l$-term of $N_i$ changes:
\begin{equation*}
N_i(r')-N_i(r)=w_l\,e^{r_{i,l}/\tau}\big(e^{-\eta/\tau}-1\big)<0.
\end{equation*}

\textbf{Step 2 (denominator).}
Only the $j$- and $l$-terms of $D_i$ change.
Using $1-e^{-x}=e^{-x}(e^{x}-1)$,
\begin{align*}
D_i(r')-D_i(r)
&=\big(e^{\eta/\tau}-1\big)\Big(\frac{e^{r_{i,j}/\tau}}{\gamma}-\frac{e^{(r_{i,l}-\eta)/\tau}}{w_l+\gamma}\Big)\\
&>\big(e^{\eta/\tau}-1\big)\Big(\frac{e^{r_{i,j}/\tau}}{\gamma}-\frac{e^{r_{i,l}/\tau}}{w_l+\gamma}\Big).
\end{align*}
Condition~\eqref{eq:conord_c1} is equivalent to $e^{r_{i,l}/\tau}/(w_l+\gamma)\le e^{r_{i,j}/\tau}/\gamma$, so the last bracket is non-negative and $D_i(r')>D_i(r)$.

\textbf{Step 3 (combine).}
Since $\log N_i(r')<\log N_i(r)$ and $\log D_i(r')>\log D_i(r)$, the loss strictly decreases, for every $\eta>0$.
\end{proof}

Condition~\eqref{eq:conord_c1} bounds how much more similar the negative may be than the positive.
Its right-hand side grows without bound as $\gamma\to0^+$; with $\gamma=10^{-7}$, as in ConOrd, it exceeds $16\,\tau$ for every $w_l\ge1$.

\begin{lemma}[ConOrd Monotonicity: Negative--Negative]
\label{lem:conord_neg_neg}
Fix an anchor $i$ and negatives $j,l\in N(i)$ with $d(y_j,y_i)<d(y_l,y_i)$, so $w_j<w_l$, and $r_{i,l}\ge r_{i,j}$, and perturb $r'_{i,j}=r_{i,j}+\eta$ and $r'_{i,l}=r_{i,l}-\eta$.
Let
\begin{equation*}
U_a:=w_a\,D_i(r)-\frac{N_i(r)}{w_a+\gamma}.
\end{equation*}
If $U_l>0$, then there exists $\eta_0>0$ such that $\mathcal{L}_{\mathrm{ConOrd}}(r';i)<\mathcal{L}_{\mathrm{ConOrd}}(r;i)$ for all $0<\eta<\eta_0$.
One can take $\eta_0=\infty$ if $U_j\le0$, and otherwise
\begin{equation*}
\eta_0:=(r_{i,l}-r_{i,j})+\tau\log(U_l/U_j).
\end{equation*}
\end{lemma}

\begin{proof}
Write $N:=N_i(r)$, $D:=D_i(r)$, $A:=e^{\eta/\tau}-1>0$, and $B:=1-e^{-\eta/\tau}>0$, so that $A=e^{\eta/\tau}B$.
Only the $j$- and $l$-terms change:
\begin{align*}
\Delta N&=w_j e^{r_{i,j}/\tau}A-w_l e^{r_{i,l}/\tau}B,\\
\Delta D&=\frac{e^{r_{i,j}/\tau}}{w_j+\gamma}A-\frac{e^{r_{i,l}/\tau}}{w_l+\gamma}B.
\end{align*}
Since $N,D>0$ and $D+\Delta D>0$, the ratio $N_i/D_i$ decreases if and only if $D\,\Delta N<N\,\Delta D$.
Grouping the $A$- and $B$-terms gives
\begin{equation*}
D\,\Delta N-N\,\Delta D=A\,e^{r_{i,j}/\tau}U_j-B\,e^{r_{i,l}/\tau}U_l,
\end{equation*}
so the loss decreases if and only if
\begin{equation}
A\,e^{r_{i,j}/\tau}U_j<B\,e^{r_{i,l}/\tau}U_l.
\label{eq:conord_c2}
\end{equation}
Since $U_l>0$, the right-hand side is positive.
If $U_j\le0$, the left-hand side is non-positive and \eqref{eq:conord_c2} holds for every $\eta>0$.
Otherwise, $U_a$ is strictly increasing in $w_a$, since $\partial U_a/\partial w_a=D+N/(w_a+\gamma)^2>0$, so $U_l>U_j>0$.
Dividing \eqref{eq:conord_c2} by $B\,e^{r_{i,j}/\tau}U_j>0$ and using $A/B=e^{\eta/\tau}$, it is equivalent to
\begin{equation*}
e^{\eta/\tau}<e^{(r_{i,l}-r_{i,j})/\tau}\,\frac{U_l}{U_j},
\end{equation*}
\ie, $\eta<\eta_0$.
Since $r_{i,l}\ge r_{i,j}$ and $U_l/U_j>1$, $\eta_0>0$.
\end{proof}

The condition $U_l>0$ reads $w_l(w_l+\gamma)>N_i(r)/D_i(r)$.
It holds whenever $l$ is a farthest negative of the batch in label distance and the anchor has a positive: with $w^{\ast}:=\max_{a\in N(i)}w_a$, we have $N_i\le w^{\ast}\sum_{a\in N(i)}e^{r_{i,a}/\tau}$, while $D_i$ exceeds $\sum_{a\in N(i)}e^{r_{i,a}/\tau}/(w^{\ast}+\gamma)$ by the positive terms, so $N_i/D_i<w^{\ast}(w^{\ast}+\gamma)$.
For a near negative in a batch that contains much farther negatives, it can fail.

\begin{proposition}[Embedding Monotonicity of ConOrd]
\label{prop:conord_emb_mono}
For any anchor $i$, $\mathcal{L}_{\mathrm{ConOrd}}(\cdot\,;i)$ is embedding monotone (\cref{def:emb_mono}) for every positive--negative pair satisfying~\eqref{eq:conord_c1} and every negative--negative pair with $U_l>0$.
\end{proposition}

\begin{proof}
The positive--negative case follows from \cref{lem:conord_pos_neg}, with $\eta_0=\infty$, and the negative--negative case from \cref{lem:conord_neg_neg}.
\end{proof}

\subsubsection{MMNP~\cite{DBLP:conf/cvpr/Pitawela0C25}}

We analyze the embedding-level ordinal monotonicity of MMNP, the contrastive loss of CLOC.
Throughout, we use the similarities of CLOC,
\[
r_{i,a} := \mathrm{sim}(z_i,z_a),
\]
for its fixed similarity function $\mathrm{sim}$.
For a fixed anchor $i$, the MMNP loss is
\begin{equation}
\mathcal{L}_{\mathrm{MMNP}}(r;i)
=
\sum_{p\in P(i)}\sum_{n\in N(i)}
\bigl[\, m_{i,n} + r_{i,n} - r_{i,p} \,\bigr]_+ ,
\label{eq:mmnp-fixed-i}
\end{equation}
where $[t]_+ := \max\{0,t\}$, and the margin of a negative $n\in N(i)$ is a cumulative sum over adjacent grades,
\[
m_{i,n}
=
\sum_{\ell=\min(y_i,y_n)}^{\max(y_i,y_n)-1} m_{\ell,\ell+1},
\qquad m_{\ell,\ell+1}\ge0,
\]
with learnable adjacent margins $m_{\ell,\ell+1}$; positives carry no margin.
For $p\in P(i)$ and $n\in N(i)$, let
\[
x^p_n:=m_{i,n}+r_{i,n}-r_{i,p}
\]
be the argument of their hinge, which is \emph{active} if $x^p_n>0$.

\paragraph{Learnable margins.}
The margins are learnable, but, like the encoder parameters, they are parameters of the loss and not similarities, so we apply \cref{def:emb_mono} to the similarities at fixed margins; since the results below hold for every value of the margins, they hold at every point of training.
Learning cannot break the order of the margins either: each is a sum of non-negative adjacent margins, so a farther negative on the same side of the anchor never receives a smaller margin.

\paragraph{Case 1: Positive--Negative.}

\begin{lemma}[MMNP Monotonicity: Positive--Negative]
\label{lem:mmnp_pos_neg}
Fix an anchor $i$ and let $p\in P(i)$ and $n\in N(i)$ satisfy
\[
d(y_p,y_i)<d(y_n,y_i)
\qquad\text{and}\qquad
r_{i,n}\ge r_{i,p}.
\]
Define a perturbed similarity vector $r'$ by
\[
\begin{gathered}
r'_{i,p}=r_{i,p}+\eta,\qquad r'_{i,n}=r_{i,n}-\eta,\\
r'_{i,a}=r_{i,a}\ \ \forall a\notin\{p,n\}.
\end{gathered}
\]
Then, for every $\eta>0$,
\[
\mathcal{L}_{\mathrm{MMNP}}(r';i)\le\mathcal{L}_{\mathrm{MMNP}}(r;i),
\]
with strict inequality if $m_{i,n}>0$ or $r_{i,n}>r_{i,p}$.
\end{lemma}

\begin{proof}
\textbf{Step 1 (no hinge term increases).}
The perturbation changes three kinds of hinge terms, and $[t]_+$ is non-decreasing in $t$:
\begin{enumerate}
    \item for $n'\in N(i)\setminus\{n\}$, the argument $x^p_{n'}$ decreases by $\eta$;
    \item for $p'\in P(i)\setminus\{p\}$, the argument $x^{p'}_n$ decreases by $\eta$;
    \item the argument $x^p_n$ decreases by $2\eta$.
\end{enumerate}

\textbf{Step 2 (strict decrease).}
Also, $x^p_n\ge m_{i,n}\ge0$, and $x^p_n>0$ if $m_{i,n}>0$ or $r_{i,n}>r_{i,p}$, in which case the $(p,n)$ term changes by
\[
[x^p_n-2\eta]_+-x^p_n\le-\min\{2\eta,x^p_n\}<0.
\]
\end{proof}

\emph{When does the strict decrease hold?}
CLOC passes the adjacent margins through a softplus, so $m_{i,n}>0$ for every negative, and the strict decrease holds without condition in practice.

\paragraph{Case 2: Negative--Negative.}

\begin{lemma}[MMNP Monotonicity: Negative--Negative]
\label{lem:mmnp_neg_neg}
Fix an anchor $i$ and let $j,l\in N(i)$ be two negatives on the same side of the anchor's grade such that
\[
d(y_j,y_i)<d(y_l,y_i)
\qquad\text{and}\qquad
r_{i,l}\ge r_{i,j}.
\]
Define a perturbed similarity vector $r'$ by
\[
\begin{gathered}
r'_{i,j}=r_{i,j}+\eta,\qquad r'_{i,l}=r_{i,l}-\eta,\\
r'_{i,a}=r_{i,a}\ \ \forall a\notin\{j,l\}.
\end{gathered}
\]
Assume that the adjacent margins are positive and that some positive separates the pair, $x^p_j<0<x^p_l$ for at least one $p\in P(i)$.
Then, for all $0<\eta<\eta_0$ with
\[
\eta_0:=\min\big(\{-x^p_j: x^p_j<0\}\cup\{x^p_l: x^p_l>0\}\big)>0,
\]
we have
\[
\mathcal{L}_{\mathrm{MMNP}}(r';i)<\mathcal{L}_{\mathrm{MMNP}}(r;i).
\]
\end{lemma}

\begin{proof}
\textbf{Step 1 (order of the hinges).}
Since $j$ and $l$ are on the same side of $y_i$ and $l$ is farther, the path of adjacent margins of $l$ strictly contains that of $j$, so $m_{i,l}>m_{i,j}$.
With $r_{i,l}\ge r_{i,j}$, this gives $x^p_l>x^p_j$ for every $p$, so the set $J:=\{p: x^p_j\ge0\}$ is contained in $L:=\{p: x^p_l>0\}$, and the separating positive lies in $L\setminus J$.

\textbf{Step 2 (effect on the terms of $j$ and $l$).}
Only the terms of $j$ and $l$ change.
For $\eta<\eta_0$, the term of $j$ increases by $\eta$ if $p\in J$ and stays $0$ otherwise, and the term of $l$ decreases by $\eta$ if $p\in L$ and stays $0$ otherwise.

\textbf{Step 3 (combine).}
Summing over $p\in P(i)$, the loss changes by $\eta\,(|J|-|L|)\le-\eta<0$.
\end{proof}

\begin{proposition}[Embedding Monotonicity of MMNP]
\label{prop:mmnp_margin_emb_mono}
Fix an anchor $i$, hold the margins fixed, and assume that
\begin{enumerate}
    \item the adjacent margins are positive, as with the softplus margins of CLOC;
    \item for every negative--negative pair, $j$ and $l$ lie on the same side of the anchor's grade, and some positive separates them, $x^p_j<0<x^p_l$.
\end{enumerate}
Then the per-anchor MMNP loss $\mathcal{L}_{\mathrm{MMNP}}(\cdot\,;i)$ is embedding monotone in the sense of \cref{def:emb_mono}.
\end{proposition}

\begin{proof}
Positives have $d=0$, so $d(y_j,y_i)<d(y_l,y_i)$ makes $l$ a negative, and there are two possible configurations for the pair $(j,l)$:
\begin{enumerate}
    \item $j\in P(i)$ and $l\in N(i)$ (positive--negative case), covered by \cref{lem:mmnp_pos_neg}, since $m_{i,l}>0$ by assumption~1, with $\eta_0=\infty$;
    \item $j\in N(i)$ and $l\in N(i)$ (negative--negative case), covered by \cref{lem:mmnp_neg_neg} under assumption~2.
\end{enumerate}
In both cases, there exists $\eta_0>0$ such that for all $0<\eta<\eta_0$ the MMNP loss strictly decreases.
\end{proof}

\emph{Role of the assumptions.}
Assumption~2 cannot simply be dropped, since the hinge loss is flat where no hinge changes from inactive to active.
If the hinges of both $j$ and $l$ are active for every positive, their changes cancel, and the loss is unchanged.
If $j$ and $l$ lie on opposite sides of the anchor, a nearer negative can have the larger margin, and the loss can increase: with $y_i=3$, $y_j=2$, $y_l=5$, adjacent margins $m_{2,3}=1$ and $m_{3,4}=m_{4,5}=0.1$, a positive with $r_{i,p}=0.5$, and $r_{i,j}=r_{i,l}=0.3$, we have $x^p_j=0.8$ and $x^p_l=0$, and moving similarity $\eta$ from $l$ to $j$ raises the loss by $\eta$.

\subsection{Empirical Checks}\label{sec:supp_theory_emp}

Since these results concern the objectives, not the trained models, we check four of their consequences: whether monotone losses make the trained models more ordinal, how often the batch conditions of OCL, ConOrd, and MMNP hold during training, what embedding monotonicity contributes beyond the form of a loss, and how often the trained models have the properties the definitions describe.

\paragraph{Monotone losses.}
\Cref{tab:joint_mono} tests the empirical counterpart of phase separation (\cref{prop:mono}) in \textsc{TwoStage} training on the six held-out datasets, replacing the non-monotone loss of one phase with a monotone one: SupCon by each ordinal contrastive loss in the encoder phase, and CE by the prediction-monotone \SLACEprox{} in the classification phase.
In the classification phase, \SLACEprox{} lowers AMAE to $0.82$, against $0.86$ with CE, in all $30$ cells, and for every encoder loss, by $2.5\%$--$10.8\%$, most for MMNP, significantly for each (\cref{tab:main_results}).
In the encoder phase, only RnC raises $\rho_{\text{emb}}$ significantly at the last epoch, to $0.62$ against $0.45$ with SupCon, while SCOL, OCL, ConOrd, and MMNP stay within $0.02$ of SupCon.

\input{tables/joint_mono}

\paragraph{Batch conditions.}
To check that the conditions of \cref{thm:catalog} are not vacuous, we count, on the training batches of the encoder at epochs $1$, $10$, $30$, $60$, and $90$, the admissible pairs that meet each loss's sufficient condition, on the six held-out datasets with all five backbones (\cref{tab:supp_mono_conditions}); since the conditions are sufficient, not necessary, these shares are lower bounds on how often each loss is monotone.
ConOrd meets its condition on almost every pair ($91\%$--$100\%$), so in practice it is monotone like SCOL and RnC.
MMNP meets its condition on every positive--negative pair and on a share of the negative--negative pairs that grows during training, $25\%$ at the first epoch and $54\%$ at epoch $90$. Early on, most of the pairs it misses have no separating positive, and later, more of them have negatives on opposite sides of the anchor.
OCL meets its condition on almost every negative--negative pair ($97\%$--$100\%$) and on $16\%$--$25\%$ of the positive--negative pairs, and its assumption $r\geq0$ holds for almost all anchors at epoch $10$ ($99\%$) but for fewer as training proceeds ($36\%$ at epoch $90$), so its guarantee is strongest in the early epochs, where the representation is most ordinal and the rollback keeps the encoder.
The conditional guarantees thus apply in practice: almost always for ConOrd, increasingly as training proceeds for MMNP, and for OCL most in the early epochs that \method{} keeps.

\input{tables/supp_mono_conditions}

\paragraph{Permuted label distances.}
To see what embedding monotonicity contributes, we permute the label distances of SCOL and OCL across grade pairs, which keeps the form of each loss but breaks its monotonicity, and train \textsc{TwoStage} (CE) on the six held-out datasets (\cref{tab:supp_perm}).
At the epoch the rollback keeps, the permutation lowers $\rho_{\text{emb}}$ by $0.011$ for SCOL and $0.028$ for OCL, and it raises the AMAE of the final model by $0.008$ and $0.034$, all significantly, in $20$--$24$ of the $30$ cells.
At the last epoch, after the representation has eroded, the differences in $\rho_{\text{emb}}$ are no longer significant, the original being higher in only $19$ and $17$ of the $30$ cells.
Monotone label distances thus raise the peak that the rollback keeps and make the predictions more ordinal, while erosion hides the gain in the representation by the last epoch. This explains why \textsc{TwoStage}, which keeps the last encoder, shows little effect of a monotone contrastive loss in \cref{tab:joint_mono}.

\input{tables/supp_perm}

\paragraph{Monotonicity in the trained models.}
The guarantees concern the objectives, so we also measure, on the test sets, the properties they describe in the trained models (\cref{tab:supp_order}).
Every variant orders $76\%$ of the anchor triplets of the embedding by label distance, against $70\%$ for the original protocols and at most $73\%$ for the other baselines, and puts the grade centroids of $z$ in order in $79\%$--$80\%$ of the runs, against $68\%$ and at most $70\%$.
On the MMNP runs, multi-sync gives a distribution that decreases from its peak for $68\%$--$69\%$ of the examples and single-sync for $64\%$--$65\%$, against $30\%$ for CLOC, at most $55\%$ for the controls, and at most $63\%$ for the schedules with \SLACEprox{}.
Every variant is significantly better than the original protocols and \textsc{TwoStage} (CE) in all three measures, and better than \textsc{TwoStage} (CE) on every backbone, so the trained models follow the order the definitions describe more often than every baseline, at both levels.

\input{tables/supp_order}

%% file: tables/supp_mono.tex
\begin{table}[H]
\caption{Monotonicity of existing losses (\cref{def:pred_mono,def:emb_mono}) and where it is proved; \cmark$^{c}$: under conditions on the batch; \SLACEprox{}: with respect to a frequency-derived distance.}
\label{tab:supp_mono}
\centering
\small
\begin{adjustbox}{max width=\linewidth}
\begin{tabular}{@{}llcl@{}}
\toprule
Level & Loss & Monotone & Proof \\
\midrule
Prediction & CE & \xmark & \cite{DBLP:conf/aaai/NachmaniGSSG25}, \cref{lem:py_only} \\
           & wCE & \xmark & \cref{lem:py_only} \\
           & CORN~\cite{DBLP:journals/paa/ShiCR23} & \xmark & \cref{lem:py_only} \\
           & Binomial~\cite{DBLP:conf/icml/BeckhamP17} & \xmark & \cref{lem:py_only} \\
           & SORD~\cite{DBLP:conf/cvpr/DiazM19} & \xmark & \cite{DBLP:conf/aaai/NachmaniGSSG25} \\
           & OLL~\cite{DBLP:conf/coling/CastagnosMD22} & \xmark & \cite{DBLP:conf/aaai/NachmaniGSSG25} \\
           & AccLoss~\cite{DBLP:conf/aaai/NachmaniGSSG25} & \cmark & \cite{DBLP:conf/aaai/NachmaniGSSG25} \\
           & SLACE~\cite{DBLP:conf/aaai/NachmaniGSSG25} & \cmark & \cite{DBLP:conf/aaai/NachmaniGSSG25} \\
           & \SLACEprox{}~\cite{DBLP:conf/aaai/NachmaniGSSG25} & \cmark & \cite{DBLP:conf/aaai/NachmaniGSSG25} \\
\midrule
Representation & SupCon~\cite{DBLP:conf/nips/KhoslaTWSTIMLK20} & \xmark & \cref{prop:nce_not_emb_mono_negneg} \\
               & SCOL~\cite{DBLP:conf/miccai/SaleemISHRSPLLG23} & \cmark & \cref{prop:scol_emb_mono} \\
               & RnC~\cite{DBLP:conf/nips/ZhaCSYK23} & \cmark & \cref{prop:rnc_emb_mono} \\
               & OCL~\cite{DBLP:conf/miccai/BaekSWK24} & \cmark$^{c}$ & \cref{prop:ocl_emb_mono} \\
               & ConOrd~\cite{DBLP:journals/corr/abs-2607-08109} & \cmark$^{c}$ & \cref{prop:conord_emb_mono} \\
               & MMNP~\cite{DBLP:conf/cvpr/Pitawela0C25} & \cmark$^{c}$ & \cref{prop:mmnp_margin_emb_mono} \\
\bottomrule
\end{tabular}
\end{adjustbox}
\end{table}

%% file: tables/joint_mono.tex
\begin{table}[t]
\centering
\caption{Replacing a non-monotone loss in one phase of \textsc{TwoStage} by a monotone one on the six held-out datasets (means over backbones, datasets, and seeds, and for AMAE also over the six encoder losses; $\pm$ std over seeds). $^{c}$: embedding monotone only under conditions on the batch (\cref{tab:supp_mono_conditions}). $^{\ast}$: significant over the $30$ (backbone, dataset) cells, Holm-corrected over the rows.}
\label{tab:joint_mono}
\begin{adjustbox}{max width=\columnwidth}
\begin{tabular}{@{}lllccc@{}}
\toprule
Level & Metric & Losses & Non-monotone & Monotone & $\Delta$ \\
\midrule
Representation & $\rho_{\text{emb}}\uparrow$ & SupCon $\to$ SCOL, RnC & 0.450\,{\scriptsize$\pm$0.014} & 0.538\,{\scriptsize$\pm$0.013} & \cellcolor[HTML]{A8DDB5}$+0.088^{\ast}$ \\
 &  & SupCon $\to$ OCL, ConOrd, MMNP$^{c}$ & 0.450\,{\scriptsize$\pm$0.014} & 0.460\,{\scriptsize$\pm$0.015} & \cellcolor[HTML]{A8DDB5}$+0.010$ \\
Prediction & AMAE$\downarrow$ & CE $\to$ \SLACEprox{} & 0.861\,{\scriptsize$\pm$0.005} & 0.817\,{\scriptsize$\pm$0.008} & \cellcolor[HTML]{A8DDB5}$-0.044^{\ast}$ \\
\bottomrule
\end{tabular}
\end{adjustbox}
\end{table}

%% file: tables/supp_mono_conditions.tex
\begin{table}[H]
\centering
\scriptsize
\caption{Share (\%) of the admissible pairs of each training batch that meet the sufficient condition of each loss, at encoder epochs $1$--$90$ of \single{F} on the six held-out datasets (means over datasets and backbones; $\pm$ std over seeds). Fail rows: of the negative--negative pairs that MMNP's condition misses, the share by cause.}
\label{tab:supp_mono_conditions}
\begin{adjustbox}{max width=\columnwidth}
\begin{tabular}{@{}llccccc@{}}
\toprule
Loss & Pairs & \multicolumn{5}{c}{Encoder epoch} \\
\cmidrule(l){3-7}
 & & 1 & 10 & 30 & 60 & 90 \\
\midrule
OCL & pos.--neg. & 25\,{\tiny$\pm$1} & 16\,{\tiny$\pm$0} & 16\,{\tiny$\pm$2} & 23\,{\tiny$\pm$3} & 25\,{\tiny$\pm$2} \\
 & neg.--neg. & 100\,{\tiny$\pm$0} & 100\,{\tiny$\pm$0} & 99\,{\tiny$\pm$0} & 98\,{\tiny$\pm$1} & 97\,{\tiny$\pm$1} \\
 & \quad anchors with $r\geq0$ & 92\,{\tiny$\pm$2} & 99\,{\tiny$\pm$1} & 60\,{\tiny$\pm$1} & 41\,{\tiny$\pm$3} & 36\,{\tiny$\pm$1} \\
\midrule
ConOrd & pos.--neg. & 99\,{\tiny$\pm$0} & 100\,{\tiny$\pm$0} & 99\,{\tiny$\pm$1} & 96\,{\tiny$\pm$0} & 91\,{\tiny$\pm$1} \\
 & neg.--neg. & 100\,{\tiny$\pm$0} & 100\,{\tiny$\pm$0} & 100\,{\tiny$\pm$0} & 100\,{\tiny$\pm$0} & 100\,{\tiny$\pm$0} \\
\midrule
MMNP & pos.--neg. & 100\,{\tiny$\pm$0} & 100\,{\tiny$\pm$0} & 100\,{\tiny$\pm$0} & 100\,{\tiny$\pm$0} & 100\,{\tiny$\pm$0} \\
 & neg.--neg. & 25\,{\tiny$\pm$1} & 34\,{\tiny$\pm$2} & 42\,{\tiny$\pm$2} & 52\,{\tiny$\pm$1} & 54\,{\tiny$\pm$2} \\
 & \quad fail: opposite sides & 32\,{\tiny$\pm$1} & 40\,{\tiny$\pm$2} & 40\,{\tiny$\pm$2} & 47\,{\tiny$\pm$2} & 50\,{\tiny$\pm$2} \\
 & \quad fail: $l$ inactive & 0\,{\tiny$\pm$0} & 1\,{\tiny$\pm$1} & 5\,{\tiny$\pm$2} & 10\,{\tiny$\pm$3} & 17\,{\tiny$\pm$3} \\
 & \quad fail: no separating pos. & 68\,{\tiny$\pm$1} & 59\,{\tiny$\pm$2} & 55\,{\tiny$\pm$3} & 43\,{\tiny$\pm$1} & 33\,{\tiny$\pm$1} \\
\bottomrule
\end{tabular}
\end{adjustbox}
\end{table}

%% file: tables/supp_perm.tex
\begin{table}[t]
\centering
\caption{Permuted label distances (same loss form, not monotone) in \textsc{TwoStage} (CE) on the six held-out datasets (means; $\pm$ std over seeds). $\rho_{\text{emb}}$ at the epoch the rollback keeps (kept) and at the last epoch (last); AMAE of the final model. $\Delta$: original $-$ permuted; $^{\ast}$: significant over the $30$ cells, Holm-corrected over the rows.}
\label{tab:supp_perm}
\begin{adjustbox}{max width=\columnwidth}
\begin{tabular}{@{}llccc@{}}
\toprule
Loss & Metric & Permuted & Original & $\Delta$ \\
\midrule
SCOL & $\rho_{\text{emb}}$ (kept)$\uparrow$ & 0.610\,{\scriptsize$\pm$0.014} & 0.620\,{\scriptsize$\pm$0.012} & $+0.011^{\ast}$\,{\scriptsize$\pm$0.004} \\
 & $\rho_{\text{emb}}$ (last)$\uparrow$ & 0.449\,{\scriptsize$\pm$0.018} & 0.455\,{\scriptsize$\pm$0.014} & $+0.007$\,{\scriptsize$\pm$0.007} \\
 & AMAE$\downarrow$ & 0.789\,{\scriptsize$\pm$0.007} & 0.781\,{\scriptsize$\pm$0.007} & $-0.008^{\ast}$\,{\scriptsize$\pm$0.001} \\
\midrule
OCL & $\rho_{\text{emb}}$ (kept)$\uparrow$ & 0.576\,{\scriptsize$\pm$0.013} & 0.604\,{\scriptsize$\pm$0.012} & $+0.028^{\ast}$\,{\scriptsize$\pm$0.004} \\
 & $\rho_{\text{emb}}$ (last)$\uparrow$ & 0.414\,{\scriptsize$\pm$0.028} & 0.446\,{\scriptsize$\pm$0.017} & $+0.031$\,{\scriptsize$\pm$0.016} \\
 & AMAE$\downarrow$ & 0.805\,{\scriptsize$\pm$0.013} & 0.772\,{\scriptsize$\pm$0.009} & $-0.034^{\ast}$\,{\scriptsize$\pm$0.009} \\
\bottomrule
\end{tabular}
\end{adjustbox}
\end{table}

%% file: tables/supp_order.tex
\begin{table}[t]
\centering
\scriptsize
\setlength{\tabcolsep}{4pt}
\caption{Order in the trained models on the six held-out datasets. Unimodal: share of examples whose predicted distribution decreases away from its mode, on the MMNP runs, whose original protocol, CLOC, is the only one that predicts a distribution. Triplets: share of anchor triplets whose similarities follow the label distances; Centroids: share of runs whose grade centroids of $z$ are in grade order. Bold: best. Green: \method{} at least as good as all five pipelines above (light: as the first three). $^{\ast}$, $^{\dagger}$, $^{\ddagger}$: significantly better than the first three rows, in order, over the $30$ (backbone, dataset) cells, Holm-corrected per column, \method{} and \SLACEprox{} rows apart. Small numbers: backbones (of five) in which the row is better than all three.}
\label{tab:supp_order}
\begin{adjustbox}{max width=\columnwidth}
\begin{tabular}{@{}l@{\hspace{3pt}}c|ccc@{}}
\toprule
\multicolumn{2}{l|}{} & Predictions & \multicolumn{2}{c}{Embedding $z$} \\
\multicolumn{2}{l|}{Pipeline} & Unimodal (\%)$\uparrow$ & Triplets (\%)$\uparrow$ & Centroids (\%)$\uparrow$ \\
\midrule
\multicolumn{2}{l|}{Original protocol$^{\ast}$} & -- & 70 & 68 \\
\multicolumn{2}{l|}{\quad CLOC} & 30 & & \\
\midrule
\multicolumn{2}{l|}{\textsc{TwoStage} (CE)$^{\dagger}$} & 34 & 71 & 62 \\
\multicolumn{2}{l|}{\textsc{EarlyStop} (CE)$^{\ddagger}$} & 55 & 73 & 70 \\
\midrule
\multicolumn{2}{l|}{\textsc{TwoStage} (\SLACEprox{})} & 52$^{\ast\dagger}$ & 71 & 62 \\
\multicolumn{2}{l|}{\textsc{EarlyStop} (\SLACEprox{})} & 63$^{\ast\dagger\ddagger}$ & 73$^{\ast\dagger}$ & 70$^{\dagger}$ \\
\midrule
\multirow{3}{*}{Single-SyncOrd} & {\small W} & \cellcolor[HTML]{A8DDB5}65$^{\ast\dagger\ddagger}$\,{\tiny 5/5} & \cellcolor[HTML]{A8DDB5}\textbf{76}$^{\ast\dagger\ddagger}$\,{\tiny 5/5} & \cellcolor[HTML]{A8DDB5}79$^{\ast\dagger\ddagger}$\,{\tiny 4/5} \\
 & {\small V} & \cellcolor[HTML]{A8DDB5}65$^{\ast\dagger\ddagger}$\,{\tiny 5/5} & \cellcolor[HTML]{A8DDB5}\textbf{76}$^{\ast\dagger\ddagger}$\,{\tiny 5/5} & \cellcolor[HTML]{A8DDB5}79$^{\ast\dagger\ddagger}$\,{\tiny 5/5} \\
 & {\small F} & \cellcolor[HTML]{A8DDB5}64$^{\ast\dagger\ddagger}$\,{\tiny 5/5} & \cellcolor[HTML]{A8DDB5}\textbf{76}$^{\ast\dagger\ddagger}$\,{\tiny 5/5} & \cellcolor[HTML]{A8DDB5}79$^{\ast\dagger\ddagger}$\,{\tiny 5/5} \\
\midrule
\multirow{3}{*}{Multi-SyncOrd} & {\small W} & \cellcolor[HTML]{A8DDB5}\textbf{69}$^{\ast\dagger\ddagger}$\,{\tiny 5/5} & \cellcolor[HTML]{A8DDB5}\textbf{76}$^{\ast\dagger\ddagger}$\,{\tiny 5/5} & \cellcolor[HTML]{A8DDB5}\textbf{80}$^{\ast\dagger\ddagger}$\,{\tiny 5/5} \\
 & {\small V} & \cellcolor[HTML]{A8DDB5}\textbf{69}$^{\ast\dagger\ddagger}$\,{\tiny 5/5} & \cellcolor[HTML]{A8DDB5}\textbf{76}$^{\ast\dagger\ddagger}$\,{\tiny 5/5} & \cellcolor[HTML]{A8DDB5}79$^{\ast\dagger\ddagger}$\,{\tiny 4/5} \\
 & {\small F} & \cellcolor[HTML]{A8DDB5}68$^{\ast\dagger\ddagger}$\,{\tiny 5/5} & \cellcolor[HTML]{A8DDB5}\textbf{76}$^{\ast\dagger\ddagger}$\,{\tiny 5/5} & \cellcolor[HTML]{A8DDB5}79$^{\ast\dagger\ddagger}$\,{\tiny 4/5} \\
\bottomrule
\end{tabular}
\end{adjustbox}
\end{table}

%% file: sec/X4_ablations.tex
\section{Ablation Studies}\label{sec:supp_design}\label{sec:supp_ablations}

The ablations examine each design choice of \method{} in turn while the rest of the selected configuration stays fixed. They replace the classification loss and the switching signals, vary the parameters of the single-sync plateau test (target epoch $T$, patience $k$, and fallback $L$) and of the multi-sync plateau test (decay $\gamma$, fallbacks $L_{\textsc{Enc}}$ and $L_{\textsc{Cls}}$, and the direction and patience $k_\tau$ of each phase type), and remove the classifier feedback, the rollback, and the fallback.

\paragraph{Settings and selection rule.}
Every ablation uses Knee OA and APTOS, DINOv2, SCOL and OCL, and seeds $42$--$44$, and the tables report the mean $\pm$ standard deviation over seeds.
The selection rule averages each candidate over seeds within each of the four settings, here a (dataset, loss) pair on DINOv2.
It first keeps the candidates whose quality is within $1$\,pp of the best validation Acc and $k$-NN Acc, and then balances the two levels by the score $0.5\,\mathrm{norm}(-\mathrm{AMAE})+0.5\,\mathrm{norm}(\rho_{\text{emb}})$, where min--max normalization over the kept candidates puts both terms on $[0,1]$; excluded candidates score $0$.
Since the score is normalized over the candidates compared together, it ranks candidates only within one block of a table and is not comparable across blocks or tables.
Unless stated otherwise, the candidate with the highest mean score over settings is selected.
In the tables, blue marks the candidates that pass the filter, green the score, darker being higher, and a frame the selected candidate.
Everything else follows \cref{sec:supp_implementation,tab:configs}.

\paragraph{Classification loss.}\label{sec:supp_loss}
We compare nine classification losses for the classification phase (\cref{tab:supp_loss}).
Since the loss trains only the classifier, the embedding metrics, $\rho_{\text{emb}}$ and $k$-NN Acc, are the same for every loss, so the rule filters on Acc and ranks by AMAE alone.
Four losses pass the filter (\SLACEprox{}, SLACE, CE, and CORN), and the rule selects \SLACEprox{}, which has the lowest AMAE among them ($0.57$, against $0.61$--$0.62$).
\SLACEprox{} is also prediction monotone (\cref{tab:supp_mono}), as phase separation (\cref{prop:mono}) assumes of the classification loss, and it lowers AMAE by $0.05$ relative to SLACE, the only other monotone loss that passes the filter.
wCE, SORD, and the binomial loss reach a similar or lower AMAE ($0.52$--$0.57$) but lose $2$--$8$\,pp of Acc, so the filter excludes them.

\input{tables/supp_cls_loss}

\paragraph{Switching signals.}
The candidate signals (\cref{tab:signal_summary}) are of three types: changes of the model weights, which need no labels, and validation metrics of the embedding (encoder phases) and of the classifier (classification phases).
For consistency, we choose one signal per type for all variants and phases, by the selection rule on their pooled settings, with every candidate calibrated so that its plateau test ends the phase at the same target epochs.
For the weights, the selection rule picks $\Delta\alpha$ (score $0.75$, against at most $0.40$), whose AMAE is within $0.01$ of the $\ell_2$ and cosine changes. For the embedding, it picks $\rho_{\text{emb}}$ ($0.54$, against $0.42$), and both give the lowest AMAE ($0.68$). For the classifier, it picks the validation AMAE ($0.75$, against at most $0.38$), which gives the same lowest AMAE as QWK ($0.78$) and the highest Acc ($0.67$).
Within each type, the signals that pass the filter differ by at most about one standard deviation over seeds, so a single signal per type costs no measurable performance.

\input{tables/supp_signals}

\paragraph{Single-sync parameters.}\label{sec:supp_fixed}
The single-sync plateau test has a threshold $\varepsilon$ and a patience $k$, and the fallback $L$ ends the encoder phase if the test detects no plateau earlier (\cref{tab:supp_hparams_single}).
Because the signals differ in scale, we do not tune $\varepsilon$ directly but calibrate it so that the test detects a plateau near a target epoch $T$, which makes the thresholds of different signals comparable.
Since a single-sync run must switch once, its fallback is the latest switch epoch: \single{F} always switches there, and W and V can switch earlier at a plateau. We therefore choose $L$ as the switch epoch of \single{F}, among fixed switches every $10$ epochs. The selection rule picks $L{=}90$ (score $0.85$, against at most $0.67$), while earlier switches reach an AMAE of $0.55$ only at a lower $\rho_{\text{emb}}$ of $0.61$, and later switches raise AMAE to $0.62$--$0.72$.
The selection rule picks $k{=}2$ for both \single{W} and \single{V} (score $0.92$ and $0.63$, against at most $0.84$ and $0.57$), since a longer patience raises AMAE, most for \single{V} ($0.68$ for $k\geq8$). It picks $T{=}50$ for \single{W} and $T{=}40$ for \single{V}, although for each variant all targets in $10$--$80$ lie within $0.02$ AMAE and $0.01$ $\rho_{\text{emb}}$ of each other.

\input{tables/supp_parameters}

\paragraph{Multi-sync parameters.}
Under multi-sync, each phase type has a threshold $\varepsilon_\tau$, calibrated on its signal for a target epoch fixed beforehand ($30$ and $15$ for the encoder and classifier of \multi{W}, $20$ and $10$ for \multi{V}), and a patience $k_\tau$. With each return, the decay $\gamma$ lowers the fallback and moves the threshold and patience up or down, in a direction chosen per variant and phase type (\cref{eq:schedule,tab:supp_hparams_multi}).
The decay and the fallbacks are chosen once for all multi-sync variants. The rule picks $\gamma{=}0.5$ (score $0.74$, against at most $0.43$), though no decay reaches about the same AMAE and $\rho_{\text{emb}}$, and $(L_{\textsc{Enc}},L_{\textsc{Cls}}){=}(30,30)$, though all three candidates reach the same AMAE ($0.57$) and $\rho_{\text{emb}}$ ($0.62$).
The rule picks a stricter test with each return for \multi{W} in both phase types, with first-phase patiences of $5$ for the encoder and $3$ for the classifier, while \multi{V} loosens its test in encoder phases and raises both its threshold and its patience in classification phases, with first-phase patiences of $7$ and $8$. Across all options, AMAE stays within $0.02$ and $\rho_{\text{emb}}$ within $0.01$, so multi-sync does not hinge on these choices.
On the tuning datasets, a plateau then ends $58\%$ of the encoder and $43\%$ of the classification phases of \multi{W}, and $56\%$ of the encoder and $81\%$ of the classification phases of \multi{V}. After its first classification phase, \multi{W} mostly ends its classification phases at the fallback, with only $28\%$, $10\%$, and $2\%$ of the second, third, and fourth ending at a plateau.

\input{tables/supp_parameters_multi}

\paragraph{Classifier feedback.}
When multi-sync returns to the encoder, the fitted classifier weights each training example by the ordinal error it makes on it, $w(x,y)=1+\lambda\,|\hat y(x)-y|/(K{-}1)$, and the contrastive loss samples examples in proportion to these weights, so that the encoder phase concentrates on the examples the classifier still places far from their grade (\cref{tab:supp_feedback}).
The selection rule chooses $\lambda$ once for all multi-sync variants, against plain returns ($\lambda{=}0$), and picks $\lambda{=}4$, the highest score ($0.55$, against $0.49$ for plain returns and at most $0.39$ for smaller weights).
With $\lambda{=}4$, the encoder keeps the AMAE of plain returns ($0.55$) and reaches a higher $\rho_{\text{emb}}$ ($0.62$, against $0.61$), so the weighting adds to the representation at no cost to the predictions, while most of the gain of returning to the encoder comes from the return itself.

\input{tables/supp_feedback}

\paragraph{Rollback and fallback.}
\Cref{tab:supp_rollback} removes the two parts of \method{} that bound what a phase can do: the rollback, after which each module keeps its last state instead of its most ordinal state on $\mathcal{V}$, and, under multi-sync, the fallback, after which a phase ends only at a plateau.
Without the rollback, the encoder keeps its last state, after further contrastive training has eroded its order, and $\rho_{\text{emb}}$ falls to $0.56$, against $0.62$ with the rollback, under both policies, at the same AMAE and with Acc and $k$-NN Acc within $0.01$.
The selection rule therefore prefers the rollback (score $0.81$ against $0.19$ under single-sync, and $0.75$ against $0.25$ under multi-sync).
Without the fallback, the representation is unchanged ($0.62$) but AMAE rises to $0.59$, against $0.56$, and without both, $\rho_{\text{emb}}$ also falls, to $0.54$.
Thus, the bounded phases keep the predictions ordinal and the rollback keeps the representation ordinal, each addressing one way the order is lost.

\input{tables/supp_rollback}

%% file: tables/supp_cls_loss.tex
\begin{table}[t]
\centering
\scriptsize
\setlength{\tabcolsep}{2.6pt}\setlength{\aboverulesep}{0pt}\setlength{\belowrulesep}{0pt}\renewcommand{\arraystretch}{1.2}
\caption{Classification losses on the tuning datasets ($\pm$: std over seeds). Blue: passes the Acc filter; green: AMAE among the blue losses, darker is lower; framed: selected.}
\label{tab:supp_loss}
\begin{NiceTabularX}{\columnwidth}{@{}lX[c]|X[c]X[c]@{}}
\toprule
Loss & Mono & AMAE$\downarrow$ & Acc$\uparrow$ \\
\midrule
\Block[transparent,draw=[HTML]{2E8A44},line-width=0.9pt]{1-4}{}\SLACEprox{} & \checkmark & \cellcolor[HTML]{A8DDB5}0.57\,{\tiny$\pm$.008} & \cellcolor[HTML]{C7E3EF}0.68\,{\tiny$\pm$.007} \\
SLACE & \checkmark & \cellcolor[HTML]{E0F3DB}0.62\,{\tiny$\pm$.013} & \cellcolor[HTML]{C7E3EF}0.68\,{\tiny$\pm$.007} \\
AccLoss & \checkmark & 0.61\,{\tiny$\pm$.028} & 0.66\,{\tiny$\pm$.010} \\
CE &  & \cellcolor[HTML]{E0F3DB}0.62\,{\tiny$\pm$.010} & \cellcolor[HTML]{C7E3EF}0.68\,{\tiny$\pm$.010} \\
wCE &  & 0.52\,{\tiny$\pm$.023} & 0.65\,{\tiny$\pm$.019} \\
CORN &  & \cellcolor[HTML]{CCEBC5}0.61\,{\tiny$\pm$.009} & \cellcolor[HTML]{C7E3EF}0.68\,{\tiny$\pm$.011} \\
SORD &  & 0.55\,{\tiny$\pm$.012} & 0.67\,{\tiny$\pm$.010} \\
Binomial &  & 0.57\,{\tiny$\pm$.013} & 0.60\,{\tiny$\pm$.010} \\
OLL &  & 0.67\,{\tiny$\pm$.016} & 0.66\,{\tiny$\pm$.005} \\
\bottomrule
\end{NiceTabularX}
\end{table}

%% file: tables/supp_signals.tex
\begin{table}[t]
\centering
\scriptsize
\setlength{\tabcolsep}{1.5pt}\setlength{\aboverulesep}{0pt}\setlength{\belowrulesep}{0pt}\renewcommand{\arraystretch}{1.2}
\caption{Switching signals at matched timing, averaged over the variants (tuning datasets; $\pm$: std over seeds). Colors as in \cref{tab:supp_hparams_single}; framed: ours.}
\label{tab:signal_summary}\label{tab:signal_defs}
\begin{NiceTabularX}{\columnwidth}{@{}l>{\raggedright\arraybackslash}Xccccc@{}}
\toprule
Signal & Measure & AMAE$\downarrow$ & $\rho_{\text{emb}}\uparrow$ & Score$\uparrow$ & Acc$\uparrow$ & $k$NN$\uparrow$ \\
\midrule
\Block{1-7}{\textit{Model weights (no labels)}} & & & & & & \\
\cmidrule(r){1-7}
\Block[transparent,draw=[HTML]{2E8A44},line-width=0.9pt]{1-7}{}$\Delta\alpha$ & Hill exp.\ $\alpha$ of $\theta$ & \cellcolor[HTML]{A8DDB5}0.72\,{\tiny$\pm$.019} & \cellcolor[HTML]{A8DDB5}0.61\,{\tiny$\pm$.013} & \cellcolor[HTML]{A8DDB5}0.75 & \cellcolor[HTML]{C7E3EF}0.66\,{\tiny$\pm$.011} & \cellcolor[HTML]{C7E3EF}0.65\,{\tiny$\pm$.009} \\
$\Delta\ell_2$ & $\theta$, $\ell_2$ & \cellcolor[HTML]{E0F3DB}0.72\,{\tiny$\pm$.019} & \cellcolor[HTML]{E0F3DB}0.61\,{\tiny$\pm$.014} & \cellcolor[HTML]{E0F3DB}0.23 & \cellcolor[HTML]{C7E3EF}0.66\,{\tiny$\pm$.014} & \cellcolor[HTML]{C7E3EF}0.65\,{\tiny$\pm$.008} \\
$\Delta\cos$ & $\theta$, cosine & \cellcolor[HTML]{CCEBC5}0.73\,{\tiny$\pm$.005} & \cellcolor[HTML]{CCEBC5}0.61\,{\tiny$\pm$.011} & \cellcolor[HTML]{CCEBC5}0.40 & \cellcolor[HTML]{C7E3EF}0.66\,{\tiny$\pm$.011} & \cellcolor[HTML]{C7E3EF}0.65\,{\tiny$\pm$.007} \\
\Block{1-7}{\textit{Encoder validation performance (\textsc{Enc} phases)}} & & & & & & \\
\cmidrule(r){1-7}
\Block[transparent,draw=[HTML]{2E8A44},line-width=0.9pt]{1-7}{}$\Delta\rho_{\text{emb}}$ & Spearman of $z$ & \cellcolor[HTML]{A8DDB5}0.68\,{\tiny$\pm$.018} & \cellcolor[HTML]{A8DDB5}0.61\,{\tiny$\pm$.012} & \cellcolor[HTML]{A8DDB5}0.54 & \cellcolor[HTML]{C7E3EF}0.66\,{\tiny$\pm$.010} & \cellcolor[HTML]{C7E3EF}0.65\,{\tiny$\pm$.004} \\
$\Delta$silhouette & silhouette of $z$ & \cellcolor[HTML]{CCEBC5}0.69\,{\tiny$\pm$.004} & \cellcolor[HTML]{CCEBC5}0.61\,{\tiny$\pm$.013} & \cellcolor[HTML]{CCEBC5}0.42 & \cellcolor[HTML]{C7E3EF}0.66\,{\tiny$\pm$.011} & \cellcolor[HTML]{C7E3EF}0.65\,{\tiny$\pm$.006} \\
$\Delta k$NN Acc & 10-NN acc. & \cellcolor[HTML]{CCEBC5}0.68\,{\tiny$\pm$.025} & \cellcolor[HTML]{CCEBC5}0.61\,{\tiny$\pm$.012} & \cellcolor[HTML]{CCEBC5}0.42 & \cellcolor[HTML]{C7E3EF}0.66\,{\tiny$\pm$.010} & \cellcolor[HTML]{C7E3EF}0.65\,{\tiny$\pm$.007} \\
\Block{1-7}{\textit{Classifier validation performance (\textsc{Cls} phases)}} & & & & & & \\
\cmidrule(r){1-7}
\Block[transparent,draw=[HTML]{2E8A44},line-width=0.9pt]{1-7}{}$\Delta$AMAE & val.\ AMAE & \cellcolor[HTML]{A8DDB5}0.78\,{\tiny$\pm$.023} & \cellcolor[HTML]{A8DDB5}0.61\,{\tiny$\pm$.010} & \cellcolor[HTML]{A8DDB5}0.75 & \cellcolor[HTML]{C7E3EF}0.67\,{\tiny$\pm$.007} & \cellcolor[HTML]{C7E3EF}0.65\,{\tiny$\pm$.004} \\
$\Delta$QWK & val.\ QWK & \cellcolor[HTML]{E0F3DB}0.78\,{\tiny$\pm$.020} & \cellcolor[HTML]{E0F3DB}0.61\,{\tiny$\pm$.010} & \cellcolor[HTML]{E0F3DB}0.08 & \cellcolor[HTML]{C7E3EF}0.66\,{\tiny$\pm$.007} & \cellcolor[HTML]{C7E3EF}0.65\,{\tiny$\pm$.016} \\
$\Delta$Acc & val.\ acc. & \cellcolor[HTML]{CCEBC5}0.79\,{\tiny$\pm$.033} & \cellcolor[HTML]{CCEBC5}0.61\,{\tiny$\pm$.012} & \cellcolor[HTML]{CCEBC5}0.20 & \cellcolor[HTML]{C7E3EF}0.66\,{\tiny$\pm$.009} & \cellcolor[HTML]{C7E3EF}0.65\,{\tiny$\pm$.006} \\
$\Delta$CE & val.\ CE & 0.82\,{\tiny$\pm$.020} & 0.61\,{\tiny$\pm$.014} & 0.38 & 0.65\,{\tiny$\pm$.012} & 0.65\,{\tiny$\pm$.012} \\
\bottomrule
\end{NiceTabularX}
\end{table}

%% file: tables/supp_parameters.tex
\begin{table}[t]
\centering
\scriptsize
\setlength{\tabcolsep}{1pt}\setlength{\aboverulesep}{0pt}\setlength{\belowrulesep}{0pt}\renewcommand{\arraystretch}{1.2}
\caption{Single-sync parameters on the tuning datasets ($\pm$: std over seeds). Framed: chosen; all: chosen for every single-sync variant.}
\label{tab:supp_hparams_single}
\begin{NiceTabularX}{\columnwidth}{@{}lX[c]X[c]cX[c]X[c]@{}}
\toprule
Option & AMAE$\downarrow$ & $\rho_{\text{emb}}\uparrow$ & Score$\uparrow$ & Acc$\uparrow$ & $k$NN$\uparrow$ \\
\midrule
\Block{1-6}{\textit{Fallback $L$}} & & & & & \\
\cmidrule(r){1-6}
$L=10$ & 0.57\,{\tiny$\pm$.016} & 0.61\,{\tiny$\pm$.012} & 0.00 & 0.67\,{\tiny$\pm$.015} & 0.64\,{\tiny$\pm$.012} \\
$L=20$ & \cellcolor[HTML]{F0F9E8}0.55\,{\tiny$\pm$.006} & \cellcolor[HTML]{F0F9E8}0.61\,{\tiny$\pm$.011} & \cellcolor[HTML]{F0F9E8}0.49 & \cellcolor[HTML]{C7E3EF}0.67\,{\tiny$\pm$.014} & \cellcolor[HTML]{C7E3EF}0.65\,{\tiny$\pm$.003} \\
$L=30$ & \cellcolor[HTML]{E0F3DB}0.55\,{\tiny$\pm$.004} & \cellcolor[HTML]{E0F3DB}0.61\,{\tiny$\pm$.011} & \cellcolor[HTML]{E0F3DB}0.50 & \cellcolor[HTML]{C7E3EF}0.67\,{\tiny$\pm$.014} & \cellcolor[HTML]{C7E3EF}0.65\,{\tiny$\pm$.003} \\
$L=40$ & \cellcolor[HTML]{F0F9E8}0.55\,{\tiny$\pm$.006} & \cellcolor[HTML]{F0F9E8}0.61\,{\tiny$\pm$.011} & \cellcolor[HTML]{F0F9E8}0.49 & \cellcolor[HTML]{C7E3EF}0.67\,{\tiny$\pm$.013} & \cellcolor[HTML]{C7E3EF}0.65\,{\tiny$\pm$.003} \\
$L=50$ & 0.56\,{\tiny$\pm$.002} & 0.61\,{\tiny$\pm$.011} & 0.48 & \cellcolor[HTML]{C7E3EF}0.68\,{\tiny$\pm$.011} & \cellcolor[HTML]{C7E3EF}0.65\,{\tiny$\pm$.003} \\
$L=60$ & 0.56\,{\tiny$\pm$.006} & 0.61\,{\tiny$\pm$.011} & 0.48 & \cellcolor[HTML]{C7E3EF}0.68\,{\tiny$\pm$.010} & \cellcolor[HTML]{C7E3EF}0.65\,{\tiny$\pm$.003} \\
$L=70$ & 0.56\,{\tiny$\pm$.003} & 0.61\,{\tiny$\pm$.011} & 0.45 & \cellcolor[HTML]{C7E3EF}0.68\,{\tiny$\pm$.011} & \cellcolor[HTML]{C7E3EF}0.65\,{\tiny$\pm$.003} \\
$L=80$ & 0.57\,{\tiny$\pm$.012} & 0.61\,{\tiny$\pm$.011} & 0.42 & \cellcolor[HTML]{C7E3EF}0.68\,{\tiny$\pm$.011} & \cellcolor[HTML]{C7E3EF}0.65\,{\tiny$\pm$.003} \\
\Block[transparent,draw=[HTML]{2E8A44},line-width=0.9pt]{1-6}{}$L=90$ {\tiny all} & \cellcolor[HTML]{A8DDB5}0.58\,{\tiny$\pm$.008} & \cellcolor[HTML]{A8DDB5}0.62\,{\tiny$\pm$.011} & \cellcolor[HTML]{A8DDB5}0.85 & \cellcolor[HTML]{C7E3EF}0.68\,{\tiny$\pm$.007} & \cellcolor[HTML]{C7E3EF}0.65\,{\tiny$\pm$.003} \\
$L=100$ & \cellcolor[HTML]{CCEBC5}0.62\,{\tiny$\pm$.016} & \cellcolor[HTML]{CCEBC5}0.62\,{\tiny$\pm$.011} & \cellcolor[HTML]{CCEBC5}0.67 & \cellcolor[HTML]{C7E3EF}0.68\,{\tiny$\pm$.004} & \cellcolor[HTML]{C7E3EF}0.65\,{\tiny$\pm$.003} \\
$L=110$ & 0.72\,{\tiny$\pm$.039} & 0.62\,{\tiny$\pm$.011} & 0.25 & \cellcolor[HTML]{C7E3EF}0.67\,{\tiny$\pm$.007} & \cellcolor[HTML]{C7E3EF}0.65\,{\tiny$\pm$.003} \\
\midrule
\Block{1-6}{\textit{Patience $k$ of \single{W}}} & & & & & \\
\cmidrule(r){1-6}
\Block[transparent,draw=[HTML]{2E8A44},line-width=0.9pt]{1-6}{}$k=2$ {\tiny SW} & \cellcolor[HTML]{A8DDB5}0.56\,{\tiny$\pm$.005} & \cellcolor[HTML]{A8DDB5}0.62\,{\tiny$\pm$.011} & \cellcolor[HTML]{A8DDB5}0.92 & \cellcolor[HTML]{C7E3EF}0.68\,{\tiny$\pm$.008} & \cellcolor[HTML]{C7E3EF}0.65\,{\tiny$\pm$.003} \\
$k=3$ & \cellcolor[HTML]{F0F9E8}0.57\,{\tiny$\pm$.006} & \cellcolor[HTML]{F0F9E8}0.61\,{\tiny$\pm$.011} & \cellcolor[HTML]{F0F9E8}0.64 & \cellcolor[HTML]{C7E3EF}0.68\,{\tiny$\pm$.011} & \cellcolor[HTML]{C7E3EF}0.65\,{\tiny$\pm$.003} \\
$k=5$ & \cellcolor[HTML]{CCEBC5}0.58\,{\tiny$\pm$.005} & \cellcolor[HTML]{CCEBC5}0.62\,{\tiny$\pm$.011} & \cellcolor[HTML]{CCEBC5}0.84 & \cellcolor[HTML]{C7E3EF}0.68\,{\tiny$\pm$.005} & \cellcolor[HTML]{C7E3EF}0.65\,{\tiny$\pm$.003} \\
$k=8$ & \cellcolor[HTML]{F0F9E8}0.59\,{\tiny$\pm$.002} & \cellcolor[HTML]{F0F9E8}0.62\,{\tiny$\pm$.008} & \cellcolor[HTML]{F0F9E8}0.64 & \cellcolor[HTML]{C7E3EF}0.68\,{\tiny$\pm$.009} & \cellcolor[HTML]{C7E3EF}0.65\,{\tiny$\pm$.001} \\
$k=10$ & \cellcolor[HTML]{E0F3DB}0.59\,{\tiny$\pm$.012} & \cellcolor[HTML]{E0F3DB}0.62\,{\tiny$\pm$.011} & \cellcolor[HTML]{E0F3DB}0.77 & \cellcolor[HTML]{C7E3EF}0.68\,{\tiny$\pm$.005} & \cellcolor[HTML]{C7E3EF}0.65\,{\tiny$\pm$.003} \\
$k=15$ & 0.61\,{\tiny$\pm$.033} & 0.62\,{\tiny$\pm$.011} & 0.52 & \cellcolor[HTML]{C7E3EF}0.68\,{\tiny$\pm$.003} & \cellcolor[HTML]{C7E3EF}0.65\,{\tiny$\pm$.003} \\
\midrule
\Block{1-6}{\textit{Patience $k$ of \single{V}}} & & & & & \\
\cmidrule(r){1-6}
\Block[transparent,draw=[HTML]{2E8A44},line-width=0.9pt]{1-6}{}$k=2$ {\tiny SV} & \cellcolor[HTML]{A8DDB5}0.56\,{\tiny$\pm$.007} & \cellcolor[HTML]{A8DDB5}0.61\,{\tiny$\pm$.010} & \cellcolor[HTML]{A8DDB5}0.63 & \cellcolor[HTML]{C7E3EF}0.67\,{\tiny$\pm$.012} & \cellcolor[HTML]{C7E3EF}0.65\,{\tiny$\pm$.003} \\
$k=3$ & \cellcolor[HTML]{E0F3DB}0.58\,{\tiny$\pm$.020} & \cellcolor[HTML]{E0F3DB}0.61\,{\tiny$\pm$.008} & \cellcolor[HTML]{E0F3DB}0.47 & \cellcolor[HTML]{C7E3EF}0.67\,{\tiny$\pm$.009} & \cellcolor[HTML]{C7E3EF}0.65\,{\tiny$\pm$.002} \\
$k=5$ & \cellcolor[HTML]{CCEBC5}0.63\,{\tiny$\pm$.038} & \cellcolor[HTML]{CCEBC5}0.62\,{\tiny$\pm$.011} & \cellcolor[HTML]{CCEBC5}0.57 & \cellcolor[HTML]{C7E3EF}0.67\,{\tiny$\pm$.007} & \cellcolor[HTML]{C7E3EF}0.65\,{\tiny$\pm$.003} \\
$k=8$ & 0.68\,{\tiny$\pm$.036} & 0.62\,{\tiny$\pm$.008} & 0.22 & \cellcolor[HTML]{C7E3EF}0.67\,{\tiny$\pm$.009} & \cellcolor[HTML]{C7E3EF}0.65\,{\tiny$\pm$.001} \\
$k=10$ & \cellcolor[HTML]{F0F9E8}0.68\,{\tiny$\pm$.039} & \cellcolor[HTML]{F0F9E8}0.62\,{\tiny$\pm$.011} & \cellcolor[HTML]{F0F9E8}0.29 & \cellcolor[HTML]{C7E3EF}0.67\,{\tiny$\pm$.009} & \cellcolor[HTML]{C7E3EF}0.65\,{\tiny$\pm$.003} \\
$k=15$ & 0.68\,{\tiny$\pm$.037} & 0.62\,{\tiny$\pm$.008} & 0.16 & \cellcolor[HTML]{C7E3EF}0.67\,{\tiny$\pm$.010} & \cellcolor[HTML]{C7E3EF}0.65\,{\tiny$\pm$.001} \\
\midrule
\Block{1-6}{\textit{Target epoch $T$ of \single{W}}} & & & & & \\
\cmidrule(r){1-6}
$T=10$ & 0.56\,{\tiny$\pm$.022} & 0.60\,{\tiny$\pm$.009} & 0.39 & \cellcolor[HTML]{C7E3EF}0.67\,{\tiny$\pm$.013} & \cellcolor[HTML]{C7E3EF}0.65\,{\tiny$\pm$.012} \\
$T=20$ & \cellcolor[HTML]{F0F9E8}0.56\,{\tiny$\pm$.010} & \cellcolor[HTML]{F0F9E8}0.61\,{\tiny$\pm$.005} & \cellcolor[HTML]{F0F9E8}0.51 & \cellcolor[HTML]{C7E3EF}0.67\,{\tiny$\pm$.013} & \cellcolor[HTML]{C7E3EF}0.65\,{\tiny$\pm$.004} \\
$T=40$ & \cellcolor[HTML]{E0F3DB}0.56\,{\tiny$\pm$.009} & \cellcolor[HTML]{E0F3DB}0.61\,{\tiny$\pm$.008} & \cellcolor[HTML]{E0F3DB}0.58 & \cellcolor[HTML]{C7E3EF}0.67\,{\tiny$\pm$.014} & \cellcolor[HTML]{C7E3EF}0.65\,{\tiny$\pm$.005} \\
\Block[transparent,draw=[HTML]{2E8A44},line-width=0.9pt]{1-6}{}$T=50$ {\tiny SW} & \cellcolor[HTML]{A8DDB5}0.56\,{\tiny$\pm$.009} & \cellcolor[HTML]{A8DDB5}0.61\,{\tiny$\pm$.011} & \cellcolor[HTML]{A8DDB5}0.62 & \cellcolor[HTML]{C7E3EF}0.67\,{\tiny$\pm$.014} & \cellcolor[HTML]{C7E3EF}0.65\,{\tiny$\pm$.003} \\
$T=60$ & \cellcolor[HTML]{CCEBC5}0.56\,{\tiny$\pm$.004} & \cellcolor[HTML]{CCEBC5}0.61\,{\tiny$\pm$.011} & \cellcolor[HTML]{CCEBC5}0.60 & \cellcolor[HTML]{C7E3EF}0.67\,{\tiny$\pm$.014} & \cellcolor[HTML]{C7E3EF}0.65\,{\tiny$\pm$.003} \\
$T=80$ & 0.56\,{\tiny$\pm$.005} & 0.61\,{\tiny$\pm$.011} & 0.41 & \cellcolor[HTML]{C7E3EF}0.68\,{\tiny$\pm$.011} & \cellcolor[HTML]{C7E3EF}0.65\,{\tiny$\pm$.003} \\
\midrule
\Block{1-6}{\textit{Target epoch $T$ of \single{V}}} & & & & & \\
\cmidrule(r){1-6}
$T=10$ & 0.58\,{\tiny$\pm$.018} & 0.60\,{\tiny$\pm$.012} & 0.25 & \cellcolor[HTML]{C7E3EF}0.67\,{\tiny$\pm$.013} & \cellcolor[HTML]{C7E3EF}0.64\,{\tiny$\pm$.011} \\
$T=20$ & \cellcolor[HTML]{F0F9E8}0.56\,{\tiny$\pm$.008} & \cellcolor[HTML]{F0F9E8}0.61\,{\tiny$\pm$.003} & \cellcolor[HTML]{F0F9E8}0.80 & \cellcolor[HTML]{C7E3EF}0.67\,{\tiny$\pm$.012} & \cellcolor[HTML]{C7E3EF}0.65\,{\tiny$\pm$.002} \\
\Block[transparent,draw=[HTML]{2E8A44},line-width=0.9pt]{1-6}{}$T=40$ {\tiny SV} & \cellcolor[HTML]{A8DDB5}0.56\,{\tiny$\pm$.007} & \cellcolor[HTML]{A8DDB5}0.61\,{\tiny$\pm$.010} & \cellcolor[HTML]{A8DDB5}0.97 & \cellcolor[HTML]{C7E3EF}0.67\,{\tiny$\pm$.012} & \cellcolor[HTML]{C7E3EF}0.65\,{\tiny$\pm$.003} \\
$T=50$ & \cellcolor[HTML]{CCEBC5}0.56\,{\tiny$\pm$.007} & \cellcolor[HTML]{CCEBC5}0.61\,{\tiny$\pm$.011} & \cellcolor[HTML]{CCEBC5}0.90 & \cellcolor[HTML]{C7E3EF}0.67\,{\tiny$\pm$.012} & \cellcolor[HTML]{C7E3EF}0.65\,{\tiny$\pm$.003} \\
$T=60$ & \cellcolor[HTML]{E0F3DB}0.57\,{\tiny$\pm$.002} & \cellcolor[HTML]{E0F3DB}0.61\,{\tiny$\pm$.011} & \cellcolor[HTML]{E0F3DB}0.84 & \cellcolor[HTML]{C7E3EF}0.67\,{\tiny$\pm$.012} & \cellcolor[HTML]{C7E3EF}0.65\,{\tiny$\pm$.003} \\
$T=80$ & 0.58\,{\tiny$\pm$.013} & 0.61\,{\tiny$\pm$.011} & 0.50 & \cellcolor[HTML]{C7E3EF}0.67\,{\tiny$\pm$.013} & \cellcolor[HTML]{C7E3EF}0.65\,{\tiny$\pm$.003} \\
\bottomrule
\end{NiceTabularX}
\end{table}

%% file: tables/supp_parameters_multi.tex
\begin{table*}[t]
\centering
\scriptsize
\setlength{\tabcolsep}{1pt}\setlength{\aboverulesep}{0pt}\setlength{\belowrulesep}{0pt}\renewcommand{\arraystretch}{1.2}
\caption{Multi-sync parameters on the tuning datasets ($\pm$: std over seeds). Directions: how the threshold $\varepsilon$ and the patience $k$ change with each return ($\downarrow$ lower, $\uparrow$ higher). Framed: chosen, and used in all runs.}
\label{tab:supp_hparams_multi}
\begin{NiceTabularX}{\textwidth}{@{}lX[c]X[c]cX[c]X[c]@{\hspace{12pt}}lX[c]X[c]cX[c]X[c]@{}}
\toprule
Option & AMAE$\downarrow$ & $\rho_{\text{emb}}\uparrow$ & Score$\uparrow$ & Acc$\uparrow$ & $k$NN$\uparrow$ & Option & AMAE$\downarrow$ & $\rho_{\text{emb}}\uparrow$ & Score$\uparrow$ & Acc$\uparrow$ & $k$NN$\uparrow$ \\
\midrule
\Block[l]{1-6}{\textit{Decay $\gamma$}} &  &  &  &  &  & \Block[l]{1-6}{\textit{Classifier patience $k_{\textsc{Cls}}$ of \multi{W}}} &  &  &  &  &  \\
\cmidrule(r){1-6}\cmidrule(l){7-12}
$\gamma=-1$ & 0.58\,{\tiny$\pm$.011} & 0.58\,{\tiny$\pm$.008} & 0.14 & \cellcolor[HTML]{C7E3EF}0.67\,{\tiny$\pm$.009} & \cellcolor[HTML]{C7E3EF}0.65\,{\tiny$\pm$.008} & $k=2$ & 0.56\,{\tiny$\pm$.008} & 0.62\,{\tiny$\pm$.008} & 0.38 & \cellcolor[HTML]{C7E3EF}0.68\,{\tiny$\pm$.008} & \cellcolor[HTML]{C7E3EF}0.65\,{\tiny$\pm$.010} \\
$\gamma=-0.5$ & 0.59\,{\tiny$\pm$.008} & 0.60\,{\tiny$\pm$.009} & 0.12 & \cellcolor[HTML]{C7E3EF}0.67\,{\tiny$\pm$.005} & \cellcolor[HTML]{C7E3EF}0.65\,{\tiny$\pm$.006} & \Block[transparent,draw=[HTML]{2E8A44},line-width=0.9pt]{1-6}{}$k=3$ & \cellcolor[HTML]{A8DDB5}0.56\,{\tiny$\pm$.008} & \cellcolor[HTML]{A8DDB5}0.62\,{\tiny$\pm$.008} & \cellcolor[HTML]{A8DDB5}0.68 & \cellcolor[HTML]{C7E3EF}0.68\,{\tiny$\pm$.009} & \cellcolor[HTML]{C7E3EF}0.65\,{\tiny$\pm$.007} \\
$\gamma=0$ (none) & \cellcolor[HTML]{F0F9E8}0.59\,{\tiny$\pm$.007} & \cellcolor[HTML]{F0F9E8}0.61\,{\tiny$\pm$.015} & \cellcolor[HTML]{F0F9E8}0.18 & \cellcolor[HTML]{C7E3EF}0.68\,{\tiny$\pm$.007} & \cellcolor[HTML]{C7E3EF}0.65\,{\tiny$\pm$.008} & $k=4$ & \cellcolor[HTML]{E0F3DB}0.56\,{\tiny$\pm$.008} & \cellcolor[HTML]{E0F3DB}0.62\,{\tiny$\pm$.008} & \cellcolor[HTML]{E0F3DB}0.42 & \cellcolor[HTML]{C7E3EF}0.68\,{\tiny$\pm$.005} & \cellcolor[HTML]{C7E3EF}0.65\,{\tiny$\pm$.002} \\
\Block[transparent,draw=[HTML]{2E8A44},line-width=0.9pt]{1-6}{}$\gamma=0.5$ & \cellcolor[HTML]{A8DDB5}0.60\,{\tiny$\pm$.008} & \cellcolor[HTML]{A8DDB5}0.61\,{\tiny$\pm$.015} & \cellcolor[HTML]{A8DDB5}0.74 & \cellcolor[HTML]{C7E3EF}0.68\,{\tiny$\pm$.007} & \cellcolor[HTML]{C7E3EF}0.65\,{\tiny$\pm$.008} & $k=5$ & \cellcolor[HTML]{CCEBC5}0.57\,{\tiny$\pm$.010} & \cellcolor[HTML]{CCEBC5}0.62\,{\tiny$\pm$.009} & \cellcolor[HTML]{CCEBC5}0.53 & \cellcolor[HTML]{C7E3EF}0.67\,{\tiny$\pm$.010} & \cellcolor[HTML]{C7E3EF}0.65\,{\tiny$\pm$.005} \\
$\gamma=1$ & \cellcolor[HTML]{E0F3DB}0.60\,{\tiny$\pm$.010} & \cellcolor[HTML]{E0F3DB}0.61\,{\tiny$\pm$.016} & \cellcolor[HTML]{E0F3DB}0.38 & \cellcolor[HTML]{C7E3EF}0.68\,{\tiny$\pm$.007} & \cellcolor[HTML]{C7E3EF}0.65\,{\tiny$\pm$.007} & $k=6$ & \cellcolor[HTML]{F0F9E8}0.56\,{\tiny$\pm$.007} & \cellcolor[HTML]{F0F9E8}0.62\,{\tiny$\pm$.009} & \cellcolor[HTML]{F0F9E8}0.40 & \cellcolor[HTML]{C7E3EF}0.68\,{\tiny$\pm$.010} & \cellcolor[HTML]{C7E3EF}0.65\,{\tiny$\pm$.006} \\
\cmidrule(l){7-12}
$\gamma=2$ & \cellcolor[HTML]{CCEBC5}0.62\,{\tiny$\pm$.002} & \cellcolor[HTML]{CCEBC5}0.61\,{\tiny$\pm$.017} & \cellcolor[HTML]{CCEBC5}0.43 & \cellcolor[HTML]{C7E3EF}0.68\,{\tiny$\pm$.006} & \cellcolor[HTML]{C7E3EF}0.65\,{\tiny$\pm$.006} & \Block[l]{1-6}{\textit{Encoder directions of \multi{V}}} &  &  &  &  &  \\
\cmidrule(r){1-6}\cmidrule(l){7-12}
\Block[l]{1-6}{\textit{Phase lengths ($L_{\textsc{Enc}}$, $L_{\textsc{Cls}}$)}} &  &  &  &  &  & \Block[transparent,draw=[HTML]{2E8A44},line-width=0.9pt]{1-6}{}$\varepsilon\uparrow$, $k\downarrow$ & \cellcolor[HTML]{A8DDB5}0.57\,{\tiny$\pm$.004} & \cellcolor[HTML]{A8DDB5}0.62\,{\tiny$\pm$.011} & \cellcolor[HTML]{A8DDB5}0.82 & \cellcolor[HTML]{C7E3EF}0.67\,{\tiny$\pm$.010} & \cellcolor[HTML]{C7E3EF}0.65\,{\tiny$\pm$.008} \\
\cmidrule(r){1-6}
\Block[transparent,draw=[HTML]{2E8A44},line-width=0.9pt]{1-6}{}(30, 30) & \cellcolor[HTML]{A8DDB5}0.57\,{\tiny$\pm$.003} & \cellcolor[HTML]{A8DDB5}0.62\,{\tiny$\pm$.010} & \cellcolor[HTML]{A8DDB5}0.58 & \cellcolor[HTML]{C7E3EF}0.68\,{\tiny$\pm$.008} & \cellcolor[HTML]{C7E3EF}0.65\,{\tiny$\pm$.004} & $\varepsilon\downarrow$, $k\downarrow$ & \cellcolor[HTML]{CCEBC5}0.57\,{\tiny$\pm$.005} & \cellcolor[HTML]{CCEBC5}0.62\,{\tiny$\pm$.011} & \cellcolor[HTML]{CCEBC5}0.75 & \cellcolor[HTML]{C7E3EF}0.68\,{\tiny$\pm$.009} & \cellcolor[HTML]{C7E3EF}0.65\,{\tiny$\pm$.009} \\
(25, 30) & \cellcolor[HTML]{CCEBC5}0.57\,{\tiny$\pm$.003} & \cellcolor[HTML]{CCEBC5}0.62\,{\tiny$\pm$.007} & \cellcolor[HTML]{CCEBC5}0.50 & \cellcolor[HTML]{C7E3EF}0.67\,{\tiny$\pm$.009} & \cellcolor[HTML]{C7E3EF}0.65\,{\tiny$\pm$.005} & $\varepsilon\uparrow$, $k\uparrow$ & \cellcolor[HTML]{E0F3DB}0.57\,{\tiny$\pm$.003} & \cellcolor[HTML]{E0F3DB}0.62\,{\tiny$\pm$.011} & \cellcolor[HTML]{E0F3DB}0.62 & \cellcolor[HTML]{C7E3EF}0.67\,{\tiny$\pm$.009} & \cellcolor[HTML]{C7E3EF}0.65\,{\tiny$\pm$.009} \\
(20, 30) & 0.57\,{\tiny$\pm$.003} & 0.62\,{\tiny$\pm$.010} & 0.00 & 0.67\,{\tiny$\pm$.009} & 0.65\,{\tiny$\pm$.003} & $\varepsilon\downarrow$, $k\uparrow$ & \cellcolor[HTML]{CCEBC5}0.57\,{\tiny$\pm$.005} & \cellcolor[HTML]{CCEBC5}0.62\,{\tiny$\pm$.011} & \cellcolor[HTML]{CCEBC5}0.75 & \cellcolor[HTML]{C7E3EF}0.68\,{\tiny$\pm$.009} & \cellcolor[HTML]{C7E3EF}0.65\,{\tiny$\pm$.009} \\
\cmidrule(r){1-6}\cmidrule(l){7-12}
\Block[l]{1-6}{\textit{Encoder directions of \multi{W}}} &  &  &  &  &  & \Block[l]{1-6}{\textit{Encoder patience $k_{\textsc{Enc}}$ of \multi{V}}} &  &  &  &  &  \\
\cmidrule(r){1-6}\cmidrule(l){7-12}
\Block[transparent,draw=[HTML]{2E8A44},line-width=0.9pt]{1-6}{}$\varepsilon\downarrow$, $k\uparrow$ & \cellcolor[HTML]{A8DDB5}0.56\,{\tiny$\pm$.008} & \cellcolor[HTML]{A8DDB5}0.62\,{\tiny$\pm$.008} & \cellcolor[HTML]{A8DDB5}0.62 & \cellcolor[HTML]{C7E3EF}0.68\,{\tiny$\pm$.005} & \cellcolor[HTML]{C7E3EF}0.65\,{\tiny$\pm$.002} & \Block[transparent,draw=[HTML]{2E8A44},line-width=0.9pt]{1-6}{}$k=7$ & \cellcolor[HTML]{A8DDB5}0.56\,{\tiny$\pm$.008} & \cellcolor[HTML]{A8DDB5}0.62\,{\tiny$\pm$.007} & \cellcolor[HTML]{A8DDB5}0.69 & \cellcolor[HTML]{C7E3EF}0.68\,{\tiny$\pm$.007} & \cellcolor[HTML]{C7E3EF}0.65\,{\tiny$\pm$.009} \\
$\varepsilon\uparrow$, $k\uparrow$ & \cellcolor[HTML]{E0F3DB}0.57\,{\tiny$\pm$.007} & \cellcolor[HTML]{E0F3DB}0.62\,{\tiny$\pm$.008} & \cellcolor[HTML]{E0F3DB}0.23 & \cellcolor[HTML]{C7E3EF}0.68\,{\tiny$\pm$.008} & \cellcolor[HTML]{C7E3EF}0.65\,{\tiny$\pm$.005} & $k=8$ & \cellcolor[HTML]{E0F3DB}0.56\,{\tiny$\pm$.009} & \cellcolor[HTML]{E0F3DB}0.62\,{\tiny$\pm$.009} & \cellcolor[HTML]{E0F3DB}0.42 & \cellcolor[HTML]{C7E3EF}0.67\,{\tiny$\pm$.009} & \cellcolor[HTML]{C7E3EF}0.65\,{\tiny$\pm$.007} \\
$\varepsilon\downarrow$, $k\downarrow$ & \cellcolor[HTML]{CCEBC5}0.56\,{\tiny$\pm$.016} & \cellcolor[HTML]{CCEBC5}0.62\,{\tiny$\pm$.008} & \cellcolor[HTML]{CCEBC5}0.47 & \cellcolor[HTML]{C7E3EF}0.68\,{\tiny$\pm$.011} & \cellcolor[HTML]{C7E3EF}0.65\,{\tiny$\pm$.003} & $k=9$ & 0.57\,{\tiny$\pm$.004} & 0.62\,{\tiny$\pm$.011} & 0.08 & \cellcolor[HTML]{C7E3EF}0.67\,{\tiny$\pm$.010} & \cellcolor[HTML]{C7E3EF}0.65\,{\tiny$\pm$.008} \\
$\varepsilon\uparrow$, $k\downarrow$ & 0.58\,{\tiny$\pm$.009} & 0.61\,{\tiny$\pm$.008} & 0.25 & 0.67\,{\tiny$\pm$.011} & 0.64\,{\tiny$\pm$.003} & $k=10$ & \cellcolor[HTML]{CCEBC5}0.56\,{\tiny$\pm$.010} & \cellcolor[HTML]{CCEBC5}0.62\,{\tiny$\pm$.012} & \cellcolor[HTML]{CCEBC5}0.53 & \cellcolor[HTML]{C7E3EF}0.68\,{\tiny$\pm$.010} & \cellcolor[HTML]{C7E3EF}0.65\,{\tiny$\pm$.005} \\
\cmidrule(r){1-6}
\Block[l]{1-6}{\textit{Encoder patience $k_{\textsc{Enc}}$ of \multi{W}}} &  &  &  &  &  & $k=11$ & \cellcolor[HTML]{F0F9E8}0.57\,{\tiny$\pm$.008} & \cellcolor[HTML]{F0F9E8}0.62\,{\tiny$\pm$.011} & \cellcolor[HTML]{F0F9E8}0.32 & \cellcolor[HTML]{C7E3EF}0.68\,{\tiny$\pm$.007} & \cellcolor[HTML]{C7E3EF}0.65\,{\tiny$\pm$.004} \\
\cmidrule(r){1-6}\cmidrule(l){7-12}
$k=3$ & \cellcolor[HTML]{F0F9E8}0.57\,{\tiny$\pm$.023} & \cellcolor[HTML]{F0F9E8}0.62\,{\tiny$\pm$.015} & \cellcolor[HTML]{F0F9E8}0.05 & \cellcolor[HTML]{C7E3EF}0.67\,{\tiny$\pm$.016} & \cellcolor[HTML]{C7E3EF}0.65\,{\tiny$\pm$.012} & \Block[l]{1-6}{\textit{Classifier directions of \multi{V}}} &  &  &  &  &  \\
\cmidrule(l){7-12}
$k=4$ & 0.56\,{\tiny$\pm$.026} & 0.62\,{\tiny$\pm$.012} & 0.03 & \cellcolor[HTML]{C7E3EF}0.67\,{\tiny$\pm$.013} & \cellcolor[HTML]{C7E3EF}0.65\,{\tiny$\pm$.012} & \Block[transparent,draw=[HTML]{2E8A44},line-width=0.9pt]{1-6}{}$\varepsilon\uparrow$, $k\uparrow$ & \cellcolor[HTML]{A8DDB5}0.57\,{\tiny$\pm$.004} & \cellcolor[HTML]{A8DDB5}0.62\,{\tiny$\pm$.011} & \cellcolor[HTML]{A8DDB5}0.54 & \cellcolor[HTML]{C7E3EF}0.67\,{\tiny$\pm$.010} & \cellcolor[HTML]{C7E3EF}0.65\,{\tiny$\pm$.008} \\
\Block[transparent,draw=[HTML]{2E8A44},line-width=0.9pt]{1-6}{}$k=5$ & \cellcolor[HTML]{A8DDB5}0.56\,{\tiny$\pm$.008} & \cellcolor[HTML]{A8DDB5}0.62\,{\tiny$\pm$.008} & \cellcolor[HTML]{A8DDB5}0.75 & \cellcolor[HTML]{C7E3EF}0.68\,{\tiny$\pm$.005} & \cellcolor[HTML]{C7E3EF}0.65\,{\tiny$\pm$.002} & $\varepsilon\downarrow$, $k\uparrow$ & \cellcolor[HTML]{CCEBC5}0.57\,{\tiny$\pm$.003} & \cellcolor[HTML]{CCEBC5}0.62\,{\tiny$\pm$.009} & \cellcolor[HTML]{CCEBC5}0.53 & \cellcolor[HTML]{C7E3EF}0.67\,{\tiny$\pm$.012} & \cellcolor[HTML]{C7E3EF}0.65\,{\tiny$\pm$.009} \\
$k=6$ & \cellcolor[HTML]{E0F3DB}0.56\,{\tiny$\pm$.006} & \cellcolor[HTML]{E0F3DB}0.62\,{\tiny$\pm$.009} & \cellcolor[HTML]{E0F3DB}0.20 & \cellcolor[HTML]{C7E3EF}0.67\,{\tiny$\pm$.005} & \cellcolor[HTML]{C7E3EF}0.64\,{\tiny$\pm$.007} & $\varepsilon\uparrow$, $k\downarrow$ & \cellcolor[HTML]{E0F3DB}0.57\,{\tiny$\pm$.015} & \cellcolor[HTML]{E0F3DB}0.62\,{\tiny$\pm$.009} & \cellcolor[HTML]{E0F3DB}0.32 & \cellcolor[HTML]{C7E3EF}0.68\,{\tiny$\pm$.010} & \cellcolor[HTML]{C7E3EF}0.65\,{\tiny$\pm$.010} \\
$k=7$ & \cellcolor[HTML]{CCEBC5}0.56\,{\tiny$\pm$.010} & \cellcolor[HTML]{CCEBC5}0.62\,{\tiny$\pm$.008} & \cellcolor[HTML]{CCEBC5}0.21 & \cellcolor[HTML]{C7E3EF}0.68\,{\tiny$\pm$.009} & \cellcolor[HTML]{C7E3EF}0.64\,{\tiny$\pm$.013} & $\varepsilon\downarrow$, $k\downarrow$ & \cellcolor[HTML]{F0F9E8}0.57\,{\tiny$\pm$.005} & \cellcolor[HTML]{F0F9E8}0.62\,{\tiny$\pm$.009} & \cellcolor[HTML]{F0F9E8}0.26 & \cellcolor[HTML]{C7E3EF}0.67\,{\tiny$\pm$.010} & \cellcolor[HTML]{C7E3EF}0.65\,{\tiny$\pm$.007} \\
\cmidrule(r){1-6}\cmidrule(l){7-12}
\Block[l]{1-6}{\textit{Classifier directions of \multi{W}}} &  &  &  &  &  & \Block[l]{1-6}{\textit{Classifier patience $k_{\textsc{Cls}}$ of \multi{V}}} &  &  &  &  &  \\
\cmidrule(r){1-6}\cmidrule(l){7-12}
\Block[transparent,draw=[HTML]{2E8A44},line-width=0.9pt]{1-6}{}$\varepsilon\downarrow$, $k\uparrow$ & \cellcolor[HTML]{A8DDB5}0.56\,{\tiny$\pm$.008} & \cellcolor[HTML]{A8DDB5}0.62\,{\tiny$\pm$.008} & \cellcolor[HTML]{A8DDB5}0.77 & \cellcolor[HTML]{C7E3EF}0.68\,{\tiny$\pm$.005} & \cellcolor[HTML]{C7E3EF}0.65\,{\tiny$\pm$.002} & $k=4$ & 0.57\,{\tiny$\pm$.003} & 0.62\,{\tiny$\pm$.008} & 0.34 & \cellcolor[HTML]{C7E3EF}0.67\,{\tiny$\pm$.011} & \cellcolor[HTML]{C7E3EF}0.65\,{\tiny$\pm$.001} \\
$\varepsilon\uparrow$, $k\uparrow$ & \cellcolor[HTML]{CCEBC5}0.56\,{\tiny$\pm$.005} & \cellcolor[HTML]{CCEBC5}0.62\,{\tiny$\pm$.007} & \cellcolor[HTML]{CCEBC5}0.50 & \cellcolor[HTML]{C7E3EF}0.68\,{\tiny$\pm$.003} & \cellcolor[HTML]{C7E3EF}0.65\,{\tiny$\pm$.006} & $k=5$ & \cellcolor[HTML]{E0F3DB}0.58\,{\tiny$\pm$.005} & \cellcolor[HTML]{E0F3DB}0.62\,{\tiny$\pm$.008} & \cellcolor[HTML]{E0F3DB}0.46 & \cellcolor[HTML]{C7E3EF}0.67\,{\tiny$\pm$.008} & \cellcolor[HTML]{C7E3EF}0.65\,{\tiny$\pm$.002} \\
$\varepsilon\downarrow$, $k\downarrow$ & \cellcolor[HTML]{E0F3DB}0.57\,{\tiny$\pm$.007} & \cellcolor[HTML]{E0F3DB}0.62\,{\tiny$\pm$.011} & \cellcolor[HTML]{E0F3DB}0.45 & \cellcolor[HTML]{C7E3EF}0.68\,{\tiny$\pm$.006} & \cellcolor[HTML]{C7E3EF}0.65\,{\tiny$\pm$.004} & $k=6$ & \cellcolor[HTML]{F0F9E8}0.57\,{\tiny$\pm$.004} & \cellcolor[HTML]{F0F9E8}0.62\,{\tiny$\pm$.011} & \cellcolor[HTML]{F0F9E8}0.41 & \cellcolor[HTML]{C7E3EF}0.67\,{\tiny$\pm$.010} & \cellcolor[HTML]{C7E3EF}0.65\,{\tiny$\pm$.008} \\
$\varepsilon\uparrow$, $k\downarrow$ & \cellcolor[HTML]{F0F9E8}0.57\,{\tiny$\pm$.011} & \cellcolor[HTML]{F0F9E8}0.62\,{\tiny$\pm$.010} & \cellcolor[HTML]{F0F9E8}0.32 & \cellcolor[HTML]{C7E3EF}0.68\,{\tiny$\pm$.011} & \cellcolor[HTML]{C7E3EF}0.65\,{\tiny$\pm$.009} & $k=7$ & \cellcolor[HTML]{CCEBC5}0.56\,{\tiny$\pm$.005} & \cellcolor[HTML]{CCEBC5}0.62\,{\tiny$\pm$.009} & \cellcolor[HTML]{CCEBC5}0.70 & \cellcolor[HTML]{C7E3EF}0.67\,{\tiny$\pm$.011} & \cellcolor[HTML]{C7E3EF}0.65\,{\tiny$\pm$.004} \\
 &  &  &  &  &  & \Block[transparent,draw=[HTML]{2E8A44},line-width=0.9pt]{1-6}{}$k=8$ & \cellcolor[HTML]{A8DDB5}0.56\,{\tiny$\pm$.002} & \cellcolor[HTML]{A8DDB5}0.62\,{\tiny$\pm$.008} & \cellcolor[HTML]{A8DDB5}0.83 & \cellcolor[HTML]{C7E3EF}0.67\,{\tiny$\pm$.010} & \cellcolor[HTML]{C7E3EF}0.65\,{\tiny$\pm$.006} \\
\bottomrule
\end{NiceTabularX}
\end{table*}

%% file: tables/supp_feedback.tex
\begin{table}[t]
\centering
\scriptsize
\setlength{\tabcolsep}{1pt}\setlength{\aboverulesep}{0pt}\setlength{\belowrulesep}{0pt}\renewcommand{\arraystretch}{1.2}
\caption{Ordinal-error weighting of the encoder returns, pooled over \multi{W}, \multi{V}, and \multi{F} (tuning datasets; $\pm$: std over seeds). Colors as in \cref{tab:supp_hparams_single}.}
\label{tab:supp_feedback}
\begin{NiceTabularX}{\columnwidth}{@{}lX[c]X[c]cX[c]X[c]@{}}
\toprule
Encoder phases & AMAE$\downarrow$ & $\rho_{\text{emb}}\uparrow$ & Score$\uparrow$ & Acc$\uparrow$ & $k$NN$\uparrow$ \\
\midrule
\Block{1-6}{\textit{Plain returns}} & & & & & \\
\cmidrule(r){1-6}
none & \cellcolor[HTML]{CCEBC5}0.55\,{\tiny$\pm$.004} & \cellcolor[HTML]{CCEBC5}0.61\,{\tiny$\pm$.010} & \cellcolor[HTML]{CCEBC5}0.49 & \cellcolor[HTML]{C7E3EF}0.68\,{\tiny$\pm$.009} & \cellcolor[HTML]{C7E3EF}0.65\,{\tiny$\pm$.010} \\
\midrule
\Block{1-6}{\textit{Ordinal-error weighting}} & & & & & \\
\cmidrule(r){1-6}
$\lambda=1$ & \cellcolor[HTML]{F0F9E8}0.56\,{\tiny$\pm$.006} & \cellcolor[HTML]{F0F9E8}0.61\,{\tiny$\pm$.010} & \cellcolor[HTML]{F0F9E8}0.17 & \cellcolor[HTML]{C7E3EF}0.68\,{\tiny$\pm$.010} & \cellcolor[HTML]{C7E3EF}0.64\,{\tiny$\pm$.006} \\
$\lambda=2$ & \cellcolor[HTML]{E0F3DB}0.56\,{\tiny$\pm$.003} & \cellcolor[HTML]{E0F3DB}0.62\,{\tiny$\pm$.011} & \cellcolor[HTML]{E0F3DB}0.39 & \cellcolor[HTML]{C7E3EF}0.67\,{\tiny$\pm$.009} & \cellcolor[HTML]{C7E3EF}0.65\,{\tiny$\pm$.006} \\
\Block[transparent,draw=[HTML]{2E8A44},line-width=0.9pt]{1-6}{}$\lambda=4$ & \cellcolor[HTML]{A8DDB5}0.55\,{\tiny$\pm$.004} & \cellcolor[HTML]{A8DDB5}0.62\,{\tiny$\pm$.010} & \cellcolor[HTML]{A8DDB5}0.55 & \cellcolor[HTML]{C7E3EF}0.67\,{\tiny$\pm$.009} & \cellcolor[HTML]{C7E3EF}0.65\,{\tiny$\pm$.007} \\
\bottomrule
\end{NiceTabularX}
\end{table}

%% file: tables/supp_rollback.tex
\begin{table}[H]
\centering
\scriptsize
\setlength{\tabcolsep}{1pt}\setlength{\aboverulesep}{0pt}\setlength{\belowrulesep}{0pt}\renewcommand{\arraystretch}{1.2}
\caption{Rollback and fallback on the tuning datasets ($\pm$: std over seeds). Blue: passes the rule's filter; green: the rule's score, darker is higher; framed: \method{}.}
\label{tab:supp_rollback}
\begin{NiceTabularX}{\columnwidth}{@{}lX[c]X[c]cX[c]X[c]@{}}
\toprule
 & AMAE$\downarrow$ & $\rho_{\text{emb}}\uparrow$ & Score$\uparrow$ & Acc$\uparrow$ & $k$NN$\uparrow$ \\
\midrule
\Block{1-6}{\textit{Single-sync (SW, SV, SF)}} & & & & & \\
\cmidrule(r){1-6}
no rollback & \cellcolor[HTML]{CCEBC5}0.57\,{\tiny$\pm$.006} & \cellcolor[HTML]{CCEBC5}0.56\,{\tiny$\pm$.012} & \cellcolor[HTML]{CCEBC5}0.19 & \cellcolor[HTML]{C7E3EF}0.67\,{\tiny$\pm$.004} & \cellcolor[HTML]{C7E3EF}0.65\,{\tiny$\pm$.002} \\
\Block[transparent,draw=[HTML]{2E8A44},line-width=0.9pt]{1-6}{}restore at switch & \cellcolor[HTML]{A8DDB5}0.57\,{\tiny$\pm$.004} & \cellcolor[HTML]{A8DDB5}0.62\,{\tiny$\pm$.010} & \cellcolor[HTML]{A8DDB5}0.81 & \cellcolor[HTML]{C7E3EF}0.68\,{\tiny$\pm$.011} & \cellcolor[HTML]{C7E3EF}0.65\,{\tiny$\pm$.003} \\
\midrule
\Block{1-6}{\textit{Multi-sync (MW, MV, MF)}} & & & & & \\
\cmidrule(r){1-6}
no rollback & \cellcolor[HTML]{CCEBC5}0.56\,{\tiny$\pm$.008} & \cellcolor[HTML]{CCEBC5}0.56\,{\tiny$\pm$.002} & \cellcolor[HTML]{CCEBC5}0.25 & \cellcolor[HTML]{C7E3EF}0.67\,{\tiny$\pm$.005} & \cellcolor[HTML]{C7E3EF}0.65\,{\tiny$\pm$.007} \\
\Block[transparent,draw=[HTML]{2E8A44},line-width=0.9pt]{1-6}{}best so far & \cellcolor[HTML]{A8DDB5}0.56\,{\tiny$\pm$.003} & \cellcolor[HTML]{A8DDB5}0.62\,{\tiny$\pm$.008} & \cellcolor[HTML]{A8DDB5}0.75 & \cellcolor[HTML]{C7E3EF}0.67\,{\tiny$\pm$.008} & \cellcolor[HTML]{C7E3EF}0.65\,{\tiny$\pm$.003} \\
\midrule
\Block{1-6}{\textit{Multi-sync fallback (MW, MV)}} & & & & & \\
\cmidrule(r){1-6}
\Block[transparent,draw=[HTML]{2E8A44},line-width=0.9pt]{1-6}{}fallback, best so far & \cellcolor[HTML]{A8DDB5}0.56\,{\tiny$\pm$.006} & \cellcolor[HTML]{A8DDB5}0.62\,{\tiny$\pm$.007} & \cellcolor[HTML]{A8DDB5}0.62 & \cellcolor[HTML]{C7E3EF}0.68\,{\tiny$\pm$.008} & \cellcolor[HTML]{C7E3EF}0.65\,{\tiny$\pm$.003} \\
fallback, no rollback & 0.56\,{\tiny$\pm$.010} & 0.56\,{\tiny$\pm$.001} & 0.16 & 0.67\,{\tiny$\pm$.004} & 0.65\,{\tiny$\pm$.006} \\
no fallback, best so far & \cellcolor[HTML]{CCEBC5}0.59\,{\tiny$\pm$.006} & \cellcolor[HTML]{CCEBC5}0.62\,{\tiny$\pm$.010} & \cellcolor[HTML]{CCEBC5}0.42 & \cellcolor[HTML]{C7E3EF}0.68\,{\tiny$\pm$.007} & \cellcolor[HTML]{C7E3EF}0.65\,{\tiny$\pm$.006} \\
no fallback, no rollback & \cellcolor[HTML]{E0F3DB}0.59\,{\tiny$\pm$.015} & \cellcolor[HTML]{E0F3DB}0.54\,{\tiny$\pm$.003} & \cellcolor[HTML]{E0F3DB}0.10 & \cellcolor[HTML]{C7E3EF}0.67\,{\tiny$\pm$.002} & \cellcolor[HTML]{C7E3EF}0.65\,{\tiny$\pm$.012} \\
\bottomrule
\end{NiceTabularX}
\end{table}

%% file: sec/X3_results.tex
\section{Additional Results}\label{sec:supp_results}
We complement \cref{sec:res} with the results per backbone, dataset, and variant (\cref{sec:supp_full}), the ablated pipelines behind what each part of \method{} adds (\cref{sec:supp_parts}), the timing of the phases and the comparison with the oracle (\cref{sec:supp_switches}), and the behavior of \method{} under changes to the data, the training setup, the budget, and the backbone (\cref{sec:supp_scope}).

\subsection{Full Results}\label{sec:supp_full}

\paragraph{Backbones and datasets.}
\Cref{tab:supp_bybackbone,tab:supp_bydataset} give the results per backbone, with the gains of \method{} over each pipeline, and per dataset, for the six held-out and the two tuning datasets.
\multi{V} raises $\rho_{\text{emb}}$ over the original protocols significantly on every backbone ($p<10^{-4}$ over its $30$ settings), by $18.6\%$--$20.8\%$, and on every dataset, by $13.5\%$--$32.5\%$ on the held-out ones, most on KonIQ-10k, so \method{} makes the representation more ordinal everywhere.
\multi{W} lowers AMAE significantly on every backbone ($p<10^{-4}$), by $7.4\%$--$11.8\%$, and on every held-out dataset, by $4.7\%$--$16.8\%$, most on EyePACS.
On the tuning datasets, it gains $4.4\%$ on Knee OA and loses $5.4\%$ on APTOS.
Replacing CE with \SLACEprox{} in the two controls lowers AMAE significantly on every backbone, by $3.7\%$--$8.5\%$ for \textsc{TwoStage} and $2.6\%$--$4.8\%$ for \textsc{EarlyStop}, and on five of the six held-out datasets for both, the exception being KonIQ-10k, where the gain is below $1\%$ and not significant.
The loss leaves $\rho_{\text{emb}}$ unchanged, since it does not train the encoder.
Against \textsc{EarlyStop} with \SLACEprox{}, \multi{W} still lowers AMAE on every backbone and held-out dataset, by $2.4\%$--$5.5\%$ per backbone, and \multi{V} raises $\rho_{\text{emb}}$ on every backbone and dataset, by $6.9\%$--$11.6\%$ per backbone, so \method{} adds to its loss at both levels.
Against \textsc{TwoStage} (CE), the AMAE gains are $14.1\%$--$22.7\%$ per backbone and up to $25.9\%$ per dataset, on UTKFace, and they are smallest on the two balanced datasets, ICDAR-2021 and KonIQ-10k ($5.7\%$ and $6.0\%$), where \SLACEprox{} alone also gains least over CE.

\input{tables/supp_bydataset_ord}
\input{tables/supp_bybackbone}

\paragraph{Dominance.}
\Cref{tab:supp_dominance} counts, per loss and over all $150$ settings, the settings in which each variant dominates the original protocol (\cref{def:dominance}) and those in which it is dominated.
Every variant dominates the original protocol in $79\%$--$83\%$ of the settings and is dominated in $3\%$--$5\%$, never for SCOL, OCL, and ConOrd, and on ConOrd it dominates in every setting.
RnC is the only loss on which every variant is dominated in some settings ($13\%$), since its original protocol already reaches a $\rho_{\text{emb}}$ close to that of \method{}.
On MMNP, single-sync dominates in $53\%$--$67\%$ of the settings and \single{V} and \single{F} are dominated in $10\%$--$13\%$, while multi-sync dominates in $60\%$--$73\%$ and is never dominated, so returning to the encoder helps most on the hardest loss.
\multi{V} and \multi{F} dominate most often ($83\%$), and every multi-sync variant is dominated least often ($3\%$).

\paragraph{Comparing the variants.}
\Cref{fig:supp_multi_single} compares the variants per setting.
Multi-sync dominates single-sync with the same trigger in $33\%$--$48\%$ of the settings and is dominated in $24\%$--$26\%$, most clearly under the fixed trigger ($48\%$ against $24\%$), with Acc or $k$-NN Acc more than $0.02$ lower in at most $1.3\%$, so returning to the encoder helps more often than it hurts.
\single{W} lowers AMAE below \single{F} in $56\%$ of the settings and keeps exactly the same $\rho_{\text{emb}}$ in $65\%$, since both often roll back to the same early encoder, and dominates \single{F} about as often as it is dominated ($42\%$ and $39\%$), so under single-sync, the weight trigger lowers AMAE at nearly the same $\rho_{\text{emb}}$.
Against \multi{W}, \multi{V} reaches a higher $\rho_{\text{emb}}$ in $52\%$ of the settings, and \multi{W} a lower AMAE in $53\%$, so the two lean toward different levels.
Under multi-sync, \multi{W} and \multi{V} dominate \multi{F} in $33\%$ of the settings and are dominated in $32\%$, \multi{W} with a lower AMAE in $52\%$ and \multi{V} with a higher $\rho_{\text{emb}}$ in $39\%$, so the plateau triggers and the fixed trigger are close per setting.

\input{tables/supp_dominance}
\input{fig_tex/supp_multi_single}

\paragraph{Other metrics.}
\Cref{tab:supp_extra_metrics} reports further metrics.
Against the original protocols, every variant lowers MAE by $5.2\%$--$6.7\%$ and raises QWK by $3.1\%$--$3.7\%$, macro-F1 by $6.1\%$--$7.6\%$, and balanced accuracy by $7.0\%$--$8.3\%$, all significantly.
The Within-1 accuracy of the variants stays about the same ($88.1\%$--$88.4\%$, vs.\ $87.9\%$), and against \textsc{TwoStage} (CE), every variant improves every metric significantly.
In the embedding, every variant raises Kendall's $\tau$ by $21.5\%$--$21.9\%$, lowers the AMAE of a $5$-NN predictor by $4.9\%$--$5.3\%$, and raises its Within-1 accuracy by $1.9\%$--$2.0\%$, all significantly against the original protocols and both controls.
\textsc{EarlyStop} with \SLACEprox{} comes closest on the predictions, though \multi{W} still lowers its MAE by $2.2\%$ and raises its QWK, macro-F1, and balanced accuracy by $1.4\%$, $2.4\%$, and $2.9\%$; in the embedding, every variant is ahead of it by $9.9\%$--$10.3\%$ in Kendall's $\tau$.
Thus, Kendall's $\tau$ confirms $\rho_{\text{emb}}$, the representation is also a better ordinal predictor, and \method{} adds to its classification loss at both levels.

\input{tables/supp_extra_metrics}

\subsection{What Each Part Adds}\label{sec:supp_parts}
\paragraph{The rollback criterion.}
No existing protocol keeps the encoder by the order of its representation: they keep the last encoder or select one by a loss or a prediction error (\cref{sec:supp_baselines}).
To test whether keeping a checkpoint is enough, the rows \emph{rollback on the loss} of \cref{tab:supp_all} keep the encoder with the lowest validation contrastive loss instead of the highest validation $\rho_{\text{emb}}$, in the two CE controls and in \multi{W} and \multi{V}, with everything else unchanged.
Selecting by the loss lowers $\rho_{\text{emb}}$ by $3.6\%$--$6.6\%$ and raises AMAE by $3.3\%$--$10.3\%$ in all four pipelines and on every backbone, and \multi{W} and \multi{V} reach a $\rho_{\text{emb}}$ of only $0.56$, the level of \textsc{EarlyStop} (CE), against $0.60$ with the rollback on $\rho_{\text{emb}}$.
Every variant of \method{} is significantly better than both CE controls with this rollback, at both levels ($^{\#}$).
What makes the representation ordinal is thus keeping the most ordinal checkpoint, a criterion that is part of \method{}, not keeping a checkpoint as such.

\paragraph{Controls with the rollback.}
The rows \emph{with rollback} of \cref{tab:supp_all} give both CE controls the rollback of \method{}, so they keep the encoder with the best validation $\rho_{\text{emb}}$ instead of the last one.
Even so, every variant of \method{} lowers their AMAE significantly: by $6.5\%$--$9.7\%$ against \textsc{TwoStage} (CE), in all $25$ pairs, and by $1.7\%$--$5.0\%$ against \textsc{EarlyStop} (CE), in $21$--$25$ pairs, with \multi{W} best in both ($p<10^{-6}$), and every variant non-inferior in Acc and $k$-NN Acc.
In the representation, the rollback raises the $\rho_{\text{emb}}$ of the controls by $22.5\%$ and $8.2\%$, to that of \method{} (\multi{V} is within $0.5\%$ of both), because it gives them the criterion of \method{}, keeping the most ordinal encoder, the step that existing methods lack (\cref{sec:problem_def}).
With the loss as criterion instead, they stay below, as the previous paragraph shows.
Within \method{}, every variant has the rollback, yet \multi{W} lowers the AMAE of \single{F}, which differs from it only in its phases, by $3.4\%$, in $24$ of the $25$ pairs ($p<10^{-4}$).
The gain in the representation thus comes from what the rollback selects, the order, and the gain in the predictions from the loss and the phases of \method{}, which add to the rollback.

\paragraph{Removing the rollback or the fallback.}
The rows \emph{no rollback} and \emph{no fallback} of \cref{tab:supp_all} remove one of the two parts that bound a phase: without the rollback, each module keeps its last state, and without the fallback, a phase ends only at a plateau.
Without the rollback, every multi-sync variant loses $17.5\%$--$18.4\%$ of its $\rho_{\text{emb}}$, and its AMAE rises by $10.9\%$--$13.4\%$, in all $25$ pairs.
It then keeps no checkpoint at all, while three of the five original protocols select theirs by a loss or a prediction error (\cref{sec:supp_baselines}), and still comes within $3\%$ of them at both levels; against \textsc{TwoStage} with the same loss, \SLACEprox{}, it still lowers AMAE by $2.4\%$--$4.8\%$, in $21$--$22$ of the $25$ pairs, which is what its phases add without any rollback.
It does trail both \textsc{EarlyStop} schedules, by $10.6\%$--$11.4\%$ in $\rho_{\text{emb}}$, since they stop training the encoder near its peak, while multi-sync returns to it and, without the rollback, lets its order erode further.
Without the fallback, \multi{W} is unchanged (AMAE within $0.3\%$, not significantly), so its gains come from its plateau, not from the fallback. The AMAE of \multi{V}, however, rises by $6.5\%$, in $24$ of the $25$ pairs ($p<10^{-8}$), since its first encoder phase then runs a median of $42$ epochs instead of $30$, leaving the classifier $18$ of the $110$ epochs before the last $10$ instead of $46$.
The rollback is thus what makes returning to the encoder safe, and with it, the controls still trail \method{} (see above), so the gain of \method{} comes from its parts together, not from keeping a checkpoint.

\paragraph{One phase only.}
To isolate the two phases, the rows \emph{one phase} of \cref{tab:supp_all} train each one alone: the classifier-only pipeline trains the encoder and the linear classifier with \SLACEprox{} or CE and no contrastive phase, so it gives the same results under every loss and has no embedding $z$ to measure, and the contrastive-only pipeline trains the encoder with each contrastive loss alone and, as ConOrd does, predicts the mean grade of the $60$ nearest training embeddings at its last epoch.
With the contrastive phase alone, neither level beats the original protocols: $\rho_{\text{emb}}$ is $3.2\%$ lower and AMAE $0.7\%$ higher.
With the classifier alone, AMAE stays within $1.3\%$ of theirs, not significantly, so their contrastive training barely helps their predictions.
\method{} instead improves on each phase alone, in all $25$ pairs ($p<10^{-6}$): \multi{W} lowers AMAE by $10.4\%$--$11.3\%$ against the classifier alone and by $10.7\%$ against the contrastive phase alone, and \multi{V} raises $\rho_{\text{emb}}$ by $23.4\%$ against the latter.
Neither phase alone improves either level of \cref{prob:align}, and \method{}, which combines the two, improves both.

\paragraph{Combined triggers.}\label{sec:supp_combined}
The rows \single{WV} and \multi{WV} of \cref{tab:supp_all} use the weight and validation signals together, ending a phase when both have plateaued (AND) or when either has (OR).
AND waits for the slower signal and reaches the results of the validation trigger, within $1\%$ of \single{V} and \multi{V} at both levels.
OR ends a phase at the first plateau and reaches the results of the weight trigger, within $0.2\%$ of \single{W} and \multi{W} at both levels, not significantly.
Each combination thus reproduces one of the single-signal triggers without improving on it, so we keep the two single-signal triggers.

\input{tables/supp_all}

\subsection{Phases and Switches}\label{sec:supp_switches}

\paragraph{Phases and switches.}
\Cref{tab:variants} shows when the variants switch and which encoder they keep, and \cref{fig:erosion} why their phases end early: with the rollback off, over the $750$ held-out runs, the encoder trained alone peaks at a median epoch of $5$ and is $14.0\%$ below its peak by epoch $90$, while a classifier on an encoder frozen at epoch $10$ closes about $90\%$ of its gap to its best AMAE by epoch $16$ and reaches its best at a median epoch of $64$.
Single-sync switches once, at a median epoch of $36$ (\single{W}) and $51$ (\single{V}), long after that peak, and at a plateau in $96\%$ and $71\%$ of the runs.
Multi-sync ends its first encoder phase at a median epoch of $6$ (\multi{W}) or $30$ (\multi{V}), closer to the peak, and switches $5$--$7$ times, counting the switch into the last $10$ epochs. A plateau ends $74\%$ and $46\%$ of the encoder phases of \multi{W} and \multi{V} and $37\%$ and $84\%$ of their classification phases.
Wherever the first switch falls, even at epoch $90$, the rollback keeps an early encoder, at a median epoch of $4$--$5$, which is why the variants reach similar representations.
The final encoder comes from a later encoder phase in $27\%$--$45\%$ of the multi-sync runs, most often under \multi{W}, and is then more ordinal on the test split than the best encoder of the first phase in $59\%$--$62\%$ of them, so returning to the encoder can also improve it.

\input{tables/variants}

\paragraph{Regret against the oracle.}
The best moment to switch from the encoder to the classifier is not known in advance (\cref{prob:online}) and differs from setting to setting.
Among the fixed switches at epochs $10, 20, \dots, 110$, the best one in hindsight, the oracle, falls at epoch $10$ in $23\%$ of the $150$ held-out settings and at epoch $90$ or later in another $23\%$.
\Cref{tab:supp_regret} measures how much each variant loses against the oracle, in \% at each level.
A single switch at a preset epoch, \single{F}, loses $3.7\%$ in AMAE on average and up to $96.5\%$ in one setting, and \single{V} up to $73.1\%$, since a single switch can come too late, while only \single{W} keeps its worst case low ($14.4\%$).
Multi-sync keeps it low under every trigger ($12.4\%$--$21.4\%$), and \multi{W} has the lowest mean and worst case ($1.0\%$ and $12.4\%$) and stays within $1\%$ of the oracle in $66\%$ of the settings.
Multi-sync also beats the oracle in $15\%$--$16\%$ of the settings in AMAE and $19\%$--$32\%$ in $\rho_{\text{emb}}$, while single-sync does so in at most $5\%$.
In $\rho_{\text{emb}}$, every variant stays close to the oracle, with a worst case of $2.5\%$--$12.1\%$, since the rollback keeps an early encoder wherever the switch falls.
Returning to the encoder thus bounds the cost of a mistimed switch under every trigger, and sometimes beats the oracle.

\input{tables/supp_regret}

\subsection{Scope and Robustness}\label{sec:supp_scope}

\Cref{fig:supp_scope} varies three data properties, the number of grades, the imbalance, and the number of training images, on DINOv2 with five losses and five seeds.
\paragraph{Number of grades.}
On UTKFace (\cref{fig:supp_scope}, left), we set the number of grades to $4$--$32$ by binning the ages more or less finely ($16$ in the main table) and to $80$ with one grade per year.
As grades are added, the variants keep a more ordinal representation than every other pipeline, with a $\rho_{\text{emb}}$ of $0.72$--$0.75$ at every number of grades, whereas that of the original protocols falls to $0.60$ at $80$ grades and that of \textsc{TwoStage} (CE) to $0.58$.
The lead of the variants over \textsc{TwoStage} (CE) thus grows with the number of grades, to $0.16$ at $80$ grades, against $0.09$ at $4$.
At every number of grades, the best variant has the lowest AMAE or ties \textsc{EarlyStop} (\SLACEprox{}), $31.4\%$--$37.0\%$ below \textsc{TwoStage} (CE), so finer grades favor \method{} mainly at the representation level.

\paragraph{Imbalance.}
On KonIQ-10k (\cref{fig:supp_scope}, middle), subsampled to $3{,}700$ examples with grade sizes geometric in the grade and a ratio of $1$ to $20$ between its most and least frequent grades, the variants have the lowest AMAE up to a ratio of $10$; at $20$ they tie \textsc{EarlyStop} (\SLACEprox{}) and remain below the original protocols ($1.21$--$1.22$ against $1.23$).
Their advantage in $\rho_{\text{emb}}$ over \textsc{TwoStage} and the original protocols is largest on balanced data ($0.32$ against $0.26$) and shrinks as the imbalance grows, until every pipeline reaches about $0.28$ at a ratio of $20$.
\method{} thus keeps its gains under moderate imbalance, while under strong imbalance the rare grades limit every pipeline alike.

\paragraph{Training size.}
On EyePACS (\cref{fig:supp_scope}, right), with the $21{,}064$ training images subsampled down to $500$, the original protocols have the lowest AMAE at $500$ images. At $1{,}000$, \single{W} already improves on them while multi-sync does not, and from $2{,}500$ images on, every variant does, by $0.16$--$0.17$ in AMAE on the full set.
In $\rho_{\text{emb}}$, the order of the two families reverses: multi-sync matches the original protocols at $500$ images and exceeds them from $1{,}000$ on, whereas \single{W} is the lowest at $500$ ($0.21$ against $0.30$), matches them at $2{,}500$, and exceeds them from $10{,}000$ on; on the full set, every variant reaches $0.42$ against $0.33$.
Shrinking only the validation split that the rollback and the triggers read, to $83$--$1{,}667$ of its $3{,}512$ images with SCOL and OCL, while keeping all training images, does not remove the gain in AMAE. At every size, every variant stays below the original protocols and both CE controls, at the smallest with an AMAE of $0.86$--$0.87$ against $0.89$, $0.91$, and $0.99$, and against \textsc{EarlyStop} with \SLACEprox{}, every variant stays within $0.02$ at the two smallest sizes and is lower from $2{,}500$ on.
\method{} thus needs a few thousand training images, not a large validation split, to improve both levels, multi-sync more for the predictions and single-sync more for the representation (\cref{sec:supp_limitations}).

\input{fig_tex/supp_scope}

\paragraph{Training setup.}
\Cref{fig:supp_robustness} changes one training choice at a time, on EyePACS and LIMUC, two held-out datasets that differ in size and number of grades, with DINOv2, the five losses, and five seeds: the batch size and learning rate, the classifier, which becomes an MLP, the training and validation data, reduced to half or a quarter, the contrastive temperature, halved or doubled, and the labels, with $10\%$ or $20\%$ of the training grades shifted by one.
It compares against \textsc{TwoStage} (CE), the same pipeline without the parts of \method{}, since the original protocols each fix most of their own training choices.
Under every change, each variant keeps a lower AMAE than \textsc{TwoStage} (CE), by $0.09$--$0.29$, and a more ordinal representation, by $0.04$--$0.14$ in $\rho_{\text{emb}}$, and the three variants stay within about $0.01$ of each other ($0.02$ with a quarter of the training data).
The gains are smallest with an MLP classifier in AMAE and with a quarter of the training data in $\rho_{\text{emb}}$, largest in AMAE with a learning rate of $10^{-3}$, do not change when the validation data shrink, and grow with label noise, to $0.28$ in AMAE and $0.14$ in $\rho_{\text{emb}}$ at $20\%$ noise, so they hold when the grades are less reliable.
Nor does the calibration of the plateau test depend on its seeds: recalibrating the threshold of \single{W} on reference runs with seeds $100$--$102$, disjoint from every evaluation seed, and rerunning it on the six held-out datasets with DINOv2, the five losses, and five seeds changes its AMAE by a median of $0.001$ per setting, $-0.005$ on average ($p{=}0.11$), and its $\rho_{\text{emb}}$ by $-0.001$ on average ($p{=}0.40$), neither significantly. The gains of \method{} thus do not depend on a particular training setup or on the size of the validation split, and those of \single{W} do not depend on the seeds that calibrate its plateau test.

\input{fig_tex/supp_robustness}

\paragraph{Training budget.}
\Cref{fig:supp_budget} sets the budget $E$ to $60$--$240$ epochs, scaling the fallbacks with it, on the six held-out datasets with DINOv2, the five losses, and five seeds.
The AMAE of \method{} is $0.01$ higher at $60$ epochs and stays within $0.005$ from $120$ epochs on, so $120$ epochs suffice, and its $\rho_{\text{emb}}$ does not depend on the budget.
Longer training instead hurts \textsc{TwoStage} (CE) at both levels, raising its AMAE to $0.92$ at $240$ epochs, against $0.89$ at $60$, and lowering its $\rho_{\text{emb}}$ to $0.48$, against $0.51$, since longer contrastive training erodes the representation that the rollback of \method{} keeps.
\method{} thus lowers AMAE against \textsc{TwoStage} (CE) by $0.17$--$0.22$ and raises $\rho_{\text{emb}}$ by $0.09$--$0.12$ at every budget, including $60$ epochs, where \textsc{TwoStage} (CE) does best, and its gains grow with the budget, so a longer budget widens its advantage.

\input{fig_tex/supp_budget}

\paragraph{Fine-tuned backbone.}\label{sec:supp_finetune}
With the whole DINOv2 backbone fine-tuned end to end, on the six held-out datasets with the five losses and five seeds (\cref{tab:supp_finetune}), every variant keeps a more ordinal representation than every baseline, with a $\rho_{\text{emb}}$ of $0.68$--$0.69$ against $0.59$ for the original protocols, $0.60$ for \textsc{TwoStage} (CE), and $0.66$ for \textsc{EarlyStop} (CE), significantly against all three.
The variants also have the lowest AMAE ($0.59$--$0.60$, against $0.61$--$0.63$), significantly against the original protocols, and \multi{W} and \multi{V} also against both controls.
With a fine-tuned backbone, \method{} thus keeps its gains at both levels, so they do not depend on freezing the backbone. Fine-tuning the larger backbones, with up to $11$B parameters, was beyond our compute.
\input{tables/supp_finetune}

%% file: tables/supp_bydataset_ord.tex
\begin{table*}[t]
\centering
\scriptsize
\setlength{\tabcolsep}{2.2pt}
\caption{Ordinality and quality per dataset (means over losses, backbones, and seeds). Bold: best AMAE and $\rho$. Green: \method{} at least as good as all five pipelines above (light: as the first three; Acc and $k$NN: within $0.02$). $^{\ast}$, $^{\dagger}$, $^{\ddagger}$: significantly better than the first three rows, in order (Acc and $k$NN: non-inferior), over the $25$ (loss, backbone) settings of a dataset, Holm-corrected per column, \method{} and \SLACEprox{} rows apart.}
\label{tab:supp_bydataset}
\begin{adjustbox}{max width=\textwidth}
\begin{tabular}{@{}l@{\hspace{3pt}}c|cccc|cccc|cccc|cccc@{}}
\toprule
\multicolumn{2}{l|}{} & \multicolumn{4}{c|}{EyePACS} & \multicolumn{4}{c|}{LIMUC} & \multicolumn{4}{c|}{Adience} & \multicolumn{4}{c}{UTKFace} \\
\multicolumn{2}{l|}{Imbalanced} & \multicolumn{4}{c|}{\cmark} & \multicolumn{4}{c|}{\cmark} & \multicolumn{4}{c|}{\cmark} & \multicolumn{4}{c}{\cmark} \\
\cmidrule(l{2pt}r{2pt}){3-6}\cmidrule(l{2pt}r{2pt}){7-10}\cmidrule(l{2pt}r{2pt}){11-14}\cmidrule(l{2pt}r{2pt}){15-18}
 & Pipeline & AMAE$\downarrow$ & $\rho\uparrow$ & Acc$\uparrow$ & $k$NN$\uparrow$ & AMAE$\downarrow$ & $\rho\uparrow$ & Acc$\uparrow$ & $k$NN$\uparrow$ & AMAE$\downarrow$ & $\rho\uparrow$ & Acc$\uparrow$ & $k$NN$\uparrow$ & AMAE$\downarrow$ & $\rho\uparrow$ & Acc$\uparrow$ & $k$NN$\uparrow$ \\
\midrule
\multicolumn{2}{l|}{Original protocol$^{\ast}$} & 1.13 & 0.31 & 0.68 & 0.75 & 0.43 & 0.53 & 0.70 & 0.67 & 0.65 & 0.68 & 0.56 & 0.64 & 1.33 & 0.64 & 0.36 & 0.34 \\
\midrule
\multicolumn{2}{l|}{\textsc{TwoStage} (CE)$^{\dagger}$} & 1.24 & 0.31 & 0.75 & 0.75 & 0.45 & 0.52 & 0.69 & 0.67 & 0.72 & 0.64 & 0.56 & 0.65 & 1.64 & 0.62 & 0.39 & 0.34 \\
\multicolumn{2}{l|}{\textsc{EarlyStop} (CE)$^{\ddagger}$} & 1.08 & 0.34 & 0.75 & 0.75 & 0.41 & 0.58 & 0.70 & 0.68 & 0.63 & 0.70 & 0.58 & 0.68 & 1.30 & 0.68 & 0.41 & 0.36 \\
\midrule
\multicolumn{2}{l|}{\textsc{TwoStage} (\SLACEprox{})} & 1.18$^{\dagger}$ & 0.31 & 0.74$^{\ast\dagger\ddagger}$ & 0.75$^{\ast\dagger\ddagger}$ & 0.43$^{\dagger}$ & 0.52 & 0.69$^{\ast\dagger\ddagger}$ & 0.67$^{\ast\dagger\ddagger}$ & 0.69$^{\dagger}$ & 0.65 & 0.56$^{\ast\dagger\ddagger}$ & 0.65$^{\ast\dagger}$ & 1.47$^{\dagger}$ & 0.62 & 0.37$^{\ast}$ & 0.34$^{\ast\dagger\ddagger}$ \\
\multicolumn{2}{l|}{\textsc{EarlyStop} (\SLACEprox{})} & 1.00$^{\ast\dagger\ddagger}$ & 0.34 & 0.73$^{\ast}$ & 0.75$^{\ast\dagger\ddagger}$ & 0.40$^{\ast\dagger\ddagger}$ & 0.58$^{\ast\dagger}$ & 0.70$^{\ast\dagger\ddagger}$ & 0.69$^{\ast\dagger\ddagger}$ & 0.61$^{\ast\dagger\ddagger}$ & 0.70$^{\dagger}$ & 0.58$^{\ast\dagger\ddagger}$ & 0.68$^{\ast\dagger\ddagger}$ & 1.24$^{\ast\dagger\ddagger}$ & 0.68 & 0.38$^{\ast}$ & 0.36$^{\ast\dagger\ddagger}$ \\
\midrule
\multirow{3}{*}{Single-SyncOrd} & {\small W} & \cellcolor[HTML]{A8DDB5}\textbf{0.94}$^{\ast\dagger\ddagger}$ & \cellcolor[HTML]{A8DDB5}\textbf{0.39}$^{\ast\dagger\ddagger}$ & \cellcolor[HTML]{A8DDB5}0.75$^{\ast\dagger\ddagger}$ & \cellcolor[HTML]{A8DDB5}0.76$^{\ast\dagger\ddagger}$ & \cellcolor[HTML]{A8DDB5}0.38$^{\ast\dagger\ddagger}$ & \cellcolor[HTML]{A8DDB5}\textbf{0.62}$^{\ast\dagger\ddagger}$ & \cellcolor[HTML]{A8DDB5}0.71$^{\ast\dagger\ddagger}$ & \cellcolor[HTML]{A8DDB5}0.70$^{\ast\dagger\ddagger}$ & \cellcolor[HTML]{A8DDB5}\textbf{0.59}$^{\ast\dagger\ddagger}$ & \cellcolor[HTML]{A8DDB5}\textbf{0.77}$^{\ast\dagger\ddagger}$ & \cellcolor[HTML]{A8DDB5}0.59$^{\ast\dagger\ddagger}$ & \cellcolor[HTML]{A8DDB5}0.72$^{\ast\dagger\ddagger}$ & \cellcolor[HTML]{A8DDB5}1.22$^{\ast\dagger\ddagger}$ & \cellcolor[HTML]{A8DDB5}0.72$^{\ast\dagger\ddagger}$ & \cellcolor[HTML]{A8DDB5}0.39$^{\ast}$ & \cellcolor[HTML]{A8DDB5}0.37$^{\ast\dagger\ddagger}$ \\
 & {\small V} & \cellcolor[HTML]{A8DDB5}0.95$^{\ast\dagger\ddagger}$ & \cellcolor[HTML]{A8DDB5}\textbf{0.39}$^{\ast\dagger\ddagger}$ & \cellcolor[HTML]{A8DDB5}0.75$^{\ast\dagger\ddagger}$ & \cellcolor[HTML]{A8DDB5}0.76$^{\ast\dagger\ddagger}$ & \cellcolor[HTML]{A8DDB5}\textbf{0.37}$^{\ast\dagger\ddagger}$ & \cellcolor[HTML]{A8DDB5}\textbf{0.62}$^{\ast\dagger\ddagger}$ & \cellcolor[HTML]{A8DDB5}0.71$^{\ast\dagger\ddagger}$ & \cellcolor[HTML]{A8DDB5}0.70$^{\ast\dagger\ddagger}$ & \cellcolor[HTML]{A8DDB5}0.60$^{\ast\dagger\ddagger}$ & \cellcolor[HTML]{A8DDB5}\textbf{0.77}$^{\ast\dagger\ddagger}$ & \cellcolor[HTML]{A8DDB5}0.59$^{\ast\dagger\ddagger}$ & \cellcolor[HTML]{A8DDB5}0.72$^{\ast\dagger\ddagger}$ & \cellcolor[HTML]{CFEBCB}1.29$^{\ast\dagger\ddagger}$ & \cellcolor[HTML]{A8DDB5}\textbf{0.73}$^{\ast\dagger\ddagger}$ & \cellcolor[HTML]{A8DDB5}0.39$^{\ast}$ & \cellcolor[HTML]{A8DDB5}0.36$^{\ast\dagger\ddagger}$ \\
 & {\small F} & \cellcolor[HTML]{A8DDB5}0.96$^{\ast\dagger\ddagger}$ & \cellcolor[HTML]{A8DDB5}\textbf{0.39}$^{\ast\dagger\ddagger}$ & \cellcolor[HTML]{A8DDB5}0.75$^{\ast\dagger\ddagger}$ & \cellcolor[HTML]{A8DDB5}0.76$^{\ast\dagger\ddagger}$ & \cellcolor[HTML]{A8DDB5}\textbf{0.37}$^{\ast\dagger\ddagger}$ & \cellcolor[HTML]{A8DDB5}\textbf{0.62}$^{\ast\dagger\ddagger}$ & \cellcolor[HTML]{A8DDB5}0.71$^{\ast\dagger\ddagger}$ & \cellcolor[HTML]{A8DDB5}0.70$^{\ast\dagger\ddagger}$ & \cellcolor[HTML]{A8DDB5}0.60$^{\ast\dagger\ddagger}$ & \cellcolor[HTML]{A8DDB5}\textbf{0.77}$^{\ast\dagger\ddagger}$ & \cellcolor[HTML]{A8DDB5}0.59$^{\ast\dagger\ddagger}$ & \cellcolor[HTML]{A8DDB5}0.72$^{\ast\dagger\ddagger}$ & 1.32$^{\dagger}$ & \cellcolor[HTML]{A8DDB5}\textbf{0.73}$^{\ast\dagger\ddagger}$ & \cellcolor[HTML]{A8DDB5}0.39$^{\ast}$ & \cellcolor[HTML]{A8DDB5}0.36$^{\ast\dagger\ddagger}$ \\
\midrule
\multirow{3}{*}{Multi-SyncOrd} & {\small W} & \cellcolor[HTML]{A8DDB5}\textbf{0.94}$^{\ast\dagger\ddagger}$ & \cellcolor[HTML]{A8DDB5}\textbf{0.39}$^{\ast\dagger\ddagger}$ & \cellcolor[HTML]{A8DDB5}0.75$^{\ast\dagger\ddagger}$ & \cellcolor[HTML]{A8DDB5}0.76$^{\ast\dagger\ddagger}$ & \cellcolor[HTML]{A8DDB5}\textbf{0.37}$^{\ast\dagger\ddagger}$ & \cellcolor[HTML]{A8DDB5}\textbf{0.62}$^{\ast\dagger\ddagger}$ & \cellcolor[HTML]{A8DDB5}0.71$^{\ast\dagger\ddagger}$ & \cellcolor[HTML]{A8DDB5}0.70$^{\ast\dagger\ddagger}$ & \cellcolor[HTML]{A8DDB5}\textbf{0.59}$^{\ast\dagger\ddagger}$ & \cellcolor[HTML]{A8DDB5}\textbf{0.77}$^{\ast\dagger\ddagger}$ & \cellcolor[HTML]{A8DDB5}0.59$^{\ast\dagger\ddagger}$ & \cellcolor[HTML]{A8DDB5}0.72$^{\ast\dagger\ddagger}$ & \cellcolor[HTML]{A8DDB5}\textbf{1.21}$^{\ast\dagger\ddagger}$ & \cellcolor[HTML]{A8DDB5}\textbf{0.73}$^{\ast\dagger\ddagger}$ & \cellcolor[HTML]{A8DDB5}0.39$^{\ast}$ & \cellcolor[HTML]{A8DDB5}0.37$^{\ast\dagger\ddagger}$ \\
 & {\small V} & \cellcolor[HTML]{A8DDB5}\textbf{0.94}$^{\ast\dagger\ddagger}$ & \cellcolor[HTML]{A8DDB5}\textbf{0.39}$^{\ast\dagger\ddagger}$ & \cellcolor[HTML]{A8DDB5}0.75$^{\ast\dagger\ddagger}$ & \cellcolor[HTML]{A8DDB5}0.76$^{\ast\dagger\ddagger}$ & \cellcolor[HTML]{A8DDB5}0.38$^{\ast\dagger\ddagger}$ & \cellcolor[HTML]{A8DDB5}\textbf{0.62}$^{\ast\dagger\ddagger}$ & \cellcolor[HTML]{A8DDB5}0.71$^{\ast\dagger\ddagger}$ & \cellcolor[HTML]{A8DDB5}0.70$^{\ast\dagger\ddagger}$ & \cellcolor[HTML]{A8DDB5}\textbf{0.59}$^{\ast\dagger\ddagger}$ & \cellcolor[HTML]{A8DDB5}\textbf{0.77}$^{\ast\dagger\ddagger}$ & \cellcolor[HTML]{A8DDB5}0.59$^{\ast\dagger\ddagger}$ & \cellcolor[HTML]{A8DDB5}0.72$^{\ast\dagger\ddagger}$ & \cellcolor[HTML]{A8DDB5}1.23$^{\ast\dagger\ddagger}$ & \cellcolor[HTML]{A8DDB5}\textbf{0.73}$^{\ast\dagger\ddagger}$ & \cellcolor[HTML]{A8DDB5}0.39$^{\ast}$ & \cellcolor[HTML]{A8DDB5}0.36$^{\ast\dagger\ddagger}$ \\
 & {\small F} & \cellcolor[HTML]{A8DDB5}\textbf{0.94}$^{\ast\dagger\ddagger}$ & \cellcolor[HTML]{A8DDB5}\textbf{0.39}$^{\ast\dagger\ddagger}$ & \cellcolor[HTML]{A8DDB5}0.75$^{\ast\dagger\ddagger}$ & \cellcolor[HTML]{A8DDB5}0.76$^{\ast\dagger\ddagger}$ & \cellcolor[HTML]{A8DDB5}0.38$^{\ast\dagger\ddagger}$ & \cellcolor[HTML]{A8DDB5}\textbf{0.62}$^{\ast\dagger\ddagger}$ & \cellcolor[HTML]{A8DDB5}0.71$^{\ast\dagger\ddagger}$ & \cellcolor[HTML]{A8DDB5}0.70$^{\ast\dagger\ddagger}$ & \cellcolor[HTML]{A8DDB5}\textbf{0.59}$^{\ast\dagger\ddagger}$ & \cellcolor[HTML]{A8DDB5}\textbf{0.77}$^{\ast\dagger\ddagger}$ & \cellcolor[HTML]{A8DDB5}0.59$^{\ast\dagger\ddagger}$ & \cellcolor[HTML]{A8DDB5}0.72$^{\ast\dagger\ddagger}$ & \cellcolor[HTML]{A8DDB5}1.22$^{\ast\dagger\ddagger}$ & \cellcolor[HTML]{A8DDB5}\textbf{0.73}$^{\ast\dagger\ddagger}$ & \cellcolor[HTML]{A8DDB5}0.39$^{\ast}$ & \cellcolor[HTML]{A8DDB5}0.36$^{\ast\dagger\ddagger}$ \\
\midrule[\heavyrulewidth]
\multicolumn{2}{l|}{} & \multicolumn{4}{c|}{KonIQ} & \multicolumn{4}{c|}{ICDAR} & \multicolumn{4}{c|}{Knee OA (tuning)} & \multicolumn{4}{c}{APTOS (tuning)} \\
\multicolumn{2}{l|}{Imbalanced} & \multicolumn{4}{c|}{\xmark} & \multicolumn{4}{c|}{\xmark} & \multicolumn{4}{c|}{\cmark} & \multicolumn{4}{c}{\cmark} \\
\cmidrule(l{2pt}r{2pt}){3-6}\cmidrule(l{2pt}r{2pt}){7-10}\cmidrule(l{2pt}r{2pt}){11-14}\cmidrule(l{2pt}r{2pt}){15-18}
 & Pipeline & AMAE$\downarrow$ & $\rho\uparrow$ & Acc$\uparrow$ & $k$NN$\uparrow$ & AMAE$\downarrow$ & $\rho\uparrow$ & Acc$\uparrow$ & $k$NN$\uparrow$ & AMAE$\downarrow$ & $\rho\uparrow$ & Acc$\uparrow$ & $k$NN$\uparrow$ & AMAE$\downarrow$ & $\rho\uparrow$ & Acc$\uparrow$ & $k$NN$\uparrow$ \\
\midrule
\multicolumn{2}{l|}{Original protocol$^{\ast}$} & 0.70 & 0.36 & 0.46 & 0.42 & 0.50 & 0.50 & 0.57 & 0.67 & 0.76 & 0.29 & 0.45 & 0.46 & \textbf{0.54} & 0.75 & 0.78 & 0.78 \\
\midrule
\multicolumn{2}{l|}{\textsc{TwoStage} (CE)$^{\dagger}$} & 0.71 & 0.37 & 0.46 & 0.42 & 0.50 & 0.49 & 0.56 & 0.67 & 0.83 & 0.29 & 0.48 & 0.46 & 0.62 & 0.75 & 0.80 & 0.78 \\
\multicolumn{2}{l|}{\textsc{EarlyStop} (CE)$^{\ddagger}$} & 0.68 & 0.46 & 0.46 & 0.43 & 0.48 & 0.56 & 0.59 & 0.69 & 0.76 & 0.32 & 0.47 & 0.47 & 0.58 & 0.75 & 0.80 & 0.78 \\
\midrule
\multicolumn{2}{l|}{\textsc{TwoStage} (\SLACEprox{})} & 0.70 & 0.37 & 0.45$^{\dagger}$ & 0.42$^{\ast\dagger\ddagger}$ & 0.50$^{\dagger}$ & 0.49 & 0.57$^{\dagger}$ & 0.67$^{\ast\dagger}$ & 0.79$^{\dagger}$ & 0.29 & 0.47$^{\ast\dagger\ddagger}$ & 0.46$^{\ast\dagger\ddagger}$ & 0.60$^{\dagger}$ & 0.75 & 0.80$^{\ast\dagger\ddagger}$ & 0.78$^{\ast\dagger\ddagger}$ \\
\multicolumn{2}{l|}{\textsc{EarlyStop} (\SLACEprox{})} & 0.68$^{\dagger}$ & 0.46$^{\ast\dagger}$ & 0.46$^{\ast\dagger\ddagger}$ & 0.43$^{\ast\dagger\ddagger}$ & 0.48$^{\ast\ddagger}$ & 0.56$^{\ast\dagger}$ & 0.59$^{\ast\dagger\ddagger}$ & 0.69$^{\ast\dagger\ddagger}$ & \textbf{0.73}$^{\ast\dagger\ddagger}$ & 0.32$^{\ast\dagger}$ & 0.46$^{\ast\dagger\ddagger}$ & 0.47$^{\ast\dagger\ddagger}$ & 0.56$^{\dagger\ddagger}$ & 0.75 & 0.80$^{\ast\dagger\ddagger}$ & 0.78$^{\ast\dagger\ddagger}$ \\
\midrule
\multirow{3}{*}{Single-SyncOrd} & {\small W} & \cellcolor[HTML]{A8DDB5}0.67$^{\ast\dagger\ddagger}$ & \cellcolor[HTML]{A8DDB5}\textbf{0.48}$^{\ast\dagger\ddagger}$ & \cellcolor[HTML]{A8DDB5}0.47$^{\ast\dagger\ddagger}$ & \cellcolor[HTML]{A8DDB5}0.43$^{\ast\dagger\ddagger}$ & \cellcolor[HTML]{A8DDB5}\textbf{0.47}$^{\ast}$ & \cellcolor[HTML]{A8DDB5}\textbf{0.61}$^{\ast\dagger\ddagger}$ & \cellcolor[HTML]{A8DDB5}0.60$^{\ast\dagger\ddagger}$ & \cellcolor[HTML]{A8DDB5}0.73$^{\ast\dagger\ddagger}$ & \cellcolor[HTML]{A8DDB5}\textbf{0.73}$^{\ast\dagger\ddagger}$ & \cellcolor[HTML]{A8DDB5}0.35$^{\ast\dagger\ddagger}$ & \cellcolor[HTML]{A8DDB5}0.49$^{\ast\dagger\ddagger}$ & \cellcolor[HTML]{A8DDB5}0.47$^{\ast\dagger\ddagger}$ & 0.57$^{\dagger\ddagger}$ & \cellcolor[HTML]{A8DDB5}\textbf{0.78}$^{\ast\dagger\ddagger}$ & \cellcolor[HTML]{A8DDB5}0.80$^{\ast\dagger\ddagger}$ & \cellcolor[HTML]{A8DDB5}0.78$^{\ast\dagger\ddagger}$ \\
 & {\small V} & \cellcolor[HTML]{A8DDB5}0.67$^{\ast\dagger\ddagger}$ & \cellcolor[HTML]{A8DDB5}\textbf{0.48}$^{\ast\dagger\ddagger}$ & \cellcolor[HTML]{A8DDB5}0.47$^{\ast\dagger\ddagger}$ & \cellcolor[HTML]{A8DDB5}0.43$^{\ast\dagger\ddagger}$ & \cellcolor[HTML]{A8DDB5}0.48$^{\ast}$ & \cellcolor[HTML]{A8DDB5}\textbf{0.61}$^{\ast\dagger\ddagger}$ & \cellcolor[HTML]{A8DDB5}0.60$^{\ast\dagger\ddagger}$ & \cellcolor[HTML]{A8DDB5}0.73$^{\ast\dagger\ddagger}$ & \cellcolor[HTML]{A8DDB5}\textbf{0.73}$^{\ast\dagger\ddagger}$ & \cellcolor[HTML]{A8DDB5}\textbf{0.36}$^{\ast\dagger\ddagger}$ & \cellcolor[HTML]{A8DDB5}0.49$^{\ast\dagger\ddagger}$ & \cellcolor[HTML]{A8DDB5}0.47$^{\ast\dagger\ddagger}$ & 0.57$^{\dagger}$ & \cellcolor[HTML]{A8DDB5}\textbf{0.78}$^{\ast\dagger\ddagger}$ & \cellcolor[HTML]{A8DDB5}0.80$^{\ast\dagger\ddagger}$ & \cellcolor[HTML]{A8DDB5}0.78$^{\ast\dagger\ddagger}$ \\
 & {\small F} & \cellcolor[HTML]{A8DDB5}0.67$^{\ast\dagger\ddagger}$ & \cellcolor[HTML]{A8DDB5}\textbf{0.48}$^{\ast\dagger\ddagger}$ & \cellcolor[HTML]{A8DDB5}0.47$^{\ast\dagger\ddagger}$ & \cellcolor[HTML]{A8DDB5}0.43$^{\ast\dagger\ddagger}$ & \cellcolor[HTML]{A8DDB5}\textbf{0.47}$^{\ast\dagger}$ & \cellcolor[HTML]{A8DDB5}\textbf{0.61}$^{\ast\dagger\ddagger}$ & \cellcolor[HTML]{A8DDB5}0.60$^{\ast\dagger\ddagger}$ & \cellcolor[HTML]{A8DDB5}0.73$^{\ast\dagger\ddagger}$ & \cellcolor[HTML]{CFEBCB}0.74$^{\ast\dagger\ddagger}$ & \cellcolor[HTML]{A8DDB5}\textbf{0.36}$^{\ast\dagger\ddagger}$ & \cellcolor[HTML]{A8DDB5}0.50$^{\ast\dagger\ddagger}$ & \cellcolor[HTML]{A8DDB5}0.47$^{\ast\dagger\ddagger}$ & 0.61 & \cellcolor[HTML]{A8DDB5}\textbf{0.78}$^{\ast\dagger\ddagger}$ & \cellcolor[HTML]{A8DDB5}0.80$^{\ast\dagger\ddagger}$ & \cellcolor[HTML]{A8DDB5}0.78$^{\ast\dagger\ddagger}$ \\
\midrule
\multirow{3}{*}{Multi-SyncOrd} & {\small W} & \cellcolor[HTML]{A8DDB5}\textbf{0.66}$^{\ast\dagger\ddagger}$ & \cellcolor[HTML]{A8DDB5}\textbf{0.48}$^{\ast\dagger\ddagger}$ & \cellcolor[HTML]{A8DDB5}0.47$^{\ast\dagger\ddagger}$ & \cellcolor[HTML]{A8DDB5}0.43$^{\ast\dagger\ddagger}$ & \cellcolor[HTML]{A8DDB5}\textbf{0.47}$^{\ast\dagger}$ & \cellcolor[HTML]{A8DDB5}\textbf{0.61}$^{\ast\dagger\ddagger}$ & \cellcolor[HTML]{A8DDB5}0.60$^{\ast\dagger\ddagger}$ & \cellcolor[HTML]{A8DDB5}0.73$^{\ast\dagger\ddagger}$ & \cellcolor[HTML]{A8DDB5}\textbf{0.73}$^{\ast\dagger\ddagger}$ & \cellcolor[HTML]{A8DDB5}0.35$^{\ast\dagger\ddagger}$ & \cellcolor[HTML]{A8DDB5}0.49$^{\ast\dagger\ddagger}$ & \cellcolor[HTML]{A8DDB5}0.47$^{\ast\dagger\ddagger}$ & 0.57$^{\dagger}$ & \cellcolor[HTML]{A8DDB5}\textbf{0.78}$^{\ast\dagger\ddagger}$ & \cellcolor[HTML]{A8DDB5}0.80$^{\ast\dagger\ddagger}$ & \cellcolor[HTML]{A8DDB5}0.78$^{\ast\dagger\ddagger}$ \\
 & {\small V} & \cellcolor[HTML]{A8DDB5}\textbf{0.66}$^{\ast\dagger\ddagger}$ & \cellcolor[HTML]{A8DDB5}\textbf{0.48}$^{\ast\dagger\ddagger}$ & \cellcolor[HTML]{A8DDB5}0.47$^{\ast\dagger\ddagger}$ & \cellcolor[HTML]{A8DDB5}0.43$^{\ast\dagger\ddagger}$ & \cellcolor[HTML]{A8DDB5}\textbf{0.47}$^{\ast\dagger}$ & \cellcolor[HTML]{A8DDB5}\textbf{0.61}$^{\ast\dagger\ddagger}$ & \cellcolor[HTML]{A8DDB5}0.60$^{\ast\dagger\ddagger}$ & \cellcolor[HTML]{A8DDB5}0.73$^{\ast\dagger\ddagger}$ & \cellcolor[HTML]{A8DDB5}\textbf{0.73}$^{\ast\dagger\ddagger}$ & \cellcolor[HTML]{A8DDB5}\textbf{0.36}$^{\ast\dagger\ddagger}$ & \cellcolor[HTML]{A8DDB5}0.50$^{\ast\dagger\ddagger}$ & \cellcolor[HTML]{A8DDB5}0.47$^{\ast\dagger\ddagger}$ & 0.57$^{\dagger}$ & \cellcolor[HTML]{A8DDB5}\textbf{0.78}$^{\ast\dagger\ddagger}$ & \cellcolor[HTML]{A8DDB5}0.80$^{\ast\dagger\ddagger}$ & \cellcolor[HTML]{A8DDB5}0.78$^{\ast\dagger\ddagger}$ \\
 & {\small F} & \cellcolor[HTML]{A8DDB5}\textbf{0.66}$^{\ast\dagger\ddagger}$ & \cellcolor[HTML]{A8DDB5}\textbf{0.48}$^{\ast\dagger\ddagger}$ & \cellcolor[HTML]{A8DDB5}0.47$^{\ast\dagger\ddagger}$ & \cellcolor[HTML]{A8DDB5}0.43$^{\ast\dagger\ddagger}$ & \cellcolor[HTML]{A8DDB5}\textbf{0.47}$^{\ast\dagger\ddagger}$ & \cellcolor[HTML]{A8DDB5}\textbf{0.61}$^{\ast\dagger\ddagger}$ & \cellcolor[HTML]{A8DDB5}0.60$^{\ast\dagger\ddagger}$ & \cellcolor[HTML]{A8DDB5}0.73$^{\ast\dagger\ddagger}$ & \cellcolor[HTML]{A8DDB5}\textbf{0.73}$^{\ast\dagger\ddagger}$ & \cellcolor[HTML]{A8DDB5}\textbf{0.36}$^{\ast\dagger\ddagger}$ & \cellcolor[HTML]{A8DDB5}0.49$^{\ast\dagger\ddagger}$ & \cellcolor[HTML]{A8DDB5}0.47$^{\ast\dagger\ddagger}$ & 0.57$^{\dagger\ddagger}$ & \cellcolor[HTML]{A8DDB5}\textbf{0.78}$^{\ast\dagger\ddagger}$ & \cellcolor[HTML]{A8DDB5}0.80$^{\ast\dagger\ddagger}$ & \cellcolor[HTML]{A8DDB5}0.78$^{\ast\dagger\ddagger}$ \\
\bottomrule
\end{tabular}
\end{adjustbox}
\end{table*}

%% file: tables/supp_bybackbone.tex
\begin{table*}[t]
\centering
\scriptsize
\setlength{\tabcolsep}{2.2pt}
\caption{Ordinality per backbone on the six held-out datasets (means over losses, datasets, and seeds). Bold: best AMAE and $\rho_{\text{emb}}$ per backbone. Green: \method{} at least as good as all five pipelines above (light: as the first three). $^{\ast}$, $^{\dagger}$, $^{\ddagger}$: significantly better than the first three rows, in order, over the $30$ (loss, dataset) settings of a backbone, Holm-corrected per column, \method{} and \SLACEprox{} rows apart. Gain: \multi{W}'s AMAE and \multi{V}'s $\rho_{\text{emb}}$ against each row, in \% (positive is better), with a $95\%$ bootstrap interval over the $30$ (backbone, dataset) cells and the (loss, backbone) pairs with a gain.}
\label{tab:supp_bybackbone}
\begin{adjustbox}{max width=\textwidth}
\begin{tabular}{@{}l@{\hspace{3pt}}c|cc|cc|cc|cc|cc|ccc|ccc@{}}
\toprule
\multicolumn{2}{l|}{} & \multicolumn{2}{c|}{DINOv2} & \multicolumn{2}{c|}{ResNet-50} & \multicolumn{2}{c|}{Qwen3.5} & \multicolumn{2}{c|}{Gemma-4} & \multicolumn{2}{c|}{Llama-3.2} & \multicolumn{3}{c|}{AMAE gain of \multi{W} (\%)} & \multicolumn{3}{c}{$\rho_{\text{emb}}$ gain of \multi{V} (\%)} \\
\cmidrule(l{2pt}r{2pt}){3-4}\cmidrule(l{2pt}r{2pt}){5-6}\cmidrule(l{2pt}r{2pt}){7-8}\cmidrule(l{2pt}r{2pt}){9-10}\cmidrule(l{2pt}r{2pt}){11-12}\cmidrule(l{2pt}r{2pt}){13-15}\cmidrule(l{2pt}r{2pt}){16-18}
\multicolumn{2}{l|}{Pipeline} & AMAE$\downarrow$ & $\rho\uparrow$ & AMAE$\downarrow$ & $\rho\uparrow$ & AMAE$\downarrow$ & $\rho\uparrow$ & AMAE$\downarrow$ & $\rho\uparrow$ & AMAE$\downarrow$ & $\rho\uparrow$ & gain & 95\% interval & pairs & gain & 95\% interval & pairs \\
\midrule
\multicolumn{2}{l|}{Original protocol$^{\ast}$} & 0.77 & 0.50 & 1.04 & 0.40 & 0.68 & 0.54 & 0.70 & 0.55 & 0.75 & 0.53 & 10.1 & [8.2, 12.2] & 25/25 & 19.4 & [17.0, 22.1] & 25/25 \\
\midrule
\multicolumn{2}{l|}{\textsc{TwoStage} (CE)$^{\dagger}$} & 0.89 & 0.49 & 1.13 & 0.39 & 0.77 & 0.53 & 0.79 & 0.53 & 0.81 & 0.51 & 19.2 & [15.5, 22.6] & 25/25 & 22.6 & [20.9, 24.8] & 25/25 \\
\multicolumn{2}{l|}{\textsc{EarlyStop} (CE)$^{\ddagger}$} & 0.75 & 0.56 & 1.02 & 0.44 & 0.64 & 0.60 & 0.68 & 0.61 & 0.73 & 0.57 & 7.4 & [5.6, 9.4] & 25/25 & 8.6 & [7.5, 9.9] & 25/25 \\
\midrule
\multicolumn{2}{l|}{\textsc{TwoStage} (\SLACEprox{})} & 0.83$^{\dagger}$ & 0.49 & 1.08$^{\dagger}$ & 0.39 & 0.71$^{\dagger}$ & 0.53 & 0.74$^{\dagger}$ & 0.53 & 0.78$^{\dagger}$ & 0.51 & 14.5 & [11.7, 16.9] & 25/25 & 22.6 & [20.9, 24.8] & 25/25 \\
\multicolumn{2}{l|}{\textsc{EarlyStop} (\SLACEprox{})} & 0.71$^{\ast\dagger\ddagger}$ & 0.56$^{\ast\dagger}$ & 1.00$^{\ast\dagger\ddagger}$ & 0.43$^{\ast\dagger}$ & 0.61$^{\ast\dagger\ddagger}$ & 0.60$^{\dagger}$ & 0.65$^{\ast\dagger\ddagger}$ & 0.61$^{\ast\dagger}$ & 0.69$^{\ast\dagger\ddagger}$ & 0.57$^{\dagger}$ & 3.5 & [2.4, 4.8] & 25/25 & 8.6 & [7.4, 9.9] & 25/25 \\
\midrule
\multirow{3}{*}{Single-SyncOrd} & {\small W} & \cellcolor[HTML]{A8DDB5}\textbf{0.70}$^{\ast\dagger\ddagger}$ & \cellcolor[HTML]{A8DDB5}\textbf{0.60}$^{\ast\dagger\ddagger}$ & \cellcolor[HTML]{A8DDB5}\textbf{0.97}$^{\ast\dagger\ddagger}$ & \cellcolor[HTML]{A8DDB5}\textbf{0.49}$^{\ast\dagger\ddagger}$ & \cellcolor[HTML]{A8DDB5}\textbf{0.60}$^{\ast\dagger\ddagger}$ & \cellcolor[HTML]{A8DDB5}0.64$^{\ast\dagger\ddagger}$ & \cellcolor[HTML]{A8DDB5}\textbf{0.61}$^{\ast\dagger\ddagger}$ & \cellcolor[HTML]{A8DDB5}\textbf{0.65}$^{\ast\dagger\ddagger}$ & \cellcolor[HTML]{A8DDB5}\textbf{0.66}$^{\ast\dagger\ddagger}$ & \cellcolor[HTML]{A8DDB5}0.62$^{\ast\dagger\ddagger}$ & & & & & & \\
 & {\small V} & \cellcolor[HTML]{CFEBCB}0.72$^{\ast\dagger\ddagger}$ & \cellcolor[HTML]{A8DDB5}\textbf{0.60}$^{\ast\dagger\ddagger}$ & \cellcolor[HTML]{A8DDB5}0.98$^{\ast\dagger\ddagger}$ & \cellcolor[HTML]{A8DDB5}\textbf{0.49}$^{\ast\dagger\ddagger}$ & \cellcolor[HTML]{CFEBCB}0.62$^{\ast\dagger\ddagger}$ & \cellcolor[HTML]{A8DDB5}0.64$^{\ast\dagger\ddagger}$ & \cellcolor[HTML]{A8DDB5}0.63$^{\ast\dagger\ddagger}$ & \cellcolor[HTML]{A8DDB5}\textbf{0.65}$^{\ast\dagger\ddagger}$ & \cellcolor[HTML]{A8DDB5}0.67$^{\ast\dagger\ddagger}$ & \cellcolor[HTML]{A8DDB5}\textbf{0.63}$^{\ast\dagger\ddagger}$ & & & & & & \\
 & {\small F} & \cellcolor[HTML]{CFEBCB}0.73$^{\ast\dagger\ddagger}$ & \cellcolor[HTML]{A8DDB5}\textbf{0.60}$^{\ast\dagger\ddagger}$ & \cellcolor[HTML]{A8DDB5}\textbf{0.97}$^{\ast\dagger\ddagger}$ & \cellcolor[HTML]{A8DDB5}\textbf{0.49}$^{\ast\dagger\ddagger}$ & \cellcolor[HTML]{CFEBCB}0.63$^{\ast\dagger\ddagger}$ & \cellcolor[HTML]{A8DDB5}0.64$^{\ast\dagger\ddagger}$ & \cellcolor[HTML]{A8DDB5}0.65$^{\ast\dagger\ddagger}$ & \cellcolor[HTML]{A8DDB5}\textbf{0.65}$^{\ast\dagger\ddagger}$ & \cellcolor[HTML]{A8DDB5}0.68$^{\ast\dagger\ddagger}$ & \cellcolor[HTML]{A8DDB5}\textbf{0.63}$^{\ast\dagger\ddagger}$ & & & & & & \\
\midrule
\multirow{3}{*}{Multi-SyncOrd} & {\small W} & \cellcolor[HTML]{A8DDB5}\textbf{0.70}$^{\ast\dagger\ddagger}$ & \cellcolor[HTML]{A8DDB5}\textbf{0.60}$^{\ast\dagger\ddagger}$ & \cellcolor[HTML]{A8DDB5}\textbf{0.97}$^{\ast\dagger\ddagger}$ & \cellcolor[HTML]{A8DDB5}\textbf{0.49}$^{\ast\dagger\ddagger}$ & \cellcolor[HTML]{A8DDB5}\textbf{0.60}$^{\ast\dagger\ddagger}$ & \cellcolor[HTML]{A8DDB5}\textbf{0.65}$^{\ast\dagger\ddagger}$ & \cellcolor[HTML]{A8DDB5}\textbf{0.61}$^{\ast\dagger\ddagger}$ & \cellcolor[HTML]{A8DDB5}\textbf{0.65}$^{\ast\dagger\ddagger}$ & \cellcolor[HTML]{A8DDB5}\textbf{0.66}$^{\ast\dagger\ddagger}$ & \cellcolor[HTML]{A8DDB5}0.62$^{\ast\dagger\ddagger}$ & & & & & & \\
 & {\small V} & \cellcolor[HTML]{A8DDB5}\textbf{0.70}$^{\ast\dagger\ddagger}$ & \cellcolor[HTML]{A8DDB5}\textbf{0.60}$^{\ast\dagger\ddagger}$ & \cellcolor[HTML]{A8DDB5}\textbf{0.97}$^{\ast\dagger\ddagger}$ & \cellcolor[HTML]{A8DDB5}\textbf{0.49}$^{\ast\dagger\ddagger}$ & \cellcolor[HTML]{A8DDB5}\textbf{0.60}$^{\ast\dagger\ddagger}$ & \cellcolor[HTML]{A8DDB5}\textbf{0.65}$^{\ast\dagger\ddagger}$ & \cellcolor[HTML]{A8DDB5}0.62$^{\ast\dagger\ddagger}$ & \cellcolor[HTML]{A8DDB5}\textbf{0.65}$^{\ast\dagger\ddagger}$ & \cellcolor[HTML]{A8DDB5}0.67$^{\ast\dagger\ddagger}$ & \cellcolor[HTML]{A8DDB5}\textbf{0.63}$^{\ast\dagger\ddagger}$ & & & & & & \\
 & {\small F} & \cellcolor[HTML]{A8DDB5}\textbf{0.70}$^{\ast\dagger\ddagger}$ & \cellcolor[HTML]{A8DDB5}\textbf{0.60}$^{\ast\dagger\ddagger}$ & \cellcolor[HTML]{A8DDB5}\textbf{0.97}$^{\ast\dagger\ddagger}$ & \cellcolor[HTML]{A8DDB5}\textbf{0.49}$^{\ast\dagger\ddagger}$ & \cellcolor[HTML]{A8DDB5}\textbf{0.60}$^{\ast\dagger\ddagger}$ & \cellcolor[HTML]{A8DDB5}\textbf{0.65}$^{\ast\dagger\ddagger}$ & \cellcolor[HTML]{A8DDB5}0.62$^{\ast\dagger\ddagger}$ & \cellcolor[HTML]{A8DDB5}\textbf{0.65}$^{\ast\dagger\ddagger}$ & \cellcolor[HTML]{A8DDB5}0.67$^{\ast\dagger\ddagger}$ & \cellcolor[HTML]{A8DDB5}\textbf{0.63}$^{\ast\dagger\ddagger}$ & & & & & & \\
\bottomrule
\end{tabular}
\end{adjustbox}
\end{table*}

%% file: tables/supp_dominance.tex
\begin{table}[t]
\centering
\scriptsize
\setlength{\tabcolsep}{2.5pt}
\caption{Dominance over the original protocol of each loss (\cref{def:dominance}): share (\%) of the $30$ (backbone, dataset) settings (seed means) in which the variant dominates the original protocol (green) or is dominated by it (red), dominance meaning no worse in AMAE and $\rho_{\text{emb}}$ and better in one, with Acc and $k$NN within $2$\,pp; the rest are trade-offs. OCL: original protocol = $k$-NN readout of its encoder.}
\label{tab:supp_dominance}
\begin{adjustbox}{width=\columnwidth}
\begin{tabular}{@{}l@{\hspace{3pt}}c|ccccc|c@{}}
\toprule
\multicolumn{2}{l|}{} & SCOL & OCL & MMNP & ConOrd & RnC & All \\
\midrule
\multicolumn{8}{@{}l}{\textit{Dominates the original protocol}} \\
\multirow{3}{*}{Single-SyncOrd} & {\small W} & \cellcolor[HTML]{C2E7CB}70\% & \cellcolor[HTML]{B4E2BF}87\% & \cellcolor[HTML]{C5E8CE}67\% & \cellcolor[HTML]{A8DDB5}100\% & \cellcolor[HTML]{B9E4C4}80\% & \cellcolor[HTML]{B9E4C3}81\% \\
 & {\small V} & \cellcolor[HTML]{C2E7CB}70\% & \cellcolor[HTML]{B6E3C1}83\% & \cellcolor[HTML]{CBEBD3}60\% & \cellcolor[HTML]{A8DDB5}100\% & \cellcolor[HTML]{B9E4C4}80\% & \cellcolor[HTML]{BBE4C5}79\% \\
 & {\small F} & \cellcolor[HTML]{BFE6C9}73\% & \cellcolor[HTML]{B4E2BF}87\% & \cellcolor[HTML]{D1EDD8}53\% & \cellcolor[HTML]{A8DDB5}100\% & \cellcolor[HTML]{B6E3C1}83\% & \cellcolor[HTML]{BAE4C4}79\% \\
\cmidrule(l){1-8}
\multirow{3}{*}{Multi-SyncOrd} & {\small W} & \cellcolor[HTML]{BFE6C9}73\% & \cellcolor[HTML]{B4E2BF}87\% & \cellcolor[HTML]{CBEBD3}60\% & \cellcolor[HTML]{A8DDB5}100\% & \cellcolor[HTML]{B9E4C4}80\% & \cellcolor[HTML]{B9E4C4}80\% \\
 & {\small V} & \cellcolor[HTML]{C2E7CB}70\% & \cellcolor[HTML]{B1E0BC}90\% & \cellcolor[HTML]{BFE6C9}73\% & \cellcolor[HTML]{A8DDB5}100\% & \cellcolor[HTML]{B6E3C1}83\% & \cellcolor[HTML]{B6E3C1}83\% \\
 & {\small F} & \cellcolor[HTML]{BFE6C9}73\% & \cellcolor[HTML]{B1E0BC}90\% & \cellcolor[HTML]{C2E7CB}70\% & \cellcolor[HTML]{A8DDB5}100\% & \cellcolor[HTML]{B9E4C4}80\% & \cellcolor[HTML]{B7E3C2}83\% \\
\midrule
\multicolumn{8}{@{}l}{\textit{Dominated by the original protocol}} \\
\multirow{3}{*}{Single-SyncOrd} & {\small W} & 0\% & 0\% & 0\% & 0\% & \cellcolor[HTML]{FDEFED}13\% & \cellcolor[HTML]{FFFCFB}3\% \\
 & {\small V} & 0\% & 0\% & \cellcolor[HTML]{FEF3F2}10\% & 0\% & \cellcolor[HTML]{FDEFED}13\% & \cellcolor[HTML]{FEFAF9}5\% \\
 & {\small F} & 0\% & 0\% & \cellcolor[HTML]{FDEFED}13\% & 0\% & \cellcolor[HTML]{FDEFED}13\% & \cellcolor[HTML]{FEF9F8}5\% \\
\cmidrule(l){1-8}
\multirow{3}{*}{Multi-SyncOrd} & {\small W} & 0\% & 0\% & 0\% & 0\% & \cellcolor[HTML]{FDEFED}13\% & \cellcolor[HTML]{FFFCFB}3\% \\
 & {\small V} & 0\% & 0\% & 0\% & 0\% & \cellcolor[HTML]{FDEFED}13\% & \cellcolor[HTML]{FFFCFB}3\% \\
 & {\small F} & 0\% & 0\% & 0\% & 0\% & \cellcolor[HTML]{FDEFED}13\% & \cellcolor[HTML]{FFFCFB}3\% \\
\bottomrule
\end{tabular}
\end{adjustbox}
\end{table}

%% file: fig_tex/supp_multi_single.tex
\begin{figure}[t]
\centering
\includegraphics[width=\columnwidth]{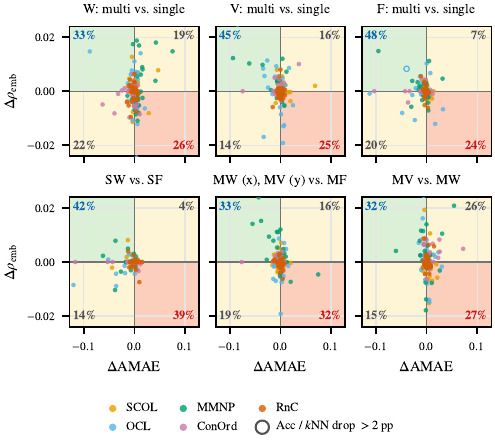}
\caption{Change in AMAE and $\rho_{\text{emb}}$ per setting between variants: multi-sync against single-sync with the same trigger (top), and \single{W} against \single{F}, the plateau-test variants against \multi{F}, and \multi{V} against \multi{W} (bottom). Green: both levels more ordinal; red: both less ordinal; yellow: a trade-off; percentages: share of settings in each region. Circled: settings where Acc or $k$-NN Acc drops by more than $0.02$, counted as trade-offs.}

\label{fig:supp_multi_single}
\end{figure}

%% file: tables/supp_extra_metrics.tex
\begin{table}[t]
\centering
\scriptsize
\setlength{\tabcolsep}{2.5pt}
\caption{Further metrics on the six held-out datasets (means over losses, backbones, datasets, and seeds). Bal.\ Acc: mean recall per grade; Within-1: share of predictions within one grade of the label; Kendall's $\tau$: between embedding and label distances, as $\rho_{\text{emb}}$; $k$NN: leave-one-out $5$-NN on $z$. Bold: best. Green: \method{} at least as good as all five pipelines above (light: as the first three). $^{\ast}$, $^{\dagger}$, $^{\ddagger}$: significantly better than the first three rows, in order, Holm-corrected per column, \method{} and \SLACEprox{} rows apart.}
\label{tab:supp_extra_metrics}
\begin{adjustbox}{max width=\columnwidth}
\begin{tabular}{@{}l@{\hspace{3pt}}c|*{8}{c}@{}}
\toprule
\multicolumn{2}{l|}{} & \multicolumn{5}{c}{Predictions} & \multicolumn{3}{c}{Embedding $z$} \\
\cmidrule(lr){3-7} \cmidrule(l){8-10}
\multicolumn{2}{l|}{} & MAE$\downarrow$ & QWK$\uparrow$ & Macro-F1$\uparrow$ & Bal.\ Acc$\uparrow$ & Within-1$\uparrow$ & Kendall $\tau\uparrow$ & $k$NN AMAE$\downarrow$ & $k$NN Within-1$\uparrow$ \\
\midrule
\multicolumn{2}{l|}{Original protocol$^{\ast}$} & 0.62 & 0.75 & 0.47 & 0.47 & \textbf{0.88} & 0.39 & 0.84 & 0.85 \\
\midrule
\multicolumn{2}{l|}{\textsc{TwoStage} (CE)$^{\dagger}$} & 0.64 & 0.73 & 0.45 & 0.46 & 0.87 & 0.38 & 0.89 & 0.85 \\
\multicolumn{2}{l|}{\textsc{EarlyStop} (CE)$^{\ddagger}$} & 0.59 & 0.77 & 0.48 & 0.49 & \textbf{0.88} & 0.43 & 0.83 & \textbf{0.86} \\
\midrule
\multicolumn{2}{l|}{\textsc{TwoStage} (\SLACEprox{})} & 0.63$^{\dagger}$ & 0.74$^{\dagger}$ & 0.46$^{\dagger}$ & 0.47$^{\dagger}$ & 0.87$^{\dagger}$ & 0.38 & 0.89 & 0.85 \\
\multicolumn{2}{l|}{\textsc{EarlyStop} (\SLACEprox{})} & 0.59$^{\ast\dagger}$ & 0.77$^{\ast\dagger\ddagger}$ & 0.49$^{\ast\dagger\ddagger}$ & 0.50$^{\ast\dagger\ddagger}$ & \textbf{0.88}$^{\dagger\ddagger}$ & 0.43$^{\ast\dagger}$ & 0.83$^{\dagger}$ & \textbf{0.86}$^{\ast\dagger}$ \\
\midrule
\multirow{3}{*}{Single-SyncOrd} & {\small W} & \cellcolor[HTML]{A8DDB5}\textbf{0.58}$^{\ast\dagger\ddagger}$ & \cellcolor[HTML]{A8DDB5}\textbf{0.78}$^{\ast\dagger\ddagger}$ & \cellcolor[HTML]{A8DDB5}\textbf{0.50}$^{\ast\dagger\ddagger}$ & \cellcolor[HTML]{A8DDB5}\textbf{0.51}$^{\ast\dagger\ddagger}$ & \cellcolor[HTML]{A8DDB5}\textbf{0.88}$^{\dagger\ddagger}$ & \cellcolor[HTML]{A8DDB5}\textbf{0.47}$^{\ast\dagger\ddagger}$ & \cellcolor[HTML]{A8DDB5}\textbf{0.79}$^{\ast\dagger\ddagger}$ & \cellcolor[HTML]{A8DDB5}\textbf{0.86}$^{\ast\dagger\ddagger}$ \\
 & {\small V} & \cellcolor[HTML]{A8DDB5}0.59$^{\ast\dagger\ddagger}$ & \cellcolor[HTML]{A8DDB5}\textbf{0.78}$^{\ast\dagger\ddagger}$ & \cellcolor[HTML]{A8DDB5}\textbf{0.50}$^{\ast\dagger\ddagger}$ & \cellcolor[HTML]{A8DDB5}\textbf{0.51}$^{\ast\dagger\ddagger}$ & \cellcolor[HTML]{A8DDB5}\textbf{0.88}$^{\dagger}$ & \cellcolor[HTML]{A8DDB5}\textbf{0.47}$^{\ast\dagger\ddagger}$ & \cellcolor[HTML]{A8DDB5}\textbf{0.79}$^{\ast\dagger\ddagger}$ & \cellcolor[HTML]{A8DDB5}\textbf{0.86}$^{\ast\dagger\ddagger}$ \\
 & {\small F} & \cellcolor[HTML]{A8DDB5}0.59$^{\ast\dagger\ddagger}$ & \cellcolor[HTML]{A8DDB5}\textbf{0.78}$^{\ast\dagger\ddagger}$ & \cellcolor[HTML]{A8DDB5}\textbf{0.50}$^{\ast\dagger\ddagger}$ & \cellcolor[HTML]{A8DDB5}\textbf{0.51}$^{\ast\dagger\ddagger}$ & \cellcolor[HTML]{A8DDB5}\textbf{0.88}$^{\dagger}$ & \cellcolor[HTML]{A8DDB5}\textbf{0.47}$^{\ast\dagger\ddagger}$ & \cellcolor[HTML]{A8DDB5}0.80$^{\ast\dagger\ddagger}$ & \cellcolor[HTML]{A8DDB5}\textbf{0.86}$^{\ast\dagger\ddagger}$ \\
\midrule
\multirow{3}{*}{Multi-SyncOrd} & {\small W} & \cellcolor[HTML]{A8DDB5}\textbf{0.58}$^{\ast\dagger\ddagger}$ & \cellcolor[HTML]{A8DDB5}\textbf{0.78}$^{\ast\dagger\ddagger}$ & \cellcolor[HTML]{A8DDB5}\textbf{0.50}$^{\ast\dagger\ddagger}$ & \cellcolor[HTML]{A8DDB5}\textbf{0.51}$^{\ast\dagger\ddagger}$ & \cellcolor[HTML]{A8DDB5}\textbf{0.88}$^{\dagger\ddagger}$ & \cellcolor[HTML]{A8DDB5}\textbf{0.47}$^{\ast\dagger\ddagger}$ & \cellcolor[HTML]{A8DDB5}0.80$^{\ast\dagger\ddagger}$ & \cellcolor[HTML]{A8DDB5}\textbf{0.86}$^{\ast\dagger\ddagger}$ \\
 & {\small V} & \cellcolor[HTML]{A8DDB5}\textbf{0.58}$^{\ast\dagger\ddagger}$ & \cellcolor[HTML]{A8DDB5}\textbf{0.78}$^{\ast\dagger\ddagger}$ & \cellcolor[HTML]{A8DDB5}\textbf{0.50}$^{\ast\dagger\ddagger}$ & \cellcolor[HTML]{A8DDB5}\textbf{0.51}$^{\ast\dagger\ddagger}$ & \cellcolor[HTML]{A8DDB5}\textbf{0.88}$^{\dagger\ddagger}$ & \cellcolor[HTML]{A8DDB5}\textbf{0.47}$^{\ast\dagger\ddagger}$ & \cellcolor[HTML]{A8DDB5}0.80$^{\ast\dagger\ddagger}$ & \cellcolor[HTML]{A8DDB5}\textbf{0.86}$^{\ast\dagger\ddagger}$ \\
 & {\small F} & \cellcolor[HTML]{A8DDB5}\textbf{0.58}$^{\ast\dagger\ddagger}$ & \cellcolor[HTML]{A8DDB5}\textbf{0.78}$^{\ast\dagger\ddagger}$ & \cellcolor[HTML]{A8DDB5}\textbf{0.50}$^{\ast\dagger\ddagger}$ & \cellcolor[HTML]{A8DDB5}\textbf{0.51}$^{\ast\dagger\ddagger}$ & \cellcolor[HTML]{A8DDB5}\textbf{0.88}$^{\dagger\ddagger}$ & \cellcolor[HTML]{A8DDB5}\textbf{0.47}$^{\ast\dagger\ddagger}$ & \cellcolor[HTML]{A8DDB5}\textbf{0.79}$^{\ast\dagger\ddagger}$ & \cellcolor[HTML]{A8DDB5}\textbf{0.86}$^{\ast\dagger\ddagger}$ \\
\bottomrule
\end{tabular}
\end{adjustbox}
\end{table}

%% file: tables/supp_all.tex
\begin{table*}[t]
\centering
\scriptsize
\setlength{\tabcolsep}{2.2pt}
\caption{All pipelines per backbone on the six held-out datasets (means over losses, datasets, and seeds): the rows of \cref{tab:main_results}, the CE controls with the rollback on $\rho_{\text{emb}}$ or on the validation contrastive loss, each phase alone, \method{} without its rollback or fallback or with the rollback on the loss, and the combined triggers (\cref{sec:supp_parts}). Bold: best AMAE and $\rho_{\text{emb}}$. Green (\method{} rows): share of the other rows the cell is at least as good as, from light ($20\%$) to dark (all). $^{\ast}$, $^{\dagger}$, $^{\ddagger}$, $^{\S}$, $^{\#}$, $^{\P}$: significantly better (Acc and $k$NN: non-inferior) than every row of the marked group, over the $30$ (loss, dataset) cells of a backbone (against the classifier alone: over its $6$ datasets), Holm-corrected per column and group. --: the classifier alone trains no embedding.}
\label{tab:supp_all}
\begin{adjustbox}{max width=\textwidth}
\begin{tabular}{@{}l@{\hspace{3pt}}l|cccc|cccc|cccc|cccc|cccc@{}}
\toprule
\multicolumn{2}{l|}{} & \multicolumn{4}{c|}{DINOv2} & \multicolumn{4}{c|}{ResNet-50} & \multicolumn{4}{c|}{Qwen3.5} & \multicolumn{4}{c|}{Gemma-4} & \multicolumn{4}{c}{Llama-3.2} \\
\cmidrule(l{2pt}r{2pt}){3-6}\cmidrule(l{2pt}r{2pt}){7-10}\cmidrule(l{2pt}r{2pt}){11-14}\cmidrule(l{2pt}r{2pt}){15-18}\cmidrule(l{2pt}r{2pt}){19-22}
\multicolumn{2}{l|}{Pipeline} & AMAE$\downarrow$ & $\rho\uparrow$ & Acc$\uparrow$ & $k$NN$\uparrow$ & AMAE$\downarrow$ & $\rho\uparrow$ & Acc$\uparrow$ & $k$NN$\uparrow$ & AMAE$\downarrow$ & $\rho\uparrow$ & Acc$\uparrow$ & $k$NN$\uparrow$ & AMAE$\downarrow$ & $\rho\uparrow$ & Acc$\uparrow$ & $k$NN$\uparrow$ & AMAE$\downarrow$ & $\rho\uparrow$ & Acc$\uparrow$ & $k$NN$\uparrow$ \\
\midrule
\multicolumn{2}{l|}{Original protocol$^{\ast}$} & 0.77 & 0.50 & 0.55 & 0.58 & 1.04 & 0.40 & 0.48 & 0.51 & 0.68 & 0.54 & 0.59 & 0.62 & 0.70 & 0.55 & 0.58 & 0.61 & 0.75 & 0.53 & 0.57 & 0.60 \\
\midrule
\multicolumn{2}{l|}{\textsc{TwoStage} (CE)$^{\dagger}$} & 0.89 & 0.49 & 0.56 & 0.58 & 1.13 & 0.39 & 0.50 & 0.51 & 0.77 & 0.53 & 0.59 & 0.62 & 0.79 & 0.53 & 0.60 & 0.62 & 0.81 & 0.51 & 0.58 & 0.60 \\
\multicolumn{2}{l|}{\textsc{EarlyStop} (CE)$^{\dagger}$} & 0.75 & 0.56 & 0.58 & 0.60 & 1.02 & 0.44 & 0.50 & 0.52 & 0.64 & 0.60 & 0.61 & 0.63 & 0.68 & 0.61 & 0.62 & 0.63 & 0.73 & 0.57 & 0.60 & 0.61 \\
\midrule
\multicolumn{2}{l|}{\textsc{TwoStage} (\SLACEprox{})$^{\ddagger}$} & 0.83 & 0.49 & 0.56 & 0.58 & 1.08 & 0.39 & 0.50 & 0.51 & 0.71 & 0.53 & 0.59 & 0.62 & 0.74 & 0.53 & 0.59 & 0.61 & 0.78 & 0.51 & 0.58 & 0.60 \\
\multicolumn{2}{l|}{\textsc{EarlyStop} (\SLACEprox{})$^{\ddagger}$} & 0.71 & 0.56 & 0.57 & 0.60 & 1.00 & 0.43 & 0.50 & 0.52 & 0.61 & 0.60 & 0.61 & 0.63 & 0.65 & 0.61 & 0.61 & 0.63 & 0.69 & 0.57 & 0.59 & 0.61 \\
\midrule
\multirow{2}{*}{With rollback$^{\S}$} & \textsc{TwoStage} (CE) & 0.78 & \textbf{0.60} & 0.59 & 0.61 & 1.03 & \textbf{0.49} & 0.52 & 0.54 & 0.68 & 0.64 & 0.62 & 0.65 & 0.70 & \textbf{0.65} & 0.62 & 0.65 & 0.73 & \textbf{0.63} & 0.60 & 0.63 \\
 & \textsc{EarlyStop} (CE) & 0.73 & 0.59 & 0.59 & 0.62 & 1.01 & 0.48 & 0.52 & 0.54 & 0.63 & 0.64 & 0.62 & 0.65 & 0.66 & \textbf{0.65} & 0.62 & 0.65 & 0.70 & 0.62 & 0.61 & 0.63 \\
\midrule
\multirow{2}{*}{Rollback on the loss$^{\#}$} & \textsc{TwoStage} (CE) & 0.87 & 0.57 & 0.57 & 0.61 & 1.10 & 0.45 & 0.52 & 0.53 & 0.78 & 0.61 & 0.60 & 0.64 & 0.77 & 0.61 & 0.61 & 0.64 & 0.81 & 0.58 & 0.59 & 0.62 \\
 & \textsc{EarlyStop} (CE) & 0.75 & 0.58 & 0.59 & 0.61 & 1.05 & 0.46 & 0.52 & 0.54 & 0.65 & 0.62 & 0.62 & 0.65 & 0.68 & 0.63 & 0.62 & 0.64 & 0.73 & 0.60 & 0.60 & 0.62 \\
\midrule
\multirow{3}{*}{One phase$^{\P}$} & classifier (CE) & 0.78 & -- & 0.56 & -- & 1.12 & -- & 0.50 & -- & 0.67 & -- & 0.60 & -- & 0.68 & -- & 0.60 & -- & 0.75 & -- & 0.58 & -- \\
 & classifier (\SLACEprox{}) & 0.77 & -- & 0.56 & -- & 1.09 & -- & 0.50 & -- & 0.67 & -- & 0.60 & -- & 0.67 & -- & 0.60 & -- & 0.75 & -- & 0.58 & -- \\
 & contrastive ($k$-NN) & 0.78 & 0.48 & 0.54 & 0.58 & 1.03 & 0.39 & 0.49 & 0.51 & 0.69 & 0.52 & 0.58 & 0.62 & 0.71 & 0.53 & 0.58 & 0.61 & 0.75 & 0.50 & 0.57 & 0.60 \\
\midrule
\multirow{3}{*}{\multi{W}} & no rollback & \cellcolor[HTML]{DCF1E1}0.78 & \cellcolor[HTML]{DCF1E1}0.50$^{\P}$ & \cellcolor[HTML]{A8DDB5}0.57$^{\ast\ddagger}$ & \cellcolor[HTML]{CBEBD3}0.58$^{\ast\P}$ & \cellcolor[HTML]{DCF1E1}1.05 & \cellcolor[HTML]{EEF8F0}0.39 & \cellcolor[HTML]{A8DDB5}0.50$^{\ast\dagger\ddagger}$ & \cellcolor[HTML]{CBEBD3}0.51$^{\ast\dagger\ddagger\P}$ & \cellcolor[HTML]{DCF1E1}0.68 & \cellcolor[HTML]{EEF8F0}0.53 & \cellcolor[HTML]{A8DDB5}0.60$^{\ast\ddagger}$ & \cellcolor[HTML]{CBEBD3}0.62$^{\ast\P}$ & \cellcolor[HTML]{DCF1E1}0.69 & \cellcolor[HTML]{EEF8F0}0.54 & \cellcolor[HTML]{A8DDB5}0.60$^{\ast\ddagger}$ & \cellcolor[HTML]{B9E4C4}0.62$^{\ast\P}$ & \cellcolor[HTML]{DCF1E1}0.74 & \cellcolor[HTML]{EEF8F0}0.51 & \cellcolor[HTML]{B9E4C4}0.58$^{\ast\ddagger}$ & \cellcolor[HTML]{B9E4C4}0.60$^{\ast\dagger\ddagger\P}$ \\
 & no fallback & \cellcolor[HTML]{A8DDB5}\textbf{0.70}$^{\ast\dagger\ddagger\S\#}$ & \cellcolor[HTML]{A8DDB5}\textbf{0.60}$^{\ast\dagger\ddagger\#\P}$ & \cellcolor[HTML]{A8DDB5}0.58$^{\ast\dagger\ddagger\S\#}$ & \cellcolor[HTML]{A8DDB5}0.62$^{\ast\dagger\ddagger\S\#\P}$ & \cellcolor[HTML]{A8DDB5}\textbf{0.97}$^{\ast\dagger\ddagger\S\#}$ & \cellcolor[HTML]{B9E4C4}0.48$^{\ast\dagger\ddagger\#\P}$ & \cellcolor[HTML]{A8DDB5}0.51$^{\ast\dagger\ddagger}$ & \cellcolor[HTML]{A8DDB5}0.54$^{\ast\dagger\ddagger\S\#\P}$ & \cellcolor[HTML]{A8DDB5}\textbf{0.60}$^{\ast\dagger\ddagger\S\#}$ & \cellcolor[HTML]{A8DDB5}0.64$^{\ast\dagger\ddagger\#\P}$ & \cellcolor[HTML]{A8DDB5}0.61$^{\ast\dagger\ddagger\S\#}$ & \cellcolor[HTML]{A8DDB5}0.65$^{\ast\dagger\ddagger\S\#\P}$ & \cellcolor[HTML]{A8DDB5}0.62$^{\ast\dagger\ddagger\S\#}$ & \cellcolor[HTML]{A8DDB5}\textbf{0.65}$^{\ast\dagger\ddagger\#\P}$ & \cellcolor[HTML]{A8DDB5}0.62$^{\ast\dagger\ddagger\S\#}$ & \cellcolor[HTML]{A8DDB5}0.65$^{\ast\dagger\ddagger\S\#\P}$ & \cellcolor[HTML]{A8DDB5}\textbf{0.66}$^{\ast\dagger\ddagger\S\#}$ & \cellcolor[HTML]{B9E4C4}0.62$^{\ast\dagger\ddagger\#\P}$ & \cellcolor[HTML]{A8DDB5}0.60$^{\ast\dagger\ddagger\S\#}$ & \cellcolor[HTML]{A8DDB5}0.63$^{\ast\dagger\ddagger\S\#\P}$ \\
 & rollback on the loss & \cellcolor[HTML]{CBEBD3}0.77 & \cellcolor[HTML]{CBEBD3}0.56$^{\ast\P}$ & \cellcolor[HTML]{A8DDB5}0.57$^{\ast\dagger\ddagger}$ & \cellcolor[HTML]{A8DDB5}0.60$^{\ast\dagger\ddagger\#\P}$ & \cellcolor[HTML]{CBEBD3}1.03$^{\ast\#}$ & \cellcolor[HTML]{CBEBD3}0.45$^{\ast\P}$ & \cellcolor[HTML]{A8DDB5}0.51$^{\ast\dagger\ddagger}$ & \cellcolor[HTML]{A8DDB5}0.53$^{\ast\dagger\ddagger\#\P}$ & \cellcolor[HTML]{CBEBD3}0.66 & \cellcolor[HTML]{CBEBD3}0.60$^{\ast\P}$ & \cellcolor[HTML]{A8DDB5}0.61$^{\ast\dagger\ddagger}$ & \cellcolor[HTML]{A8DDB5}0.64$^{\ast\dagger\ddagger\#\P}$ & \cellcolor[HTML]{B9E4C4}0.67$^{\#}$ & \cellcolor[HTML]{CBEBD3}0.61$^{\ast\P}$ & \cellcolor[HTML]{A8DDB5}0.61$^{\ast\dagger\ddagger\#}$ & \cellcolor[HTML]{A8DDB5}0.64$^{\ast\dagger\ddagger\#\P}$ & \cellcolor[HTML]{B9E4C4}0.72$^{\ast\dagger\#}$ & \cellcolor[HTML]{CBEBD3}0.58$^{\ast\P}$ & \cellcolor[HTML]{A8DDB5}0.59$^{\ast\dagger\ddagger\#}$ & \cellcolor[HTML]{A8DDB5}0.62$^{\ast\dagger\ddagger\#\P}$ \\
\midrule
\multirow{3}{*}{\multi{V}} & no rollback & \cellcolor[HTML]{EEF8F0}0.81 & \cellcolor[HTML]{DCF1E1}0.50$^{\P}$ & \cellcolor[HTML]{CBEBD3}0.56$^{\ast\ddagger}$ & \cellcolor[HTML]{CBEBD3}0.58$^{\ast\P}$ & \cellcolor[HTML]{DCF1E1}1.06 & \cellcolor[HTML]{EEF8F0}0.39 & \cellcolor[HTML]{A8DDB5}0.50$^{\ast\dagger\ddagger}$ & \cellcolor[HTML]{CBEBD3}0.51$^{\ast\dagger\ddagger\P}$ & \cellcolor[HTML]{EEF8F0}0.70 & 0.52 & \cellcolor[HTML]{CBEBD3}0.59$^{\ast\ddagger}$ & \cellcolor[HTML]{CBEBD3}0.62$^{\ast\P}$ & \cellcolor[HTML]{EEF8F0}0.71 & \cellcolor[HTML]{EEF8F0}0.54 & \cellcolor[HTML]{A8DDB5}0.60$^{\ast\ddagger}$ & \cellcolor[HTML]{CBEBD3}0.61$^{\ast\P}$ & \cellcolor[HTML]{EEF8F0}0.76 & \cellcolor[HTML]{EEF8F0}0.51 & \cellcolor[HTML]{B9E4C4}0.58$^{\ast\ddagger}$ & \cellcolor[HTML]{B9E4C4}0.60$^{\ast\dagger\ddagger\P}$ \\
 & no fallback & \cellcolor[HTML]{CBEBD3}0.76$^{\ast\dagger\S\#}$ & \cellcolor[HTML]{A8DDB5}\textbf{0.60}$^{\ast\dagger\ddagger\#\P}$ & \cellcolor[HTML]{A8DDB5}0.58$^{\ast\dagger\ddagger\#}$ & \cellcolor[HTML]{A8DDB5}0.61$^{\ast\dagger\ddagger\S\#\P}$ & \cellcolor[HTML]{A8DDB5}1.00$^{\ast\dagger\S\#}$ & \cellcolor[HTML]{B9E4C4}0.48$^{\ast\dagger\ddagger\#\P}$ & \cellcolor[HTML]{A8DDB5}0.51$^{\ast\dagger\ddagger}$ & \cellcolor[HTML]{A8DDB5}0.54$^{\ast\dagger\ddagger\S\#\P}$ & \cellcolor[HTML]{B9E4C4}0.64$^{\ast\#}$ & \cellcolor[HTML]{A8DDB5}0.64$^{\ast\dagger\ddagger\#\P}$ & \cellcolor[HTML]{A8DDB5}0.61$^{\ast\dagger\ddagger}$ & \cellcolor[HTML]{A8DDB5}0.65$^{\ast\dagger\ddagger\S\#\P}$ & \cellcolor[HTML]{B9E4C4}0.67$^{\ast\dagger\S\#}$ & \cellcolor[HTML]{A8DDB5}\textbf{0.65}$^{\ast\dagger\ddagger\#\P}$ & \cellcolor[HTML]{A8DDB5}0.61$^{\ast\dagger\ddagger\S\#}$ & \cellcolor[HTML]{A8DDB5}0.65$^{\ast\dagger\ddagger\S\#\P}$ & \cellcolor[HTML]{B9E4C4}0.71$^{\ast\dagger\#}$ & \cellcolor[HTML]{A8DDB5}\textbf{0.63}$^{\ast\dagger\ddagger\#\P}$ & \cellcolor[HTML]{A8DDB5}0.60$^{\ast\dagger\ddagger\S\#}$ & \cellcolor[HTML]{A8DDB5}0.63$^{\ast\dagger\ddagger\S\#\P}$ \\
 & rollback on the loss & \cellcolor[HTML]{DCF1E1}0.78 & \cellcolor[HTML]{CBEBD3}0.56$^{\ast\P}$ & \cellcolor[HTML]{A8DDB5}0.57$^{\ast\dagger\ddagger}$ & \cellcolor[HTML]{A8DDB5}0.60$^{\ast\dagger\ddagger\#\P}$ & \cellcolor[HTML]{B9E4C4}1.02 & \cellcolor[HTML]{CBEBD3}0.45$^{\ast\P}$ & \cellcolor[HTML]{A8DDB5}0.51$^{\ast\dagger\ddagger}$ & \cellcolor[HTML]{A8DDB5}0.53$^{\ast\dagger\ddagger\#\P}$ & \cellcolor[HTML]{DCF1E1}0.68 & \cellcolor[HTML]{CBEBD3}0.61$^{\ast\P}$ & \cellcolor[HTML]{A8DDB5}0.60$^{\ast\ddagger}$ & \cellcolor[HTML]{A8DDB5}0.64$^{\ast\dagger\ddagger\#\P}$ & \cellcolor[HTML]{DCF1E1}0.69 & \cellcolor[HTML]{CBEBD3}0.61$^{\ast\P}$ & \cellcolor[HTML]{A8DDB5}0.61$^{\ast\dagger\ddagger}$ & \cellcolor[HTML]{A8DDB5}0.64$^{\ast\dagger\ddagger\#\P}$ & \cellcolor[HTML]{B9E4C4}0.73 & \cellcolor[HTML]{CBEBD3}0.58$^{\ast\P}$ & \cellcolor[HTML]{A8DDB5}0.59$^{\ast\dagger\ddagger}$ & \cellcolor[HTML]{A8DDB5}0.62$^{\ast\dagger\ddagger\#\P}$ \\
\midrule
\multirow{1}{*}{\multi{F}} & no rollback & \cellcolor[HTML]{DCF1E1}0.78 & \cellcolor[HTML]{DCF1E1}0.50$^{\P}$ & \cellcolor[HTML]{CBEBD3}0.56$^{\ast\ddagger}$ & \cellcolor[HTML]{CBEBD3}0.58$^{\ast\P}$ & \cellcolor[HTML]{DCF1E1}1.04 & \cellcolor[HTML]{EEF8F0}0.39 & \cellcolor[HTML]{A8DDB5}0.50$^{\ast\dagger\ddagger}$ & \cellcolor[HTML]{CBEBD3}0.51$^{\ast\dagger\ddagger\P}$ & \cellcolor[HTML]{CBEBD3}0.67 & \cellcolor[HTML]{EEF8F0}0.53 & \cellcolor[HTML]{A8DDB5}0.60$^{\ast\ddagger}$ & \cellcolor[HTML]{CBEBD3}0.62$^{\ast\P}$ & \cellcolor[HTML]{DCF1E1}0.69 & \cellcolor[HTML]{EEF8F0}0.54 & \cellcolor[HTML]{A8DDB5}0.60$^{\ast\ddagger}$ & \cellcolor[HTML]{CBEBD3}0.61$^{\ast\P}$ & \cellcolor[HTML]{DCF1E1}0.74 & \cellcolor[HTML]{EEF8F0}0.51 & \cellcolor[HTML]{B9E4C4}0.58$^{\ast\ddagger}$ & \cellcolor[HTML]{B9E4C4}0.60$^{\ast\dagger\ddagger\P}$ \\
\midrule
\multirow{2}{*}{\single{WV}} & AND & \cellcolor[HTML]{B9E4C4}0.72$^{\ast\dagger\S\#}$ & \cellcolor[HTML]{A8DDB5}\textbf{0.60}$^{\ast\dagger\ddagger\#\P}$ & \cellcolor[HTML]{A8DDB5}0.58$^{\ast\dagger\ddagger\S\#}$ & \cellcolor[HTML]{A8DDB5}0.61$^{\ast\dagger\ddagger\S\#\P}$ & \cellcolor[HTML]{A8DDB5}0.98$^{\ast\dagger\ddagger\S\#}$ & \cellcolor[HTML]{A8DDB5}\textbf{0.49}$^{\ast\dagger\ddagger\#\P}$ & \cellcolor[HTML]{A8DDB5}0.51$^{\ast\dagger\ddagger}$ & \cellcolor[HTML]{A8DDB5}0.54$^{\ast\dagger\ddagger\S\#\P}$ & \cellcolor[HTML]{B9E4C4}0.63$^{\ast\dagger\S\#}$ & \cellcolor[HTML]{A8DDB5}0.64$^{\ast\dagger\ddagger\#\P}$ & \cellcolor[HTML]{A8DDB5}0.61$^{\ast\dagger\ddagger\S\#}$ & \cellcolor[HTML]{A8DDB5}0.65$^{\ast\dagger\ddagger\S\#\P}$ & \cellcolor[HTML]{A8DDB5}0.65$^{\ast\dagger\S\#}$ & \cellcolor[HTML]{A8DDB5}\textbf{0.65}$^{\ast\dagger\ddagger\#\P}$ & \cellcolor[HTML]{A8DDB5}0.61$^{\ast\dagger\ddagger\S\#}$ & \cellcolor[HTML]{A8DDB5}0.65$^{\ast\dagger\ddagger\S\#\P}$ & \cellcolor[HTML]{A8DDB5}0.68$^{\ast\dagger\ddagger\S\#}$ & \cellcolor[HTML]{A8DDB5}\textbf{0.63}$^{\ast\dagger\ddagger\#\P}$ & \cellcolor[HTML]{A8DDB5}0.60$^{\ast\dagger\ddagger\S\#}$ & \cellcolor[HTML]{A8DDB5}0.63$^{\ast\dagger\ddagger\S\#\P}$ \\
 & OR & \cellcolor[HTML]{A8DDB5}\textbf{0.70}$^{\ast\dagger\ddagger\S\#}$ & \cellcolor[HTML]{A8DDB5}\textbf{0.60}$^{\ast\dagger\ddagger\#\P}$ & \cellcolor[HTML]{A8DDB5}0.58$^{\ast\dagger\ddagger\#}$ & \cellcolor[HTML]{A8DDB5}0.62$^{\ast\dagger\ddagger\S\#\P}$ & \cellcolor[HTML]{A8DDB5}\textbf{0.97}$^{\ast\dagger\ddagger\S\#}$ & \cellcolor[HTML]{B9E4C4}0.48$^{\ast\dagger\ddagger\#\P}$ & \cellcolor[HTML]{A8DDB5}0.51$^{\ast\dagger\ddagger}$ & \cellcolor[HTML]{A8DDB5}0.54$^{\ast\dagger\ddagger\S\#\P}$ & \cellcolor[HTML]{A8DDB5}\textbf{0.60}$^{\ast\dagger\ddagger\S\#}$ & \cellcolor[HTML]{A8DDB5}0.64$^{\ast\dagger\ddagger\#\P}$ & \cellcolor[HTML]{A8DDB5}0.61$^{\ast\dagger\ddagger\S\#}$ & \cellcolor[HTML]{A8DDB5}0.65$^{\ast\dagger\ddagger\S\#\P}$ & \cellcolor[HTML]{A8DDB5}\textbf{0.61}$^{\ast\dagger\ddagger\S\#}$ & \cellcolor[HTML]{A8DDB5}\textbf{0.65}$^{\ast\dagger\ddagger\#\P}$ & \cellcolor[HTML]{A8DDB5}0.62$^{\ast\dagger\ddagger\S\#}$ & \cellcolor[HTML]{A8DDB5}0.65$^{\ast\dagger\ddagger\S\#\P}$ & \cellcolor[HTML]{A8DDB5}\textbf{0.66}$^{\ast\dagger\ddagger\S\#}$ & \cellcolor[HTML]{B9E4C4}0.62$^{\ast\dagger\ddagger\#\P}$ & \cellcolor[HTML]{A8DDB5}0.60$^{\ast\dagger\ddagger\S\#}$ & \cellcolor[HTML]{A8DDB5}0.63$^{\ast\dagger\ddagger\S\#\P}$ \\
\midrule
\multirow{2}{*}{\multi{WV}} & AND & \cellcolor[HTML]{A8DDB5}\textbf{0.70}$^{\ast\dagger\ddagger\S\#}$ & \cellcolor[HTML]{A8DDB5}\textbf{0.60}$^{\ast\dagger\ddagger\#\P}$ & \cellcolor[HTML]{A8DDB5}0.58$^{\ast\dagger\ddagger\S\#}$ & \cellcolor[HTML]{A8DDB5}0.61$^{\ast\dagger\ddagger\S\#\P}$ & \cellcolor[HTML]{A8DDB5}\textbf{0.97}$^{\ast\dagger\ddagger\S\#}$ & \cellcolor[HTML]{A8DDB5}\textbf{0.49}$^{\ast\dagger\ddagger\#\P}$ & \cellcolor[HTML]{A8DDB5}0.51$^{\ast\dagger\ddagger}$ & \cellcolor[HTML]{A8DDB5}0.54$^{\ast\dagger\ddagger\S\#\P}$ & \cellcolor[HTML]{A8DDB5}\textbf{0.60}$^{\ast\dagger\ddagger\S\#}$ & \cellcolor[HTML]{A8DDB5}\textbf{0.65}$^{\ast\dagger\ddagger\#\P}$ & \cellcolor[HTML]{A8DDB5}0.62$^{\ast\dagger\ddagger\S\#}$ & \cellcolor[HTML]{A8DDB5}0.65$^{\ast\dagger\ddagger\S\#\P}$ & \cellcolor[HTML]{A8DDB5}0.62$^{\ast\dagger\ddagger\S\#}$ & \cellcolor[HTML]{A8DDB5}\textbf{0.65}$^{\ast\dagger\ddagger\#\P}$ & \cellcolor[HTML]{A8DDB5}0.62$^{\ast\dagger\ddagger\S\#}$ & \cellcolor[HTML]{A8DDB5}0.65$^{\ast\dagger\ddagger\S\#\P}$ & \cellcolor[HTML]{A8DDB5}0.67$^{\ast\dagger\ddagger\S\#}$ & \cellcolor[HTML]{A8DDB5}\textbf{0.63}$^{\ast\dagger\ddagger\#\P}$ & \cellcolor[HTML]{A8DDB5}0.60$^{\ast\dagger\ddagger\S\#}$ & \cellcolor[HTML]{A8DDB5}0.63$^{\ast\dagger\ddagger\S\#\P}$ \\
 & OR & \cellcolor[HTML]{A8DDB5}\textbf{0.70}$^{\ast\dagger\ddagger\S\#}$ & \cellcolor[HTML]{A8DDB5}\textbf{0.60}$^{\ast\dagger\ddagger\#\P}$ & \cellcolor[HTML]{A8DDB5}0.58$^{\ast\dagger\ddagger\S\#}$ & \cellcolor[HTML]{A8DDB5}0.62$^{\ast\dagger\ddagger\S\#\P}$ & \cellcolor[HTML]{A8DDB5}\textbf{0.97}$^{\ast\dagger\ddagger\S\#}$ & \cellcolor[HTML]{B9E4C4}0.48$^{\ast\dagger\ddagger\#\P}$ & \cellcolor[HTML]{A8DDB5}0.51$^{\ast\dagger\ddagger}$ & \cellcolor[HTML]{A8DDB5}0.54$^{\ast\dagger\ddagger\S\#\P}$ & \cellcolor[HTML]{A8DDB5}\textbf{0.60}$^{\ast\dagger\ddagger\S\#}$ & \cellcolor[HTML]{A8DDB5}\textbf{0.65}$^{\ast\dagger\ddagger\#\P}$ & \cellcolor[HTML]{A8DDB5}0.61$^{\ast\dagger\ddagger\S\#}$ & \cellcolor[HTML]{A8DDB5}0.65$^{\ast\dagger\ddagger\S\#\P}$ & \cellcolor[HTML]{A8DDB5}0.62$^{\ast\dagger\ddagger\S\#}$ & \cellcolor[HTML]{A8DDB5}\textbf{0.65}$^{\ast\dagger\ddagger\#\P}$ & \cellcolor[HTML]{A8DDB5}0.62$^{\ast\dagger\ddagger\S\#}$ & \cellcolor[HTML]{A8DDB5}0.65$^{\ast\dagger\ddagger\S\#\P}$ & \cellcolor[HTML]{A8DDB5}\textbf{0.66}$^{\ast\dagger\ddagger\S\#}$ & \cellcolor[HTML]{B9E4C4}0.62$^{\ast\dagger\ddagger\#\P}$ & \cellcolor[HTML]{A8DDB5}0.60$^{\ast\dagger\ddagger\S\#}$ & \cellcolor[HTML]{A8DDB5}0.63$^{\ast\dagger\ddagger\S\#\P}$ \\
\midrule
\multirow{3}{*}{Single-SyncOrd} & W & \cellcolor[HTML]{A8DDB5}\textbf{0.70}$^{\ast\dagger\ddagger\S\#}$ & \cellcolor[HTML]{A8DDB5}\textbf{0.60}$^{\ast\dagger\ddagger\#\P}$ & \cellcolor[HTML]{A8DDB5}0.58$^{\ast\dagger\ddagger\#}$ & \cellcolor[HTML]{A8DDB5}0.62$^{\ast\dagger\ddagger\S\#\P}$ & \cellcolor[HTML]{A8DDB5}\textbf{0.97}$^{\ast\dagger\ddagger\S\#}$ & \cellcolor[HTML]{A8DDB5}\textbf{0.49}$^{\ast\dagger\ddagger\#\P}$ & \cellcolor[HTML]{A8DDB5}0.51$^{\ast\dagger\ddagger}$ & \cellcolor[HTML]{A8DDB5}0.54$^{\ast\dagger\ddagger\S\#\P}$ & \cellcolor[HTML]{A8DDB5}\textbf{0.60}$^{\ast\dagger\ddagger\S\#}$ & \cellcolor[HTML]{A8DDB5}0.64$^{\ast\dagger\ddagger\#\P}$ & \cellcolor[HTML]{A8DDB5}0.61$^{\ast\dagger\ddagger\S\#}$ & \cellcolor[HTML]{A8DDB5}0.65$^{\ast\dagger\ddagger\S\#\P}$ & \cellcolor[HTML]{A8DDB5}\textbf{0.61}$^{\ast\dagger\ddagger\S\#}$ & \cellcolor[HTML]{A8DDB5}\textbf{0.65}$^{\ast\dagger\ddagger\#\P}$ & \cellcolor[HTML]{A8DDB5}0.62$^{\ast\dagger\ddagger\S\#}$ & \cellcolor[HTML]{A8DDB5}0.65$^{\ast\dagger\ddagger\S\#\P}$ & \cellcolor[HTML]{A8DDB5}\textbf{0.66}$^{\ast\dagger\ddagger\S\#}$ & \cellcolor[HTML]{B9E4C4}0.62$^{\ast\dagger\ddagger\#\P}$ & \cellcolor[HTML]{A8DDB5}0.60$^{\ast\dagger\ddagger\S\#}$ & \cellcolor[HTML]{A8DDB5}0.63$^{\ast\dagger\ddagger\S\#\P}$ \\
 & V & \cellcolor[HTML]{B9E4C4}0.72$^{\ast\dagger\S\#}$ & \cellcolor[HTML]{A8DDB5}\textbf{0.60}$^{\ast\dagger\ddagger\#\P}$ & \cellcolor[HTML]{A8DDB5}0.58$^{\ast\dagger\ddagger\S\#}$ & \cellcolor[HTML]{A8DDB5}0.62$^{\ast\dagger\ddagger\S\#\P}$ & \cellcolor[HTML]{A8DDB5}0.98$^{\ast\dagger\ddagger\S\#}$ & \cellcolor[HTML]{A8DDB5}\textbf{0.49}$^{\ast\dagger\ddagger\#\P}$ & \cellcolor[HTML]{A8DDB5}0.51$^{\ast\dagger\ddagger}$ & \cellcolor[HTML]{A8DDB5}0.54$^{\ast\dagger\ddagger\S\#\P}$ & \cellcolor[HTML]{B9E4C4}0.62$^{\ast\dagger\ddagger\S\#}$ & \cellcolor[HTML]{A8DDB5}0.64$^{\ast\dagger\ddagger\#\P}$ & \cellcolor[HTML]{A8DDB5}0.61$^{\ast\dagger\ddagger\S\#}$ & \cellcolor[HTML]{A8DDB5}0.65$^{\ast\dagger\ddagger\S\#\P}$ & \cellcolor[HTML]{A8DDB5}0.63$^{\ast\dagger\S\#}$ & \cellcolor[HTML]{A8DDB5}\textbf{0.65}$^{\ast\dagger\ddagger\#\P}$ & \cellcolor[HTML]{A8DDB5}0.62$^{\ast\dagger\ddagger\S\#}$ & \cellcolor[HTML]{A8DDB5}0.65$^{\ast\dagger\ddagger\S\#\P}$ & \cellcolor[HTML]{A8DDB5}0.67$^{\ast\dagger\ddagger\S\#}$ & \cellcolor[HTML]{A8DDB5}\textbf{0.63}$^{\ast\dagger\ddagger\#\P}$ & \cellcolor[HTML]{A8DDB5}0.60$^{\ast\dagger\ddagger\S\#}$ & \cellcolor[HTML]{A8DDB5}0.63$^{\ast\dagger\ddagger\S\#\P}$ \\
 & F & \cellcolor[HTML]{B9E4C4}0.73$^{\ast\dagger\S\#}$ & \cellcolor[HTML]{A8DDB5}\textbf{0.60}$^{\ast\dagger\ddagger\#\P}$ & \cellcolor[HTML]{A8DDB5}0.58$^{\ast\dagger\ddagger\S\#}$ & \cellcolor[HTML]{A8DDB5}0.62$^{\ast\dagger\ddagger\S\#\P}$ & \cellcolor[HTML]{A8DDB5}\textbf{0.97}$^{\ast\dagger\ddagger\S\#}$ & \cellcolor[HTML]{A8DDB5}\textbf{0.49}$^{\ast\dagger\ddagger\#\P}$ & \cellcolor[HTML]{A8DDB5}0.51$^{\ast\dagger\ddagger\S\#}$ & \cellcolor[HTML]{A8DDB5}0.54$^{\ast\dagger\ddagger\S\#\P}$ & \cellcolor[HTML]{B9E4C4}0.63$^{\ast\dagger\S\#}$ & \cellcolor[HTML]{A8DDB5}0.64$^{\ast\dagger\ddagger\#\P}$ & \cellcolor[HTML]{A8DDB5}0.61$^{\ast\dagger\ddagger\S\#}$ & \cellcolor[HTML]{A8DDB5}0.65$^{\ast\dagger\ddagger\S\#\P}$ & \cellcolor[HTML]{A8DDB5}0.65$^{\ast\dagger\S\#}$ & \cellcolor[HTML]{A8DDB5}\textbf{0.65}$^{\ast\dagger\ddagger\#\P}$ & \cellcolor[HTML]{A8DDB5}0.61$^{\ast\dagger\ddagger\S\#}$ & \cellcolor[HTML]{A8DDB5}0.65$^{\ast\dagger\ddagger\S\#\P}$ & \cellcolor[HTML]{A8DDB5}0.68$^{\ast\dagger\ddagger\S\#}$ & \cellcolor[HTML]{A8DDB5}\textbf{0.63}$^{\ast\dagger\ddagger\#\P}$ & \cellcolor[HTML]{A8DDB5}0.60$^{\ast\dagger\ddagger\S\#}$ & \cellcolor[HTML]{A8DDB5}0.63$^{\ast\dagger\ddagger\S\#\P}$ \\
\midrule
\multirow{3}{*}{Multi-SyncOrd} & W & \cellcolor[HTML]{A8DDB5}\textbf{0.70}$^{\ast\dagger\ddagger\S\#}$ & \cellcolor[HTML]{A8DDB5}\textbf{0.60}$^{\ast\dagger\ddagger\#\P}$ & \cellcolor[HTML]{A8DDB5}0.58$^{\ast\dagger\ddagger\S\#}$ & \cellcolor[HTML]{A8DDB5}0.62$^{\ast\dagger\ddagger\S\#\P}$ & \cellcolor[HTML]{A8DDB5}\textbf{0.97}$^{\ast\dagger\ddagger\S\#}$ & \cellcolor[HTML]{A8DDB5}\textbf{0.49}$^{\ast\dagger\ddagger\#\P}$ & \cellcolor[HTML]{A8DDB5}0.51$^{\ast\dagger\ddagger}$ & \cellcolor[HTML]{A8DDB5}0.54$^{\ast\dagger\ddagger\S\#\P}$ & \cellcolor[HTML]{A8DDB5}\textbf{0.60}$^{\ast\dagger\ddagger\S\#}$ & \cellcolor[HTML]{A8DDB5}\textbf{0.65}$^{\ast\dagger\ddagger\#\P}$ & \cellcolor[HTML]{A8DDB5}0.62$^{\ast\dagger\ddagger\S\#}$ & \cellcolor[HTML]{A8DDB5}0.65$^{\ast\dagger\ddagger\S\#\P}$ & \cellcolor[HTML]{A8DDB5}\textbf{0.61}$^{\ast\dagger\ddagger\S\#}$ & \cellcolor[HTML]{A8DDB5}\textbf{0.65}$^{\ast\dagger\ddagger\#\P}$ & \cellcolor[HTML]{A8DDB5}0.62$^{\ast\dagger\ddagger\S\#}$ & \cellcolor[HTML]{A8DDB5}0.65$^{\ast\dagger\ddagger\S\#\P}$ & \cellcolor[HTML]{A8DDB5}\textbf{0.66}$^{\ast\dagger\ddagger\S\#}$ & \cellcolor[HTML]{B9E4C4}0.62$^{\ast\dagger\ddagger\#\P}$ & \cellcolor[HTML]{A8DDB5}0.60$^{\ast\dagger\ddagger\S\#}$ & \cellcolor[HTML]{A8DDB5}0.63$^{\ast\dagger\ddagger\S\#\P}$ \\
 & V & \cellcolor[HTML]{A8DDB5}\textbf{0.70}$^{\ast\dagger\ddagger\S\#}$ & \cellcolor[HTML]{A8DDB5}\textbf{0.60}$^{\ast\dagger\ddagger\#\P}$ & \cellcolor[HTML]{A8DDB5}0.58$^{\ast\dagger\ddagger\S\#}$ & \cellcolor[HTML]{A8DDB5}0.61$^{\ast\dagger\ddagger\S\#\P}$ & \cellcolor[HTML]{A8DDB5}\textbf{0.97}$^{\ast\dagger\ddagger\S\#}$ & \cellcolor[HTML]{A8DDB5}\textbf{0.49}$^{\ast\dagger\ddagger\#\P}$ & \cellcolor[HTML]{A8DDB5}0.51$^{\ast\dagger\ddagger}$ & \cellcolor[HTML]{A8DDB5}0.54$^{\ast\dagger\ddagger\S\#\P}$ & \cellcolor[HTML]{A8DDB5}\textbf{0.60}$^{\ast\dagger\S\#}$ & \cellcolor[HTML]{A8DDB5}\textbf{0.65}$^{\ast\dagger\ddagger\#\P}$ & \cellcolor[HTML]{A8DDB5}0.62$^{\ast\dagger\ddagger\S\#}$ & \cellcolor[HTML]{A8DDB5}0.65$^{\ast\dagger\ddagger\S\#\P}$ & \cellcolor[HTML]{A8DDB5}0.62$^{\ast\dagger\ddagger\S\#}$ & \cellcolor[HTML]{A8DDB5}\textbf{0.65}$^{\ast\dagger\ddagger\#\P}$ & \cellcolor[HTML]{A8DDB5}0.62$^{\ast\dagger\ddagger\S\#}$ & \cellcolor[HTML]{A8DDB5}0.65$^{\ast\dagger\ddagger\S\#\P}$ & \cellcolor[HTML]{A8DDB5}0.67$^{\ast\dagger\ddagger\S\#}$ & \cellcolor[HTML]{A8DDB5}\textbf{0.63}$^{\ast\dagger\ddagger\#\P}$ & \cellcolor[HTML]{A8DDB5}0.60$^{\ast\dagger\ddagger\S\#}$ & \cellcolor[HTML]{A8DDB5}0.63$^{\ast\dagger\ddagger\S\#\P}$ \\
 & F & \cellcolor[HTML]{A8DDB5}\textbf{0.70}$^{\ast\dagger\ddagger\S\#}$ & \cellcolor[HTML]{A8DDB5}\textbf{0.60}$^{\ast\dagger\ddagger\#\P}$ & \cellcolor[HTML]{A8DDB5}0.58$^{\ast\dagger\ddagger\S\#}$ & \cellcolor[HTML]{A8DDB5}0.62$^{\ast\dagger\ddagger\S\#\P}$ & \cellcolor[HTML]{A8DDB5}\textbf{0.97}$^{\ast\dagger\ddagger\S\#}$ & \cellcolor[HTML]{A8DDB5}\textbf{0.49}$^{\ast\dagger\ddagger\#\P}$ & \cellcolor[HTML]{A8DDB5}0.51$^{\ast\dagger\ddagger}$ & \cellcolor[HTML]{A8DDB5}0.54$^{\ast\dagger\ddagger\S\#\P}$ & \cellcolor[HTML]{A8DDB5}\textbf{0.60}$^{\ast\dagger\ddagger\S\#}$ & \cellcolor[HTML]{A8DDB5}\textbf{0.65}$^{\ast\dagger\ddagger\#\P}$ & \cellcolor[HTML]{A8DDB5}0.62$^{\ast\dagger\ddagger\S\#}$ & \cellcolor[HTML]{A8DDB5}0.65$^{\ast\dagger\ddagger\S\#\P}$ & \cellcolor[HTML]{A8DDB5}0.62$^{\ast\dagger\ddagger\S\#}$ & \cellcolor[HTML]{A8DDB5}\textbf{0.65}$^{\ast\dagger\ddagger\#\P}$ & \cellcolor[HTML]{A8DDB5}0.62$^{\ast\dagger\ddagger\S\#}$ & \cellcolor[HTML]{A8DDB5}0.65$^{\ast\dagger\ddagger\S\#\P}$ & \cellcolor[HTML]{A8DDB5}0.67$^{\ast\dagger\ddagger\S\#}$ & \cellcolor[HTML]{A8DDB5}\textbf{0.63}$^{\ast\dagger\ddagger\#\P}$ & \cellcolor[HTML]{A8DDB5}0.60$^{\ast\dagger\ddagger\S\#}$ & \cellcolor[HTML]{A8DDB5}0.63$^{\ast\dagger\ddagger\S\#\P}$ \\
\bottomrule
\end{tabular}
\end{adjustbox}
\end{table*}

%% file: tables/variants.tex
\begin{table}[t]
\centering
\scriptsize
\setlength{\tabcolsep}{1.5pt}\setlength{\aboverulesep}{0pt}\setlength{\belowrulesep}{0pt}\renewcommand{\arraystretch}{1.2}
\caption{Switching of the variants on the six held-out datasets (median [IQR]; one value when the IQR is a single value): first switch epoch $e^*_1$; epoch of the encoder kept by the rollback at that switch (Kept epoch); share of runs whose final encoder comes from a later encoder phase than the first (Later phase); number of switches, including the one into the closing classification phase (Switches); and share of encoder (\textsc{Enc}) and classification (\textsc{Cls}) phases, the closing phase excluded, ended by the plateau test before the fallback (Plateau).}
\label{tab:variants}
\begin{NiceTabular*}{\columnwidth}{@{\extracolsep{\fill}}lcccccc@{}}
\toprule
 & \Block{2-1}{$e^\ast_1$} & \Block{2-1}{Kept epoch} & \Block{2-1}{Later phase} & \Block{2-1}{Switches} & \Block{1-2}{Plateau} & \\
\cmidrule(l){6-7}
 & & & & & Enc & Cls \\
\midrule
\Block[l]{1-7}{\textit{\singlename{}}} & & & & & & \\
\quad W & 36 [25--48] & 5 [3--8] & -- & 1 & 96\% & -- \\
\quad V & 51 [27--90] & 5 [3--8] & -- & 1 & 71\% & -- \\
\quad F & 90 & 5 [3--9] & -- & 1 & -- & -- \\
\midrule
\Block[l]{1-7}{\textit{\multiname{}}} & & & & & & \\
\quad W & 6 & 4 [3--5] & 45\% & 7 [7--9] & 74\% & 37\% \\
\quad V & 30 [19--30] & 5 [3--8] & 32\% & 7 & 46\% & 84\% \\
\quad F & 30 & 5 [3--8] & 27\% & 5 & -- & -- \\
\bottomrule
\end{NiceTabular*}
\end{table}

%% file: tables/supp_regret.tex
\begin{table}[t]
\centering
\scriptsize
\setlength{\tabcolsep}{2pt}
\caption{Regret against the oracle of each of the $150$ held-out settings, the best switch epoch among $10, 20, \dots, 110$, in \% at each level. $\leq 1\%$: share of settings with a regret of at most $1\%$; Better: share with a negative regret, \ie, better than every fixed switch. Bold: best.}
\label{tab:supp_regret}
\begin{adjustbox}{max width=\columnwidth}
\begin{tabular}{@{}l@{\hspace{3pt}}c|cccc|cccc@{}}
\toprule
\multicolumn{2}{l|}{} & \multicolumn{4}{c|}{AMAE regret (\%)} & \multicolumn{4}{c}{$\rho_{\text{emb}}$ regret (\%)} \\
\multicolumn{2}{l|}{} & Mean$\downarrow$ & Worst$\downarrow$ & $\leq1\%$$\uparrow$ & Better$\uparrow$ & Mean$\downarrow$ & Worst$\downarrow$ & $\leq1\%$$\uparrow$ & Better$\uparrow$ \\
\midrule
\multirow{3}{*}{Single-SyncOrd} & {\small W} & 1.2 & 14.4 & 59 & 3 & 0.5 & 12.0 & 88 & 1 \\
 & {\small V} & 2.9 & 73.1 & 56 & 5 & 0.4 & 5.6 & 87 & 3 \\
 & {\small F} & 3.7 & 96.5 & 53 & 0 & \textbf{0.2} & \textbf{2.5} & \textbf{91} & 0 \\
\midrule
\multirow{3}{*}{Multi-SyncOrd} & {\small W} & \textbf{1.0} & \textbf{12.4} & \textbf{66} & \textbf{16} & 0.6 & 12.1 & 76 & \textbf{32} \\
 & {\small V} & 1.5 & 21.4 & 60 & 15 & \textbf{0.2} & 4.8 & 89 & \textbf{32} \\
 & {\small F} & 1.2 & 16.2 & 65 & 15 & 0.3 & 4.0 & 88 & 19 \\
\bottomrule
\end{tabular}
\end{adjustbox}
\end{table}

%% file: fig_tex/supp_scope.tex
\begin{figure}[t]
\centering
\includegraphics[width=\columnwidth]{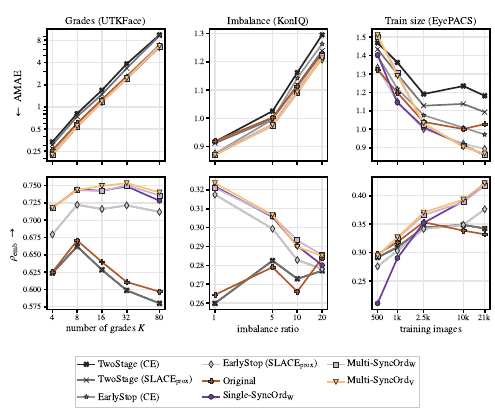}
\caption{AMAE (top) and $\rho_{\text{emb}}$ (bottom) against the number of grades (UTKFace, left), the imbalance ratio (KonIQ-10k, middle), and the number of training images (EyePACS, right), on DINOv2 with the five losses (means over losses and seeds).}
\label{fig:supp_scope}
\end{figure}

%% file: fig_tex/supp_robustness.tex
\begin{figure}[t]
\centering
\includegraphics[width=\columnwidth]{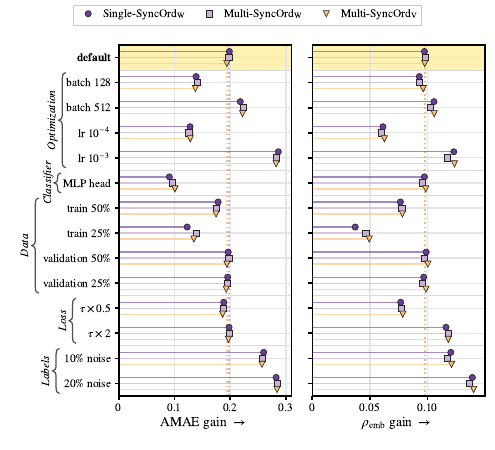}
\caption{Gain in AMAE (left) and $\rho_{\text{emb}}$ (right) over \textsc{TwoStage} (CE) when one setting is changed, on EyePACS and LIMUC (positive is better); highlighted row and dotted lines: the default setting.}
\label{fig:supp_robustness}
\end{figure}

%% file: fig_tex/supp_budget.tex
\begin{figure}[t]
\centering
\includegraphics[width=\columnwidth]{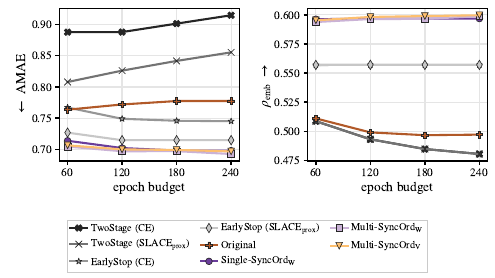}
\caption{AMAE (left) and $\rho_{\text{emb}}$ (right) against the epoch budget, on the six held-out datasets with DINOv2 and the five losses.}
\label{fig:supp_budget}
\end{figure}

%% file: tables/supp_finetune.tex
\begin{table}[t]
\centering
\scriptsize
\setlength{\tabcolsep}{2.2pt}
\caption{End-to-end fine-tuning of DINOv2 (means over the six held-out datasets, five losses, and five seeds). Bold: best. Green: \method{} at least as good as all five pipelines above. $^{\ast}$, $^{\dagger}$, $^{\ddagger}$: significantly better than the first three rows, in order, Holm-corrected per column, \method{} and \SLACEprox{} rows apart; the tests compare cells, so a mark can accompany a higher mean.}
\label{tab:supp_finetune}
\begin{adjustbox}{width=\columnwidth}
\begin{tabular}{@{}l@{\hspace{3pt}}c|*{2}{>{\centering\arraybackslash}p{0.24\columnwidth}}@{}}
\toprule
\multicolumn{2}{l|}{Pipeline} & AMAE$\downarrow$ & $\rho\uparrow$ \\
\midrule
\multicolumn{2}{l|}{Original protocol$^{\ast}$} & 0.62 & 0.59 \\
\midrule
\multicolumn{2}{l|}{\textsc{TwoStage} (CE)$^{\dagger}$} & 0.63 & 0.60 \\
\multicolumn{2}{l|}{\textsc{EarlyStop} (CE)$^{\ddagger}$} & 0.61 & 0.66 \\
\midrule
\multicolumn{2}{l|}{\textsc{TwoStage} (\SLACEprox{})} & 0.62$^{\ast\dagger}$ & 0.60$^{\ast}$ \\
\multicolumn{2}{l|}{\textsc{EarlyStop} (\SLACEprox{})} & 0.62$^{\ast\dagger\ddagger}$ & 0.65$^{\ast\dagger}$ \\
\midrule
\multirow{1}{*}{Single-SyncOrd} & {\small W} & \cellcolor[HTML]{A8DDB5}\textbf{0.59}$^{\ast}$ & \cellcolor[HTML]{A8DDB5}0.68$^{\ast\dagger\ddagger}$ \\
\midrule
\multirow{2}{*}{Multi-SyncOrd} & {\small W} & \cellcolor[HTML]{A8DDB5}0.60$^{\ast\dagger\ddagger}$ & \cellcolor[HTML]{A8DDB5}0.68$^{\ast\dagger\ddagger}$ \\
 & {\small V} & \cellcolor[HTML]{A8DDB5}\textbf{0.59}$^{\ast\dagger\ddagger}$ & \cellcolor[HTML]{A8DDB5}\textbf{0.69}$^{\ast\dagger\ddagger}$ \\
\bottomrule
\end{tabular}
\end{adjustbox}
\end{table}